\documentclass[Afour,sageh,times]{sagej}

\usepackage{moreverb,url}
\usepackage[colorlinks,bookmarksopen,bookmarksnumbered,citecolor=blue,urlcolor=blue]{hyperref}
\usepackage[ruled,vlined]{algorithm2e}

\usepackage{graphicx}
\usepackage[dvipsnames,table,xcdraw]{xcolor}
\usepackage{tabularx}
\usepackage{adjustbox}
\usepackage{makecell}
\usepackage{amssymb}
\usepackage{pifont}
\usepackage{bbding}

\newcommand\BibTeX{{\rmfamily B\kern-.05em \textsc{i\kern-.025em b}\kern-.08em
T\kern-.1667em\lower.7ex\hbox{E}\kern-.125emX}}

\usepackage{etoolbox}

\makeatletter

\patchcmd{\@maketitle}{%
\hbox{}\scriptsize\journalname\\
\hbox{}\volumenumber(\issuenumber):\startpage--\endpage\\
\hbox{}\copyright The Author(s) \volumeyear\\
\hbox{}Reprints and permission:\\
\hbox{}sagepub.co.uk/journalsPermissions.nav\\
\hbox{}DOI: 10.1177/ToBeAssigned\\
\hbox{}journals.sagepub.com/home/ijr\\[2.3pt]
\hbox{}\includegraphics[height=4mm]{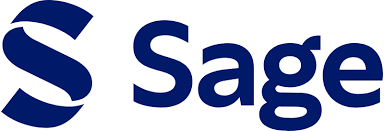}}{%
\raggedright\scriptsize
\vspace*{8pt}
\textbf{Author's Accepted Manuscript}\par
\smallskip
Accepted for publication in the
\textit{International Journal of Robotics Research}
(IJRR).\par
\smallskip
DOI:\par
\href{https://doi.org/10.1177/02783649261520348}
{\nolinkurl{10.1177/02783649261520348}}\par
}{}{%
\PackageError{arxiv}{Could not patch title block}
{Check sagej.cls.}}

\patchcmd{\ps@sagepage}
{\journalname\ \volumenumber(\issuenumber)}
{\journalname\ --- Accepted Manuscript}
{}{\PackageError{arxiv}{Could not patch running header}
{Check sagej.cls.}}

\makeatother

\makeatletter
\DeclareRobustCommand\onedot{\futurelet\@let@token\@onedot}
\def\@onedot{\ifx\@let@token.\else.\null\fi\xspace}

\makeatother

\begin{document}

\runninghead{Protopapa et al.}

\title{RF-DROPO: Data-Efficient Adaptive Domain Randomization for Zero-Shot Sim-to-Real Transfer of Soft Robot Control Policies
}

\author{Andrea Protopapa\textsuperscript{1},
Gabriele Tiboni\textsuperscript{1},
Julien Vandaele\textsuperscript{2},\\
Tatiana Tommasi\textsuperscript{1},
Raffaello Camoriano\textsuperscript{1,3},
Christian Duriez\textsuperscript{2},
and Giuseppe Averta\textsuperscript{1}}

\affiliation{\textsuperscript{1}Politecnico di Torino, Turin, Italy\\
\textsuperscript{2}Inria, Lille, France\\
\textsuperscript{3}Istituto Italiano di Tecnologia, Genoa, Italy}

\corrauth{Andrea Protopapa, Politecnico di Torino, Turin, Italy.}

\email{andrea.protopapa@polito.it}

%%%%%%%%%%%%%%%%%%%%%%%%%%%%%%%%%%%%%%%%%%%%%%%%%%%%%%%%%%%%%%%%%%%%%%%%%%%%%%%%
\begin{abstract}
Soft robots offer many advantages over their rigid counterparts, including safer interaction, better adaptability to the environment, and greater resilience to deformation. However, a major challenge limiting their wide applicability is the difficulty of providing accurate modeling of their infinite-DoFs dynamics. This is a problem not only for purely model-based control, which suffers from the lack of explicit closed-form representations, but also for learning-based approaches, which need to learn from experience using accurate simulators. 
This challenge makes Reinforcement Learning (RL) particularly ineffective when used to train policies for soft robot control, because of the large domain gap between what can be simulated during training and the real world.
This paper proposes RF-DROPO, the first Adaptive Domain Randomization technique specifically designed for Sim-to-Real transfer in soft robotics under partial observability. RF-DROPO employs a significantly small amount of data collected in the real world (as few as a single trajectory) to  infer a posterior distribution over the robot’s dynamics parameters then used as Domain Randomization distribution for RL policy training in simulation.
We demonstrate its effectiveness through extensive evaluations in simulation and the real world, including zero-shot transfer of policies to a physical soft robot.  Results show that RF-DROPO is accurate, data-efficient, and robust to real-world deployment with high reliability, opening interesting perspectives for future research on RL for closed-loop soft robot control.
With this paper, we also fully release our code, as well as the first soft robotics simulator  interface supporting Domain Randomization. Project page available at \href{https://andreaprotopapa.github.io/rfdropo}{https://andreaprotopapa.github.io/rfdropo}.

\end{abstract}

%%%%%%%%%%%%%%%%%%%%%%%%%%%%%%%%%%%%%%%%%%%%%%%%%%%%%%%%%%%%%%%%%%%%%%%%%%%%%%%%

\maketitle

\section{Introduction}
\label{sec:introduction}
Soft robots are lightweight, compliant systems inspired by the morphology of biological organisms. Their design leverages the inherent deformability of soft materials, such as silicone rubber, to ensure safe and gentle interaction with their environment~\citep{kim2013soft}. However, this compliance gives rise to complex, non-linear dynamics that present significant challenges for analytical modeling and control~\citep{renda2014dynamic}. As continuous bodies, soft robots possess infinite Degrees of Freedom (DoFs), making their full state practically unobservable. This issue is particularly severe when relying on affordable sensing systems or computationally tractable models, which inherently trade accuracy for feasibility. Therefore, research into learning-based control for soft robots has become increasingly prominent as a method to overcome these limitations~\citep{chen2024data}.

\begin{figure}[t]
    \centering
    \includegraphics[width=0.95\linewidth]{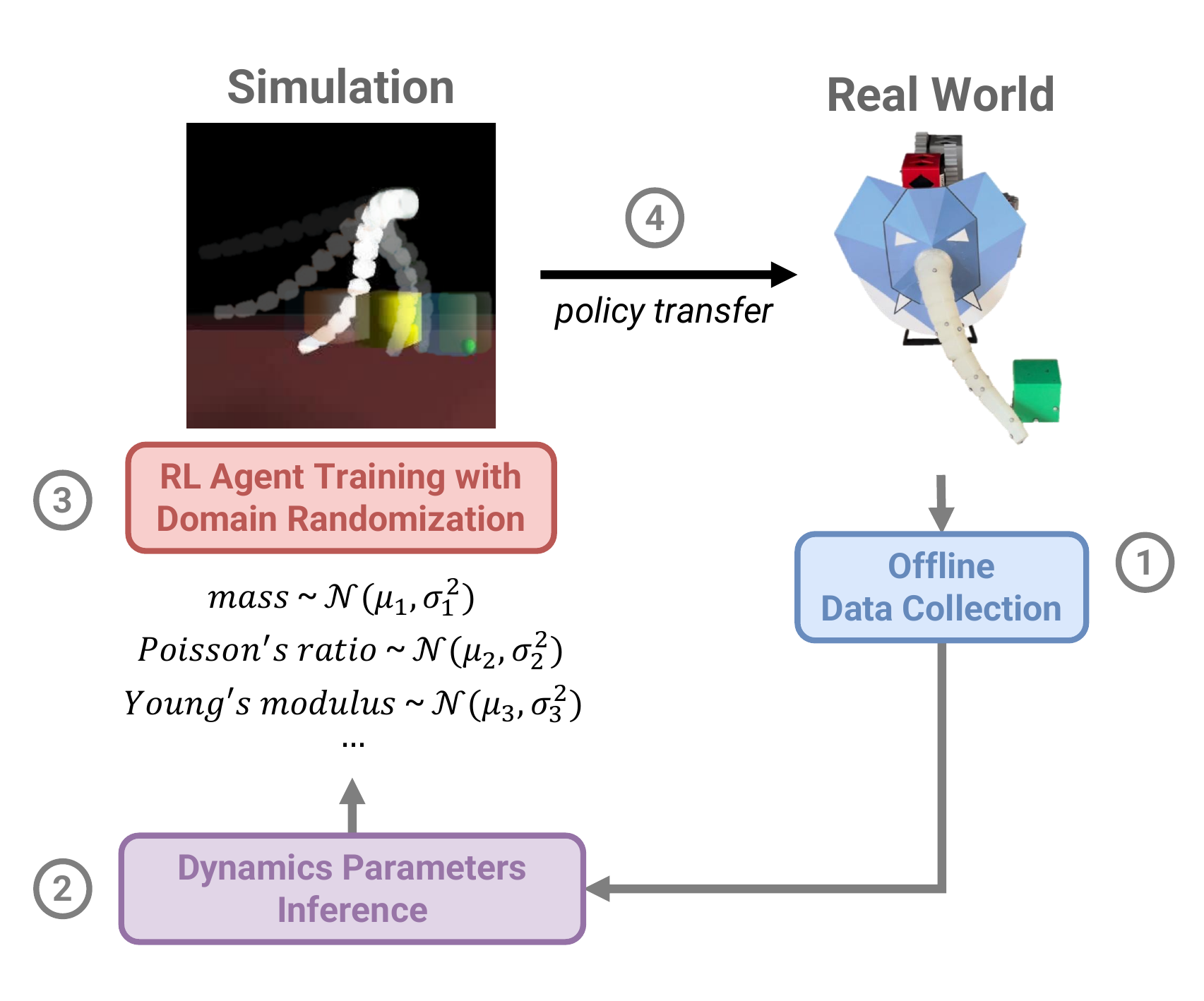}
    \vspace{-0.40cm}
    \caption{
    RF-DROPO is an Offline Adaptive Domain Randomization method to transfer policies learned in simulation for soft robots: 
    (1) real-world data are collected offline for (2) the inference of posterior distribution over simulator parameters; then, (3) a policy is trained with Domain Randomization and (4) transferred to the real setup.
    }
    \label{fig:paper_intro_overview}
    \vspace{-0.5cm}
\end{figure}

In particular, Deep Reinforcement Learning (DRL) has emerged as a successful approach for developing sophisticated control strategies for soft robots. By optimizing control policies through feedback from simulated environments, DRL enables these robots to learn complex behaviors, including adaptive locomotion~\citep{schaff2023sim}, dexterous manipulation~\citep{alessi2024pushing}, and efficient interaction within dynamic environments~\citep{nazeer2024rl}.

Simulating robotic systems in virtual environments is crucial to enable effective behavioral learning because real-world data collection is often expensive and time-consuming.
In addition, real hardware requires extensive human supervision and maintenance. 
Training control policies in simulation also comes with the advantage of allowing precise adjustment and fine-tuning of environmental dynamics parameters (such as masses, friction coefficients, and other object properties) over multiple parallel environments. This approach not only speeds up the training process, but also allows the policy to experience a wide range of scenarios, including edge cases, thus increasing the robustness and adaptability of the learned control strategies~\citep{schegg2022review}.

Many recent studies emphasize training in simulation to reduce the cost and complexity of policy development, aiming for satisfactory performance upon transfer to the real world. This paradigm, known as Sim-to-Real Transfer, is a well-established and successful approach for controlling rigid robots~\citep{zhu2021survey}. However, transferring control policies from a not well-calibrated simulation --the \textit{source} domain-- to a real-world robotic system --the \textit{target} domain-- remains a major challenge.

This difficulty arises from the so-called \textit{reality gap}: the inherent discrepancy between a simulator's simplified dynamics, often based on imprecise physical parameters, and the behavior of the real-world system. A policy optimized for simulated dynamics may perform sub-optimally when encountering the unseen transition dynamics of the real world. Bridging this Sim-to-Real gap is the primary hurdle for deploying policies trained purely in simulation onto physical robots.

A promising strategy to tackle this issue is to randomize the dynamic parameters of the environment during training.
Randomization can also be applied to kinematic, perceptual, and geometric parameters.
This approach, referred to as Domain Randomization (DR), has proven particularly effective for rigid robots,
demonstrating successful Sim-to-Real transfer for many downstream tasks~\citep{peng2018sim,
zhao2020sim, chen2021understanding}. 
Early DR approaches commonly employed uniform probability distributions (a.k.a. Uniform Domain Randomization -- UDR), in an attempt to ensure that the range of dynamics encountered during training covers those of the target environment~\citep{tan2018sim}. 
However, such a \emph{brute-force} approach could expose the policy to an excessively broad range of dynamic conditions, which may significantly slow down learning, produce overly conservative policies, or even prevent convergence if randomization limits are too wide.
While manually tuning the distribution over dynamics parameters can help narrow the search space, it can be costly and time-consuming as it requires accurate knowledge of the system's physical properties and dynamics.
To prevent this, Adaptive Domain Randomization (ADR) techniques have been proposed with the idea of estimating probability distributions over simulation parameters based on real-world data.
Many ADR approaches propose variations of optimization problems to infer such distributions over dynamics parameters from offline or online interactions~\citep{ramos2019bayessim, muratore2022neural, tiboni2023dropo}.
Among them, \textit{offline} ADR methods first collect a dataset of real-world trajectories (i.e., state-action pairs), and then optimize the simulation parameter distribution so that the resulting dynamics in simulation closely match the observed behavior in the collected data, a process typically referred to as the \textit{inference phase}~\citep{tiboni2023online}.

However, DR has never been systematically investigated for Sim-to-Real policy transfer in the soft robotics setting, where the reality gap is particularly large due to the difficulty of accurately modeling soft body dynamics, which involve complex, continuous deformations and result in systems with high-dimensional state spaces and partial observability.
Only a few recent  works~\citep{centurelli2022closed, li2022towards, schaff2023sim, alessi2024pushing, iyengar2023sim2real, jitosho2023reinforcement, liu2024compliant} have preliminarily investigated the advantages of UDR techniques for soft robotics, although without an extensive and in-depth study of their capabilities and only employing static distributions.
In addition, soft robots pose unique challenges for real-world data collection. Accurate and consistent sensing is inherently difficult due to fabrication variability, sensor noise, and marker instability. This makes it particularly costly and error-prone to acquire informative trajectories for inference, especially when compared to rigid-body systems where states are easier to observe and control. Still, to the best of our knowledge, existing ADR methods have not yet been applied for policy learning in soft robots control.

In our preliminary work \citep{tiboni2023domain} we introduce \textit{Reset-Free
DROPO} (RF-DROPO), an ADR method specifically designed to address highly non-linear and partially-observable environments. 
RF-DROPO, as depicted in Figure~\ref{fig:paper_intro_overview}, consists of: (1) a data
collection phase, where state-action trajectories are collected in the real world; (2) an inference phase, in which RF-DROPO 
computes an optimal distribution of dynamics parameters (e.g., friction, masses, etc.) by maximizing the likelihood of real-world data to occur in simulation,
without assuming  access to the full robot state; 
(3) policy training 
with randomized parameters sampled from the distribution
computed in step 2, resulting in (4) the optimal policy learned in simulation that can be directly deployed in the real-world environment.
In \citet{tiboni2023domain}, RF-DROPO is evaluated in a simplified \textit{Sim-to-Sim} setting. In this scenario, both parameter inference and policy training are performed in simulation using trajectories collected from a different instance of the simulator, with unknown dynamics parameters that differ from those used during training. The trained policy is then tested on that same simulator instance, simulating a domain shift.

This paper significantly extends our preliminary conference version \citet{tiboni2023domain} and provides a broader and more rigorous study of reset-free adaptive domain randomization for partially observable robotic systems. In contrast to the earlier work, which focused on a simplified Sim-to-Sim setting, here we consider a substantially richer evaluation that includes multiple soft-robot manipulation tasks, low-data regimes, robustness analyses, and zero-shot Sim-to-Real transfer to a physical soft robot. Our focus is on the practically relevant setting of offline adaptive domain randomization, where only a limited set of trajectories collected in the target domain is available, and where repeated environment resets or full state reconstruction are not feasible.

In particular, we mainly consider the Trunk robot \citep{coevoet2017optimization, agabiti2023whole}, a silicone-cast cable-driven continuum manipulator, and introduce domain-randomization-compatible benchmark tasks based on \textit{reaching} and \textit{pushing}. These tasks allow us to evaluate both the quality of parameter inference and the effectiveness of the resulting policies under transfer. In the manuscript, we further strengthen this study with additional analyses
of robustness to structural mismatch, sensitivity to initial-state uncertainty, evaluation on a different soft-robot morphology and simulator, and a contact-rich downstream setting with additional interactions unmodeled during parameter inference.

The main contributions of this work are as follows:

\begin{enumerate}
    \item \textbf{A reset-free offline ADR method for partial observability.}
    \\
    We present RF-DROPO, an offline Adaptive Domain Randomization method that infers a distribution over simulator dynamics parameters from target-domain trajectories without requiring full-state observability or per-timestep simulator resets. This makes the method suitable for soft-robot settings, where accurate state reconstruction and exact resets are often impractical.
    \item \textbf{A practical horizon-scheduling strategy for trajectory-based inference.}
    \\
    We introduce a horizon scheduling mechanism that progressively increases the rollout horizon during optimization, improving the stability and practicality of reset-free likelihood estimation over long partially observable trajectories.
    \item \textbf{An extensive experimental validation for soft-robot Sim-to-Real transfer.}
    \\
    We validate RF-DROPO through simulation and real-world experiments, including zero-shot transfer to a physical soft robot. Beyond the nominal Trunk benchmarks, the work includes additional analyses of robustness to structural mismatch, initial-state uncertainty, evaluation on a different soft-robot morphology and simulation framework, and evaluation on a contact-rich downstream setting with additional unmodeled interactions. Overall, the results show that RF-DROPO can provide more accurate parameter distributions and more reliable policy transfer than standard DR and existing offline ADR baselines in the considered settings.
\end{enumerate}

The remainder of the paper is organized as follows. Section~\ref{sec:related_work} discusses related work on Sim-to-Real transfer, Domain Randomization, and adaptive randomization methods. Section~\ref{sec:background} introduces the problem formulation and the background needed for the proposed approach. Section~\ref{sec:method} presents RF-DROPO in detail. Section~\ref{sec:experiments} reports the experimental evaluation in simulation and on the real robot, including the additional robustness analyses. Section~\ref{sec:discussion} discusses limitations and future directions, and Section~\ref{sec:conclusion} concludes the paper.

\section{Related Work}
\label{sec:related_work}
\subsection{Modeling, Simulation and Control of Soft Robots}
Continuum soft robots are dynamic systems with an infinite number of DoFs, and their exact modeling generally requires partial differential equations (PDEs). 
For this reason, standard control theory is not directly applicable~\citep{curtain2012introduction}, and most approaches resort to finite-dimensional approximations to express dynamics as ordinary differential equations (ODEs). Modeling approaches include \textit{static} models, which assume a steady-state kinematic model, and \textit{dynamic} models, which also consider temporal evolution~\citep{della2023model}. 

Simulation is essential for modeling continuous deformation and soft robot–-environment interactions. 
Common simulators rely on rod-model discretization or volumetric continuum methods, including FEM- and MPM-based approaches~\citep{naughton2021elastica,hu2019chainqueen}. 
Finite Element Method (FEM) based simulators, such as \textit{SOFA}, provide accurate nonlinear modeling of deformation and contact in complex geometries. However, they can be computationally expensive~\citep{duriez2013control}, although techniques such as Model Order Reduction (MOR) can mitigate this cost by trading off modeling accuracy and efficiency~\citep{goury2018fast}.
Conversely, Material Point Method (MPM) is well suited to large deformations and contact-rich interactions~\citep{bielawski2024best}. 
In our experiments, we use \textit{SOFA} for FEM-based simulation~\citep{coevoet2017software} and \textit{Genesis}~\textsuperscript{\ref{note:genesis}} as an alternative environment supporting MPM-based soft-body simulation alongside FEM solvers.

Control strategies for soft robots are typically categorized into \textit{model-based} and \textit{model-free} approaches~\citep{schegg2022review}. Model-based controllers rely on analytical models of the robot’s kinematics or dynamics~\citep{della2019control}, while more flexible alternatives include optimization-based methods and neural approximations~\citep{thuruthel2016learning}. 
In contrast, model-free approaches learn a direct mapping from observations to actuator commands, offering greater flexibility but typically requiring extensive training data~\citep{jiang2017two}.
Reinforcement Learning (RL) has emerged as a promising paradigm for learning control policies in simulation, reducing the need for real-world interaction~\citep{wang2021survey}. 
% While model-based RL integrates learned dynamics models into control strategies~\citep{centurelli2022closed}, model-free RL directly optimizes policies in simulation without relying on explicit models of the transition dynamics.
However, transferring such policies to physical robots remains a key challenge~\citep{you2017model}. 
Most existing work in RL for soft robotics focuses on tasks such as trajectory tracking or locomotion, whereas manipulation tasks involving rich robot--environment interactions, such as grasping and pushing, remain comparatively less explored~\citep{wang2021survey}.

\subsection{Sim-to-Real Transfer}
Learning solely from real-world interactions is challenging due to safety concerns, hardware limitations, and the large amount of data required~\citep{kober2013reinforcement}.
To address such issues, many approaches train control policies in simulation~\citep{collins2021review}, which has proven successful on a wide variety of robotic tasks~\citep{muratore2022robot}.
However, transferring policies from simulation to reality -- known as \textit{Sim-to-Real transfer} -- remains difficult due to the \textit{reality gap}, i.e., the mismatch between simulated and real dynamics caused by modeling approximations, parameter discrepancies, and unmodeled phenomena~\citep{tobin2017domain}.

In soft robotics, this gap remains particularly challenging due to the complex, nonlinear, and partially observable dynamics of these systems.
Prior works have tackled this challenge  by resorting to differentiable simulators~\citep{zhang2022sim2real}, residual model refinement~\citep{gao2024sim}, and hybrid approaches combining first-principle models with deep learning~\citep{johnson2021using}. 
Others have introduced adaptation layers trained on few real-world samples~\citep{fang2022efficient} and inverse solvers based on quadratic programming~\citep{lai2023sim}, Bayesian optimization and Gaussian processes for policy adaptation~\citep{nazeer2024rl}, or unsupervised domain adaptation for proprioception~\citep{park2025unsupervised}.
These approaches are relevant and complementary, but they typically rely on assumptions different from ours, such as differentiability, specialized adaptation modules, or sensor-alignment pipelines. In contrast, we consider \textit{offline} simulator-parameter adaptation for zero-shot transfer when full-state observability cannot be assumed.

\subsection{Domain Randomization}
Domain Randomization (DR) is a widely adopted strategy to bridge the Sim-to-Real gap by training policies across a range of simulated environments, each instantiated with randomized vision properties or physical parameters~\citep{tobin2017domain}.
DR has demonstrated strong performance in rigid robotic tasks, including manipulation~\citep{peng2018sim}, locomotion~\citep{tan2018sim}, and object-centric skills~\citep{ding2021sim}.
Earliest DR methods fall under the category of \textit{Static Domain Randomization} (SDR), where simulation parameters ---such as mass, friction, damping, or visual appearance--- are sampled from a fixed probability distribution throughout training.
The simplest SDR variant
is \textit{Uniform Domain Randomization} (UDR), where parameters are drawn from manually specified uniform ranges~\citep{peng2018sim}.
Although UDR is easy to implement and
can improve robustness,
its effectiveness heavily depends on parameter range specification: narrow ranges limit generalization, while overly broad ranges introduce excessive variability that can destabilize learning~\citep{muratore2022robot}.
To mitigate this limitation,
\textit{Adaptive Domain Randomization} (ADR) methods automatically infer the distribution over dynamics parameters.
% ADR improves both sample efficiency and Sim-to-Real transfer by focusing the learning process on parameter regions most relevant to the task.
Depending on when the adaptation occurs, ADR methods are commonly divided into \textit{online} and \textit{offline} approaches~\citep{tiboni2023online}. 
Online ADR updates the distribution during policy training by incorporating real-time feedback from the agent’s interactions with the target system~\citep{chebotar2019closing}. 
While effective, these methods require direct access to the real hardware during training.
In contrast, \textit{offline} ADR methods —such as BayesSim~\citep{ramos2019bayessim} and DROPO~\citep{tiboni2023dropo}—  follow a two-stage process: 
they first estimate a distribution over simulation parameters from a pre-collected dataset of target-domain observations, and then use this inferred distribution for randomized policy training in simulation. This formulation is particularly attractive when real-world data are limited and repeated deployment of intermediate policies is costly or risky.
A related class of methods is offline system identification, which also aims to match simulation dynamics to target observations~\citep{tsai_droid_2021}. Nevertheless, these methods often converge to point estimates, thereby losing the benefits of Domain Randomization. In contrast, ADR methods maintain a distribution over parameters conditioned on target-domain data, preserving uncertainty and often supporting more robust policy transfer~\citep{tiboni2023dropo}. At the same time, existing offline ADR methods generally assume full observability of the system state during inference, which may not be feasible in many robotic settings.

While DR has been studied extensively in rigid-body control, its application to soft robotics remains limited. 
Soft robots introduce additional challenges, including high-dimensional and continuous deformations that are difficult to fully observe, a larger set of relevant dynamics parameters —--such as material elasticity--— whose small variations can lead to significantly different behaviors, and practical difficulties in collecting reproducible real-world data due to fabrication variability~\citep{nwafor2023design}.
Although the need for methods that improve the generalization of control policies for compliant manipulators is increasingly recognized~\citep{schaff2023sim}, most DR approaches for soft robots still rely on UDR.
These include injecting noise into state and action vectors~\citep{centurelli2022closed}, perturbing actuation signals~\citep{li2022towards}, or varying basic physical parameters such as mass and friction~\citep{ hsiao2025hovering}. 
More recent works randomize the
intrinsic elastic properties of soft bodies~\citep{iyengar2023sim2real, jitosho2023reinforcement, alessi2024pushing}, but still rely on manually specified static distributions.

\begin{table*}[t]
\centering
\small
\caption{Comparison of domain-randomization-based Sim-to-Real adaptation strategies.}
\label{tab:dr_comparison}
\begin{tabularx}{\textwidth}{lXcX}
\toprule
\textbf{Method family} & \textbf{Parameter optimization} & \textbf{Inference of distribution over parameters} 
& \textbf{Relevance to our setting} \\
\midrule
UDR / static DR & Fixed before training & \XSolidBrush & Strong baseline, but not adaptive. \\
Offline system identification & Before training & \XSolidBrush & Useful, but it collapses to point estimates. \\
Online ADR & During training & \Checkmark & Different assumption: requires real interaction during training. \\
Offline ADR & Before training & \Checkmark & Closest prior family. \\
\bottomrule
\end{tabularx}
\end{table*}

To the best of our knowledge, our preliminary work~\citep{tiboni2023domain} is the first offline ADR approach explicitly designed for soft robotics under partial observability. Building on that idea, RF-DROPO infers a distribution over dynamics parameters —--including elasticity-related ones such as Young's modulus and Poisson's ratio--— directly from real-world trajectories without requiring full-state observability or per-step simulator resets during inference. The inferred distribution is then used to train robust and transferable policies in simulation. 
In this work, we extend that framework with real-world deployment, additional robustness analyses, and a broader experimental validation across diverse soft-robot settings.
For clarity, Table~\ref{tab:dr_comparison} summarizes the main assumptions of the considered domain-randomization-based adaptation strategies and highlights the positioning of RF-DROPO.

\section{Background}
\label{sec:background}
\subsection{Problem Formulation}
\label{subsec:dr_background}

In this work, we frame learning-based soft robot control as a Reinforcement Learning (RL) problem. The basic RL formalism and key concepts are summarized in Appendix~\ref{appendix:rl}.
We consider a Sim-to-Real setting, in which the goal is to learn a policy that can be effectively transferred from a simulator, which serves as the \textbf{source domain} ($\mathcal{M}_s$), to the real-world \textbf{target domain} ($\mathcal{M}_r$).
The simulator transition dynamics are parameterized by
\(\xi \in \mathbb{R}^{n_\xi}\), which may include masses, friction coefficients, and elastic parameters, and are denoted by \(\mathcal{P}_{\xi}\).

Rather than training a policy in a single nominal simulator, \textbf{Domain Randomization (DR)} models the simulator parameters as a multivariate random variable \(\xi \sim p_{\phi}(\xi)\), where \(\phi\) parameterizes the randomization distribution. Policy optimization is then performed over the resulting distribution of simulated environments:
\begin{equation}
\label{eq:rl_goal_withdr}
\pi_{\theta}^{*} = \underset{\pi_\theta}{\arg\max} \ \mathbb{E}_{\xi \sim p_{\phi} (\xi)} \left[ \mathbb{E}_{\pi_\theta, \mathcal{P}_{\xi}, \mu} \left[ \sum_{t=0}^{T} \gamma^{t} r(s_t, a_t) \right] \right],
\end{equation}
where $\pi_\theta$ is the policy parameterized by $\theta$, $\mu$ is the initial state distribution, $\gamma \in (0, 1]$ is the discount factor, $r: \mathcal{S} \times \mathcal{A} \rightarrow \mathbb{R}$ is the reward function, $\mathcal{S}$ is the state space, $\mathcal{A}$ is the action space, $s_t \in \mathcal{S}$ and $a_t \in \mathcal{A} $ are the state and action at timestep $t$, respectively.
During policy training, a new parameter realization
\(\xi \sim p_{\phi}(\xi)\) is sampled at the beginning of each episode. While in static DR the distribution $p_\phi(\xi)$ is manually chosen before training, the objective of \textbf{Adaptive Domain Randomization (ADR)} is instead to determine a distribution \(p_{\phi}(\xi)\) that captures the target-domain dynamics sufficiently well to support robust policy transfer.

\subsection{Offline ADR and DROPO}

In \textbf{offline ADR}, the distribution
\(p_{\phi}(\xi)\) is estimated from a fixed target-domain dataset collected before policy training. We denote this dataset by
\[
\mathcal{D}
=
\left\{
(s_t,a_t,s_{t+1})
\right\}_{t=0}^{T-1}.
\]
During the \textbf{inference phase}, the method searches for an optimal Domain Randomization distribution $p_{\phi^*}(\xi)$ that best aligns with the observed target data  $\mathcal{D}$.
The
resulting distribution \(p_{\phi^{*}}(\xi)\) is then used directly in
the domain-randomized policy-training objective in
Equation~\ref{eq:rl_goal_withdr}.

Domain Randomization Off-Policy Optimization
(DROPO)~\citep{tiboni2023dropo} implements this inference by matching
target-domain transitions in simulation. For each transition
\((s_t,a_t,s_{t+1})\), the simulator is reset to a state corresponding
to \(s_t\), the recorded action \(a_t\) is applied, and the likelihood
of the observed next state \(s_{t+1}\) is evaluated under simulator
parameters sampled from \(p_{\phi}(\xi)\). The distribution parameters
\(\phi\) are optimized by maximizing the likelihood of the complete
offline dataset.

This procedure assumes that each observation \(s_t\) contains sufficient
information to reconstruct the corresponding simulator state. Such
resets are often feasible for rigid-body systems, whose configuration
can be represented by a finite set of generalized coordinates.
For soft robots, however, sparse observations generally do not determine
the complete internal deformation state. Resetting a soft-body simulator
to arbitrary intermediate observations is therefore unreliable or
infeasible.

RF-DROPO addresses this limitation by removing intermediate simulator
resets. Instead, it initializes the simulator only at the beginning of
the trajectory and evaluates the recorded action sequence through
open-loop rollouts, as detailed in Section~\ref{sec:method}.

\section{Method}
\label{sec:method}
We introduce \textit{Reset-Free Domain Randomization Off-Policy Optimization} (RF-DROPO), an offline adaptive domain randomization method for partially observable settings in which accurate simulator resets to real-world states are not available. RF-DROPO retains the likelihood-based parameter-inference principle of DROPO, but replaces per-timestep simulator resets with open-loop rollouts from a shared initial state. To make this trajectory-based inference practical over long horizons, the method also includes a horizon-scheduling mechanism that progressively increases the rollout length considered during optimization. The inferred posterior over dynamics parameters is then used as the randomization distribution for policy training in simulation. For convenience, the main symbols are summarized in Appendix~\ref{appendix:table_symbols}.

\subsection{Overview}
\label{sec:method_overview}

RF-DROPO consists of three phases. First, a dataset of target-domain trajectories is collected offline:
\[
\mathcal{D}=\left\{(s_t,a_t,s_{t+1})\right\}_{t=0}^{T-1}.
\]
The data can be obtained using any strategy that produces dynamically informative trajectories, including scripted policies, demonstrations, or previously available controllers. Reward annotations are not required, since the inference phase only uses state-action transitions.
All the following steps, up to the final evaluation, are conveniently conducted in simulated environments.

Second, RF-DROPO optimizes a distribution over simulator parameters, denoted by \(p_{\phi}(\xi)\), so that trajectories generated in simulation are likely to reproduce the observed target-domain transitions. Unlike reset-based approaches, this inference is performed without resetting the simulator to each intermediate observation.

Third, after the parameter distribution has been inferred, a control policy is trained in simulation with domain randomization by sampling \(\xi \sim p_{\phi^*}(\xi)\) at the beginning of each episode. 

\begin{figure*}[t]
    \centering
    \includegraphics[width=0.95\textwidth]{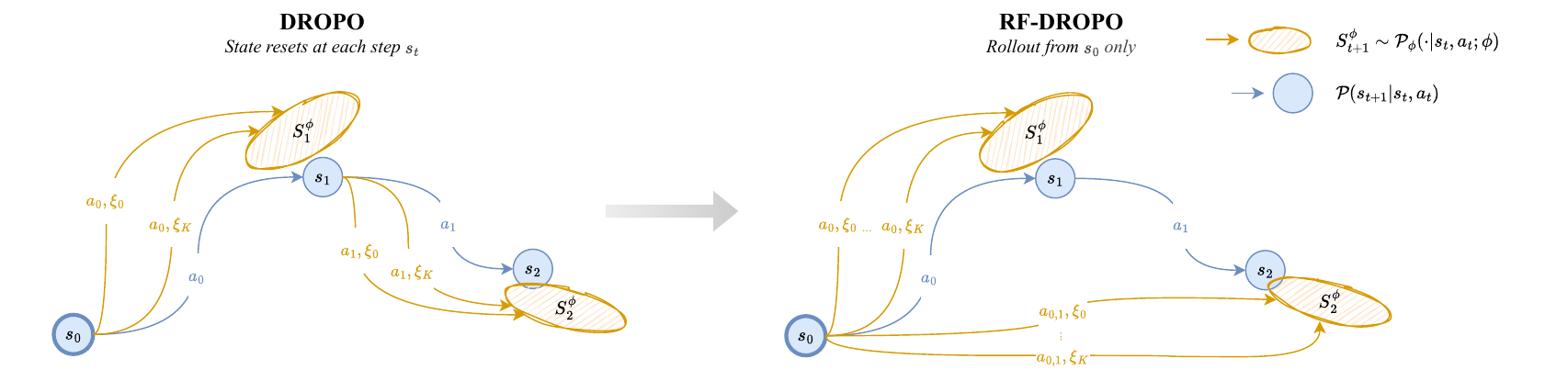}
    \caption{Overview of (left)
    DROPO~\citet{tiboni2023dropo}, which performs state resetting at each timestep to simulate one-step transitions, vs. (right) Reset-Free DROPO, which performs open-loop rollouts from the initial state $s_0$. In both cases, the likelihood of reaching each observed real-world state $s_{t+1}$ (blue circles) is estimated from a distribution of simulated transitions (yellow ovals) generated under sampled dynamics parameters $\xi_k$. Yellow arrows represent simulated transitions; blue arrows represent real transitions. Adapted from~\citet{tiboni2023domain}.}
    \label{fig:dropo_vs_rfdropo}
    \vspace{-6pt}
\end{figure*}

\subsection{Reset-free likelihood estimation}
\label{sec:rfdropo_likelihood}

Let \(\xi \in \mathbb{R}^{d}\) denote the vector of randomized simulator parameters, and let \(p_{\phi}(\xi)\) be the corresponding parameter distribution, parameterized by \(\phi\). In our implementation, \(p_{\phi}(\xi)\) is modeled as a product of \(d\) uncorrelated univariate Gaussian distributions, where \(\phi\) contains the means and standard deviations of all parameters. During optimization, these Gaussians are truncated to remain within the physically feasible search ranges.

Given a transition \((s_t,a_t,s_{t+1})\) from the target-domain dataset, reset-based methods such as DROPO estimate the likelihood of \(s_{t+1}\) by resetting the simulator to \(s_t\), applying \(a_t\), and comparing the resulting next state with the observed one. This requires that the full simulator state corresponding to \(s_t\) can be reconstructed accurately, which is generally impractical for soft robots.

RF-DROPO removes this requirement. Instead of resetting the simulator to each state, it starts from a known initial state \(s_0\), which is assumed to be identical in both the real-world and simulated environments, and executes the recorded action sequence \(a_{0:t} = (a_0,\dots,a_t)\) in open loop. For a fixed parameter realization \(\xi\), this induces the trajectory-conditioned transition density
\[
\mathcal{P}_{\xi}(s_{t+1}\mid s_0, a_{0:t}),
\]
that is, the probability of reaching \(s_{t+1}\) after executing the first \(t+1\) recorded actions from the initial state.

For each timestep \(t\), RF-DROPO evaluates the likelihood of the corresponding observed state \(s_{t+1}\) after replaying the complete recorded action sequence \(a_{0:t}\) from the shared initial state \(s_0\). Thus, each likelihood term is associated with one state along the trajectory, while the complete objective accumulates these terms over all observed timesteps.

Marginalizing over the parameter distribution gives
\[
\mathcal{P}_{\phi}(s_{t+1}\mid s_0, a_{0:t})
=
\int \mathcal{P}_{\xi}(s_{t+1}\mid s_0, a_{0:t})\, p_{\phi}(\xi)\, d\xi.
\]
RF-DROPO estimates \(\phi\) by maximizing the sum of the log-likelihood contributions of all observed states along the target-domain trajectory:
\begin{equation}
\label{eq:rf_dropo_objective_revised}
\phi^{*}
=
\arg\max_{\phi}
\sum_{t=0}^{T-1}
\log \mathcal{L}_t,
\qquad
\mathcal{L}_t
=
\mathcal{P}_{\phi}(s_{t+1}\mid s_0, a_{0:t}).
\end{equation}

The \textit{log-}likelihood is used for numerical stability.
Equation~\ref{eq:rf_dropo_objective_revised} therefore evaluates the full observed trajectory: one likelihood term is computed for every timestep \(t=0,\dots,T-1\), and the terminal state is only the final term in this sum.
This formulation coincides with reset-based one-step matching at \(t=0\), but differs fundamentally for \(t>0\): rather than evaluating each transition independently from a reconstructed \(s_t\), RF-DROPO evaluates whether the observed state \(s_{t+1}\) can be reached by replaying the entire preceding action sequence from the shared initial state. Figure~\ref{fig:dropo_vs_rfdropo} illustrates this difference.

Since the simulator is treated as a black box, the likelihood in Eq.~\ref{eq:rf_dropo_objective_revised} is estimated by Monte Carlo sampling. At each optimization step, we sample \(K\) parameter vectors \(\xi_k \sim p_{\phi}(\xi)\), roll out the simulator from \(s_0\) under the recorded action sequence.

For every timestep \(t\), the resulting states after replaying the sequence \(a_{0:t}\) provide the sample set
\[
\{s_{t+1}^{\xi_k}\}_{k=1}^{K}.
\]

We then approximate the distribution of the next state by a multivariate Gaussian,
\[
S_{t+1}^{\phi} \sim \mathcal{N}(\mu_t,\Sigma_t),
\]
whose empirical mean \(\mu_t\) and covariance \(\Sigma_t\) are computed from the simulated samples. For numerical stability, we add a small diagonal regularization term \(\epsilon I\) to \(\Sigma_t\). The resulting log-likelihood is
\begin{equation}
\label{eq:rfdropo_loglikelihood}
\log \mathcal{L}_t
=
-\frac{1}{2}\log |\Sigma_t|
-\frac{1}{2}(s_{t+1}-\mu_t)^\top \Sigma_t^{-1}(s_{t+1}-\mu_t),
\end{equation}
up to constant terms that do not affect the optimization.
Equation~\ref{eq:rfdropo_loglikelihood} is evaluated at every timestep, and the resulting terms are accumulated according to Eq.~\ref{eq:rf_dropo_objective_revised}.

The distribution parameters \(\phi\) are initialized from the chosen search ranges and optimized with a gradient-free optimizer. In our experiments, we use CMA-ES~\citep{hansen2006cma}. Modeling a distribution rather than a single point estimate is important in our setting, since it reduces the tendency toward overconfident solutions and yields a posterior that can be used directly for robust policy training via domain randomization.

\subsection{Horizon scheduling}
\label{sec:horizon_scheduling}

A central difficulty of reset-free inference is that open-loop rollouts accumulate simulation errors over time.
If long action sequences are compared too early during optimization, 
maximum likelihood estimation may fail due to compounding errors from
executing multiple consecutive actions, resulting in poor parameter guesses.

To mitigate this effect, RF-DROPO introduces \textit{horizon scheduling}. Rather than evaluating the full trajectory from the beginning of optimization, we restrict the objective to the first \(\tau\) transitions:
\[
\mathcal{L}^{(\tau)}(\phi)
=
\sum_{t=0}^{\tau-1}\log \mathcal{L}_t,
\qquad \tau \in \{1,\dots,T\}.
\]
The horizon \(\tau\) is then increased progressively during optimization. Intuitively, short horizons provide more local and less confounded matching signals in the early stages, while longer horizons incorporate more global trajectory information once the parameter estimates have become more reasonable. In this sense, horizon scheduling acts as a curriculum over trajectory length.

Any non-decreasing schedule can be used. In our experiments, we adopt the exponential schedule
\begin{equation}
\label{eq:schedule}
\tau(i)
=
T\left(1-\exp\left(-i\,\alpha\,\frac{2\log 10}{M}\right)\right),
\end{equation}
where \(i=0,\dots,M\) is the optimization iteration, \(M\) is the total number of iterations, and \(\alpha>0\) controls the horizon-growth rate. Unless otherwise stated, we set \(\alpha=1\). As discussed later in the experiments, this schedule is empirically motivated rather than theoretically optimal; its role is to stabilize optimization in long-horizon open-loop matching.

Algorithm~\ref{alg:rfdropo} summarizes the complete inference procedure.

\begin{algorithm}[t]
\SetAlgoLined
\SetKwInOut{Input}{Input}
\SetKwInOut{Output}{Output}

\Input{Dataset $\mathcal{D}=\{(s_t,a_t,s_{t+1})\}_{t=0}^{T-1}$,
initial parameter-distribution parameters $\phi$, Monte Carlo sample size $K$,
horizon schedule $\tau(i)$}
\Output{Inferred parameter distribution $p_{\phi^*}(\xi)$}

\For{$i = 0, \dots, M$}{
    Set current horizon $\tau \leftarrow \tau(i)$\;
    Sample $\xi_1,\dots,\xi_K \sim p_\phi(\xi)$\;
    Reset simulator(s) to the shared initial state $s_0$\;

    \For{$t = 0, \dots, \tau-1$}{
        Roll out action $a_t$ in open loop under
        $\xi_1,\dots,\xi_K$\;
        
        Record simulated states
        $\{s_{t+1}^{\xi_k}\}_{k=1}^{K}$\;
        
        Estimate $\mu_t,\Sigma_t$ from
        $\{s_{t+1}^{\xi_k}\}_{k=1}^{K}$\;
        
        Compute $\log \mathcal{L}_t$ using
        Eq.~\eqref{eq:rfdropo_loglikelihood}\;
    }

    Update $\phi$ by maximizing
    $\sum_{t=0}^{\tau-1}\log \mathcal{L}_t$\;
}

\caption{RF-DROPO inference with reset-free likelihood estimation and horizon scheduling.}
\label{alg:rfdropo}
\end{algorithm}

\subsection{Policy training}
\label{sec:policy_training}

Once inference converges, the optimized distribution \(p_{\phi^*}(\xi)\) is used as the domain-randomization distribution for policy learning in simulation. At the beginning of each training episode, a parameter vector \(\xi \sim p_{\phi^*}(\xi)\) is sampled and used to instantiate the simulator dynamics. A policy \(\pi_{\theta}(a\mid s)\) is then trained for the downstream control task with any standard RL algorithm. In our experiments, we use PPO~\citep{schulman2017proximal} without loss of generality. The offline dataset \(\mathcal{D}\) is used only for inference and is not reused during policy optimization.

\section{Experiments}
\label{sec:experiments}
With our experimental evaluation we seek to verify: i)~whether RF-DROPO accurately infers posterior distributions over dynamics parameters for deformable systems; (ii)~whether the inferred distributions support robust policy learning under nominal conditions and under moderate structural mismatch;
(iii)~how sensitive the method is to limited target-domain data, horizon-schedule selection, and uncertainty in the measured initial state;
(iv)~whether the method remains effective in additional simulated settings, including different soft-robot morphologies, simulation frameworks, and unmodeled contact-rich conditions; and
(v)~whether the resulting policies transfer reliably to the physical soft robot in zero-shot Sim2Real experiments.

The remainder of this Section is organized as follows. Section~\ref{sec:impl_details} describes the robotic platform, the tasks used for evaluation, and key implementation details. Section~\ref{sec:benchmarks} presents the benchmark methods and clarifies the scope of the comparison. Section~\ref{sec:sim2sim} presents the Sim2Sim experiments, including nominal evaluation, robustness analyses, sensitivity studies, and additional validation on a different soft-robot morphology.
Finally, Section~\ref{sec:sim2real} details the Sim2Real experiments,  demonstrating the effectiveness of RF-DROPO in bridging the reality gap on a physical soft robotic platform. 
Additional qualitative results are provided in Extension~1. Appendix~\ref{appendix:rigids} includes complementary rigid-robot experiments only to compare RF-DROPO with DROPO in a setting where accurate simulator resets are feasible.
Finally, in Appendix~\ref{appendix:cmaes} we present additional visualizations of the optimization process behind RF-DROPO based on the CMA-ES algorithm.

\subsection{\textbf{Robotic Platform, Tasks and Implementation Details}}
\label{sec:impl_details}
\subsubsection{\textbf{Robotic Platforms and Simulation Environments.}}
We consider two soft-robot platforms implemented in different simulation frameworks.

The main platform is the Trunk robot~\citep{coevoet2017optimization}, a
cable-driven continuum manipulator made of silicone. It is actuated by eight cables: four control the shorter proximal section, while the remaining four
span the full length of the robot, enabling complex S-shaped deformations. The Trunk environments are implemented in SOFA~\citep{allard2007sofa} through
SofaGym~\citep{schegg2022sofagym}, which provides a Gym-compatible interface for training RL agents and relies on the SoftRobots plugin \citep{coevoet2017software}.

For the Sim2Sim experiments in Section~\ref{sec:sim2sim}, the Trunk observation
is a 63-dimensional vector containing the Cartesian positions of 21 key points along its body. For the Sim2Real experiments, the observation is reduced to a
12-dimensional representation based on four tracked Trunk sections, as detailed in Section~\ref{subsec:exp_setup_real}. The action space consists of 16 discrete actions, each corresponding to the extension or retraction of one of the eight
cables by 5~mm.

To evaluate RF-DROPO on a different soft-robot morphology, actuation mechanism,
and simulation framework, we also consider a soft-worm locomotion environment implemented in the Genesis simulator\endnote{Genesis: A Generative and Universal Physics Engine for Robotics and Beyond.
\url{https://github.com/Genesis-Embodied-AI/Genesis}, 2024 \label{note:genesis}}. The worm is modeled as a deformable continuum body using Material Point Method particles and a Neo-Hookean muscle material model. It is
actuated through four muscle groups, one of which is driven in the current setup through a low-dimensional gait parameterization. The policy action space is
two-dimensional and controls the amplitude and phase shift of the actuation signal. The observation space is nine-dimensional and includes planar center-of-mass velocity, a body-axis estimate, mean height, the previous gait command, and the current gait phase.

\begin{figure*}[t]
    \centering
    \includegraphics[width=\textwidth]{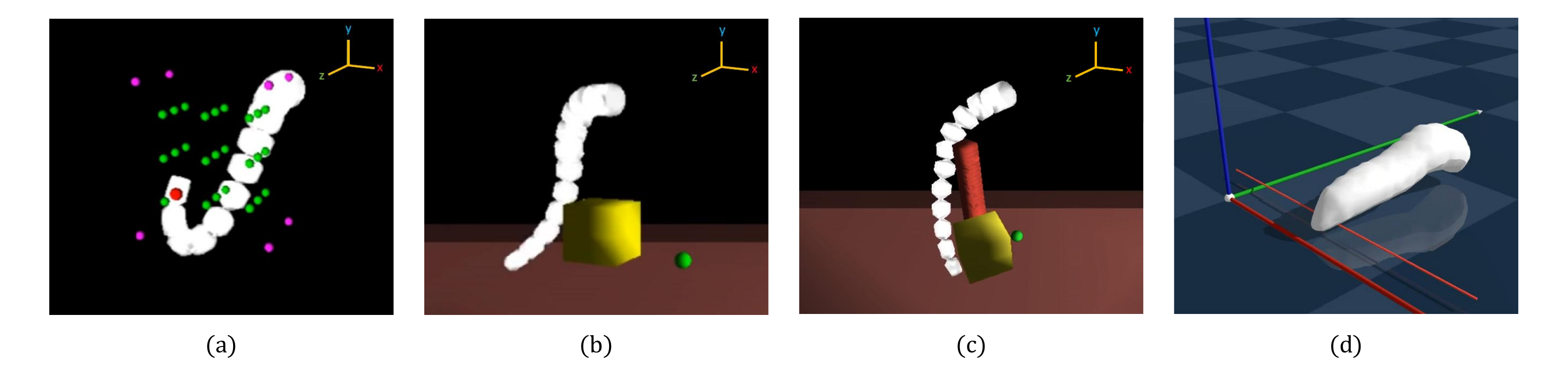}
    \caption{\textit{TrunkReach} (a), \textit{TrunkPush} (b), \textit{TrunkPushObstacle} (c), and \textit{Worm} (d). (a) Purple dots define the box of possible goal locations sampled at training time, green dots are 27 fixed target locations for evaluation, and the red dot marks the current goal. (b) Green dot indicates the desired target location for the pushed box. (c) \textit{TrunkPushObstacle} extends \textit{TrunkPush} by inserting a red obstacle in the scene, creating an additional unmodeled contact interaction absent during parameter inference.
    (d) The soft worm is controlled to produce forward locomotion. Panels (a) and (b) are adapted from~\citet{tiboni2023domain}.}
    \label{fig:tasks_overview}
    \vspace{-12pt}
\end{figure*}

\subsubsection{\textbf{Tasks and Reward Functions.}}
We evaluate the Trunk platform on three tasks.
In \textit{TrunkReach}, the agent controls the robot endpoint to reach a target sampled in Cartesian space. This task provides a low-contact, open-space setting
for assessing the accuracy and consistency of the inferred dynamics distributions.
In \textit{TrunkPush}, the Trunk must push a cube toward a desired goal location on a planar surface. Compared with \textit{TrunkReach}, this task introduces strongly
nonlinear and repeated contact interactions among the robot, the floor, and the manipulated object.

Finally, \textit{TrunkPushObstacle} extends \textit{TrunkPush} by adding an
obstacle to the scene. The obstacle is absent from the environment used to
collect the inference trajectory. The distributions inferred from the original
\textit{TrunkPush} setting are subsequently reused for policy training in the
modified environment. This experiment therefore evaluates whether the inferred
distributions remain useful for downstream policy learning under an additional
interaction that was not represented during inference.

Throughout all experiments, both in simulation and in the real-world setup, we use a consistent Cartesian coordinate system:
the X-axis points to the right, the Y-axis points upward, and the Z-axis points along the robot's main axis.

For the Trunk tasks, we adopt the dense distance-based shaping function used in prior visuomotor-control works~\citep{levine2016end, tiboni2023dropo}:
\[
r(d)=-\alpha d^2-b\log(d^2+\beta),
\]
where \(d\) denotes the Euclidean distance to the target. The quadratic and logarithmic terms play complementary roles. The quadratic component dominates
at larger distances and encourages global progress toward the target, whereas the logarithmic component provides finer discrimination among small residual
errors near the goal. The positive constant \(\beta\) keeps the logarithmic term finite and smooth at \(d=0\). The same reward formulation is used for all
compared methods.

For \textit{TrunkReach} , $d$ is the distance between the tip of the robot and the target.
For \textit{TrunkPush} and \textit{TrunkPushObstacle}, $d$ is the distance between the center of mass of the cube and the target, projected on the xz-plane.
The reward is then rescaled to the interval \([0,1]\) according to the initial target distance. We also apply a small initial penalty $\delta=0.05$ to encourage exploration.
We use  $\alpha = 0.006$, $\beta = 0.001$, and $b = 500$ in all Trunk experiments.

The \textit{Worm} task evaluates forward locomotion of the deformable robot.
This additional experiment is intended to provide evidence of broader applicability on different soft-robot morphologies and simulators, rather than to replace the Trunk benchmarks that remain the main evaluation setting.

The reward is defined as
\begin{equation*}
r_t = w_{\text{forward}} \Delta y_{\text{tip}} - \mathcal{R}_t,
\end{equation*}
where \(\Delta y_{\text{tip}}\) is the signed forward displacement of the robot tip, and \(\mathcal{R}_t\) includes penalties on control effort, gait-command smoothness, lateral drift, upward motion, and body elevation. Overall, this shaping encourages smooth and stable forward crawling. In all experiments, we use \(w_{\text{forward}}=3\).

The three Trunk tasks, together with the Worm task, are illustrated in
Figure~\ref{fig:tasks_overview}.
Additional qualitative snapshots illustrating task execution for all considered environments are reported in Appendix~\ref{appendix:tasks_visualizations}.

 \subsubsection{\textbf{Domain Randomization.}}
One of the main contributions of this work is the investigation of the randomization of typical elastic parameters in soft materials. Although we initially introduced this randomization in our preliminary work~\citep{tiboni2023domain}, this study provides a more detailed and exhaustive analysis.
Specifically, we focus on two key properties commonly employed to characterize soft materials, namely Young's modulus and Poisson's ratio.
Young's modulus quantifies the stiffness of the material under tensile
or compressive loading, with higher values corresponding to
greater stiffness and smaller deformations for a given force. Poisson's ratio measures the lateral contraction when a material is stretched longitudinally and also provides an indication of the material’s compressibility.
For simulation experiments, realistic and feasible values are used to set the nominal values for the target domains and the search space ranges used to infer the dynamics distribution, based on official datasheets and previous studies~\citep{johnston2014mechanical, boonvisut2012estimation}. 
For silicone-based materials such as the Trunk used in our experiments, the Poisson’s ratio is expected to be close to incompressibility ($\approx0.49$). However, from a numerical standpoint, values too close to this limit can lead to instabilities in the FEM solver. Therefore, we adopt a slightly lower nominal value, as is common practice in FEM-based soft robotics simulation~\citep{coevoet2017software}.
In addition to elastic properties, we apply Domain Randomization to other dynamics parameters, including friction coefficient, Trunk mass, and cube mass. 
The Genesis worm experiment uses as nominal elastic parameters values those reported in the official implementation, and a reduced randomization space including Young's modulus and Poisson's ratio only, as discussed in Section~\ref{sec:worm}.
A full description of the randomization space for the different tasks is reported in Table~\ref{tab:dr_parameters}. 
To support optimization during inference, the means $\mu_i$ of each parameter are linearly normalized to a common range to ensure scale compatibility across parameters. Similarly, the standard deviations $\sigma_i$ are normalized in log-space, allowing 
for stable and comparable updates during optimization.

\begin{table}[t]
\centering
\caption{Domain Randomization dynamics parameters for the \textit{TrunkReach}, \textit{TrunkPush}, \textit{TrunkPushObstacle}, and \textit{Worm} tasks. The search space is reported in $[min, max]$ format, and ground-truth values from the simulated target domain $\xi^{GT}$ are also provided.}
\label{tab:dr_parameters}
\setlength{\tabcolsep}{4pt}
\renewcommand{\arraystretch}{1.1}
\resizebox{\columnwidth}{!}{%
\begin{tabular}{lccc}
\hline
\multicolumn{1}{c}{\textbf{Task}} &
\textbf{Dynamic Parameter} &
\textbf{\begin{tabular}[c]{@{}c@{}}Target value \\ $\xi^{GT}$\end{tabular}} &
\textbf{\begin{tabular}[c]{@{}c@{}}Search space \\ {[}min, max{]}\end{tabular}} \\ \hline

& Trunk mass {[}$\mathrm{kg}${]} & 0.42 & {[}0.005, 1{]} \\
\textit{TrunkReach} & Poisson's ratio & 0.45 & {[}0.4, 0.5{)} \\
& Young's modulus {[}$\mathrm{kg}/(\mathrm{mm}\cdot\mathrm{s}^2)${]} & 4500 & {[}2000, 7000{]} \\ \hline

& Cube mass {[}$\mathrm{kg}${]} & 0.05 & {[}0.005, 1{]} \\
& Friction coefficient & 0.3 & {[}0.01, 1{]} \\
\begin{tabular}[c]{@{}l@{}}\textit{TrunkPush} and\\ \textit{TrunkPushObstacle}\end{tabular}
& Trunk mass {[}$\mathrm{kg}${]} & 0.42 & {[}0.005, 1{]} \\
& Poisson's ratio & 0.45 & {[}0.4, 0.5{)} \\
& Young's modulus {[}$\mathrm{kg}/(\mathrm{mm}\cdot\mathrm{s}^2)${]} & 4500 & {[}2000, 7000{]} \\ \hline

\textit{Worm} & Poisson's ratio & 0.45 & {[}0.4, 0.5{)} \\
& Young's modulus {[}$\mathrm{kg}/(\mathrm{mm}\cdot\mathrm{s}^2)${]} & 5000 & {[}2000, 7000{]} \\ \hline

\end{tabular}%
}
\end{table}

\subsubsection{\textbf{Training Details.}}
In all experiments, we use PPO~\citep{schulman2017proximal} to train RL policies in simulation. 
The actor and critic are represented as fully connected neural networks, with 3 hidden layers of 512 neurons each and hyperbolic tangent activation functions.
We employ the Adam optimizer with mini-batches of 144 transitions to update the network parameters and a learning rate of $10^{-4}$.
Each policy is trained for 2M timesteps in all experiments. 
The additive homoscedastic
variance hyperparameter $\epsilon$ is fixed at $10^{-4}$.

\subsection{\textbf{Benchmark Methods}}
\label{sec:benchmarks}
To assess the capabilities of RF-DROPO, we compare it with three baseline approaches. Our comparison focuses on the setting addressed in this paper: \emph{offline} adaptive domain randomization for \emph{zero-shot} Sim2Real transfer, where adaptation is performed through inference of a distribution over simulator parameters and policy learning is handled by a model-free RL pipeline. This setting is particularly relevant for soft-robot applications, where real-world interaction is expensive, slow, and difficult to reset reliably. Under these assumptions, UDR provides a standard non-adaptive DR baseline, while BayesSim and NPDR are representative alternatives for inferring parameter distributions from target-domain observations.

\subsubsection{\textbf{UDR.}}
Uniform Domain Randomization (UDR), also referred to as Static Domain Randomization, is the only DR strategy commonly adopted in prior work on soft robot control~\citep{liu2020learning, centurelli2022closed, li2022towards, iyengar2023sim2real, jitosho2023reinforcement, alessi2024pushing, hsiao2025hovering}. To fairly benchmark UDR, we avoid manually tuning the randomization ranges — a process that would be subjective and hard to generalize across tasks. Instead, following the procedure of previous works~\citep{muratore2021data, tiboni2023dropo}, we generate multiple UDR configurations by randomly sampling lower and upper bounds for the uniform distributions of each parameter, within the global search space considered for all ADR methods.
For each sampled configuration, we train a separate policy using UDR. Final results are averaged over 10 such randomly sampled UDR policies, effectively simulating a random search over Domain Randomization settings and providing a fair estimate of UDR performance.

\subsubsection{\textbf{BayesSim.}}
BayesSim~\citep{ramos2019bayessim} is an offline ADR method that performs simulation parameter inference through likelihood-free Bayesian inference. Given a prior $p(\xi)$ over the simulation parameters $\xi$, and a generative simulator that produces synthetic observations $x_s$ from sampled parameters, BayesSim learns an approximation of the posterior $p(\xi \mid x_r)$, where $x_r$ represents observations from the real world.
To achieve this, BayesSim trains a neural density estimator $q_\phi(\xi \mid x)$ — typically a Mixture Density Network~\citep{bishop1994mixture} — using synthetic $(\xi_i, x_{s,i})$ pairs generated via the simulator. This enables Bayesian reasoning over $\xi$ without requiring access to an explicit likelihood function.
\\
In contrast, RF-DROPO adopts a maximum likelihood formulation, optimizing $p_\phi(\xi)$ to directly maximize the likelihood of observed transitions under the simulated dynamics, which has been empirically shown to improve parameter inference~\citep{tiboni2023dropo}. Moreover, BayesSim assumes to know the policy used to generate the real-world data, which may not be available for human-collected or offline datasets. Following~\citet{tiboni2023dropo}, we adapt BayesSim to our setting by replaying the recorded action sequence from the demonstrations during inference, instead of executing the policy.
\\
In our experiments, we implement both BayesSim variants using the original open-source code~\endnote{F. Ramos. Bayes Sim - Adaptive Domain Randomization via probabilistic inference for robotics simulators. \url{https://github.com/rafaelpossas/bayes_sim}, 2019}.
We test two density-estimation architectures: Mixture Density Neural Network (MDNN) and Mixture of Density Random Fourier Features (MDRFF), reporting results from the better-performing variant. 
Notably, MDRFF often exhibited instability, occasionally producing parameter estimates far outside the plausible physical range.
Although BayesSim naturally models the posterior as a mixture of Gaussians, we report performance based on a single-Gaussian approximation extracted from the dominant mode, since the posterior is often concentrated in a single mode.
    
\subsubsection{\textbf{NPDR.}}

Neural Posterior Domain Randomization (NPDR)~\citep{muratore2022neural} is an online likelihood-free ADR method that estimates a posterior distribution over simulation parameters using Bayesian inference. NPDR builds upon Sequential Neural Posterior Estimation (SNPE-C)~\citep{greenberg2019automatic}, a simulation-based inference algorithm that uses normalizing flows~\citep{kobyzev2020normalizing} to approximate the posterior $p(\xi \mid x_{\text{obs}})$, where $x_{\text{obs}}$ is a summary representation of real-world trajectories.
The use of normalizing flows allows NPDR to model complex, multimodal, and correlated distributions over dynamics parameters without restrictive assumptions on their form. Compared to BayesSim, which typically uses a Mixture Density Network (MDN), NPDR provides greater flexibility and expressiveness in posterior modeling.
\\
NPDR operates in an online loop: at each iteration, it infers a posterior over parameters, samples environments from this distribution, and retrains the policy accordingly. This requires repeated policy optimization and interactions with the simulation during the inference process. To enable a fair comparison with other offline methods, we adapt NPDR to operate in a fully offline setting by disabling online policy retraining and using a playback policy that replays pre-recorded trajectories. Our implementation builds on the official \texttt{SimuRLacra} framework~\endnote{F. Muratore. SimuRLacra - A Framework for Reinforcement Learning from Randomized Simulations. \url{https://github.com/famura/SimuRLacra}, 2020}, and uses the \texttt{sbi} toolkit~\citep{tejero2020sbi} for SNPE-C inference.
\\
In contrast, RF-DROPO directly optimizes a maximum-likelihood objective by replaying real-world action sequences in open-loop simulations. It models a diagonal Gaussian distribution over independent parameters and avoids iterative policy retraining, making it more data-efficient and applicable under partial observability. While NPDR offers a richer posterior representation, RF-DROPO provides a simpler and more scalable approach that better suits low-data settings and domains where full observability or closed-loop policy execution is impractical during the optimization phase.

We note that other Sim2Real method families, such as classical model-based visual-feedback controllers or online adaptation methods, are relevant in the broader literature but rely on different assumptions. In particular, model-based visual-servoing approaches depend on explicit analytical models or control pipelines that lie outside our simulator-based, model-free setting. Online adaptation methods instead assume repeated target-domain interaction during optimization, while our focus is on offline adaptive domain randomization from a fixed real-world dataset, potentially without access to the data-collection policy or the real setup. We therefore regard these approaches as complementary rather than directly comparable in the experimental setting considered here.

\subsection{\textbf{Sim2Sim Experiments}}
\label{sec:sim2sim}
In this first group of experiments, we evaluate RF-DROPO in controlled simulated settings to assess its ability to infer useful distributions over dynamics parameters for downstream policy training under domain shift.
We consider a \textit{source} environment where a policy is trained using Domain Randomization, and a \textit{target} simulator with fixed and unknown ground-truth dynamics parameters $\xi^{GT}$, different from those encountered during training.
In this \textit{Sim2Sim} setting, the goal of ADR methods is to infer a parameter distribution $p_\phi(\xi)$ that assigns high probability to dynamics consistent with the target environment, so that policies trained with the resulting distribution transfer effectively to the target simulator. This setting provides a controlled and inexpensive testbed for evaluating both parameter inference and downstream policy robustness before moving to real-world deployment.

We begin with the nominal TrunkReach and TrunkPush benchmarks, and then extend the analysis with additional controlled studies on structural mismatch, horizon-schedule sensitivity, limited-data regimes, initial-state uncertainty, a contact-rich unmodeled-obstacle setting, and a different soft-robot morphology in the Genesis simulator.

\subsubsection{\textbf{Experimental Setup.}}
We state implementation details for the different tasks. Unless otherwise stated, a single trajectory $\mathcal{D}$ of 100 timesteps (5~s wall time) is provided as input to the inference methods.
The trajectory is collected in each target environment by rolling out a partially trained policy that does not necessarily complete the task, but provides sufficiently rich interactions to inform the dynamics estimation.
In principle, collecting more data may improve inference accuracy. However, in our setting a single informative trajectory is already sufficient to obtain reliable estimates while maintaining manageable computational cost. As discussed in Appendix~\ref{appendix:comp_time}, the overall wall-clock cost is dominated mainly by the underlying soft-body simulator rather than by the RF-DROPO optimization procedure itself. We also analyze more limited-data regimes in Section~\ref{sec:data_efficiency}.
It is also worth noting that $\mathcal{D}$ does not need to include state-transition pairs yielding high rewards, 
but only sufficiently informative data to estimate the desired dynamics parameters (e.g., through contact events or deformations).

For each inference algorithm (i.e., RF-DROPO, BayesSim and NPDR) we execute dynamics inference with 5 different seeds,
followed by policy training, and finally evaluate each learned policy in the target domain.
In addition, we compare the results of policy training with a Uniform Domain Randomization (UDR) baseline averaged over 10 runs employing uniform distribution bounds randomly sampled from the search space in Table~\ref{tab:dr_parameters}. We finally compare all the previous methods with an oracle policy directly learned in the target domain using the ground-truth dynamics parameters, indicated as \textit{Target} policy.
The aim of this comparison is to provide a maximum theoretical performance by considering the ideal agent behavior when the source domain exactly corresponds to the target domain with perfect transfer and no reality gap.

\subsubsection{\textbf{Parameter Identification and Policy Transfer.}}
\label{sec:point_estimate_sim}

\begin{figure}[t]
    \centering
    \includegraphics[width=0.9\linewidth]{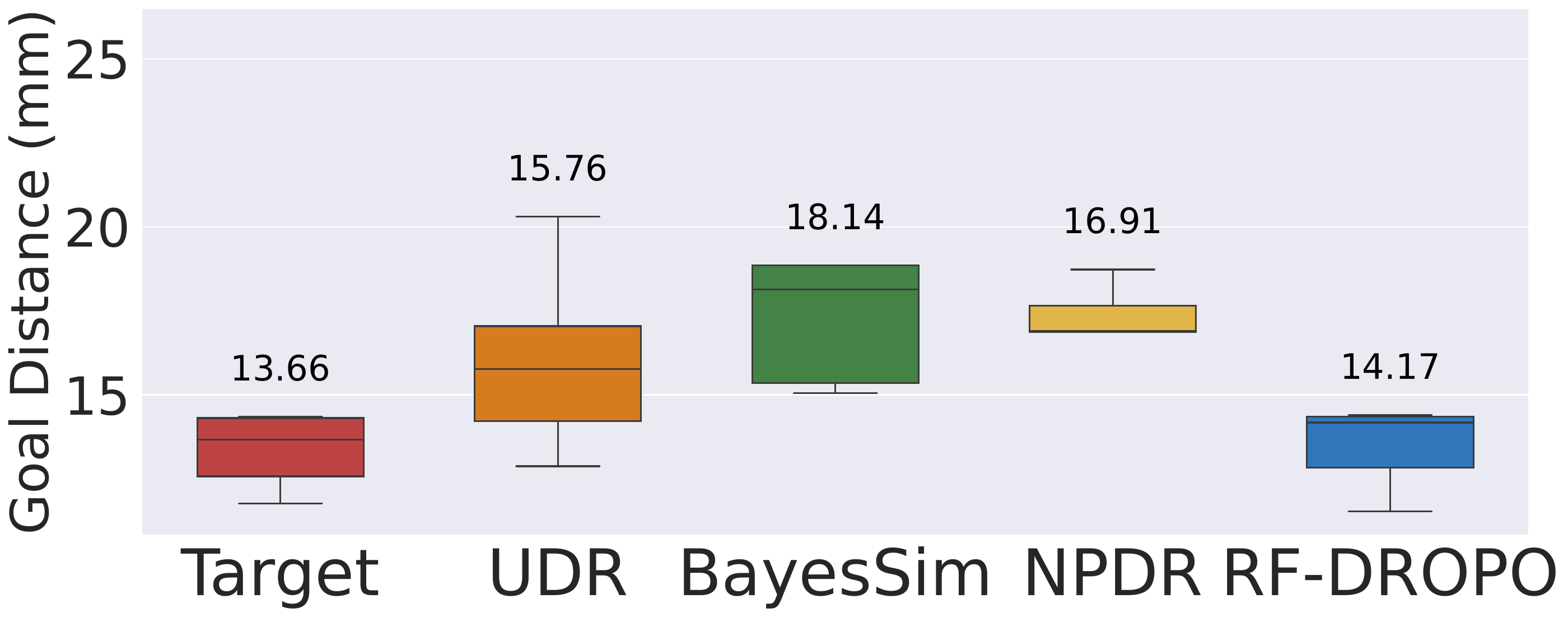}
    \vspace{-2pt}
    \caption{\textit{TrunkReach} task. Evaluation on the nominal target domain in terms of distance from the goal position (lower is better). Distribution of results aggregated from runs with 5 different seeds. Numerical annotations report the median policy-level distance.
    }
    \label{fig:trunkreach_policy}
    \vspace{-10pt}
\end{figure}

\begin{figure}[t]
    \centering
    \includegraphics[width=0.9\linewidth]{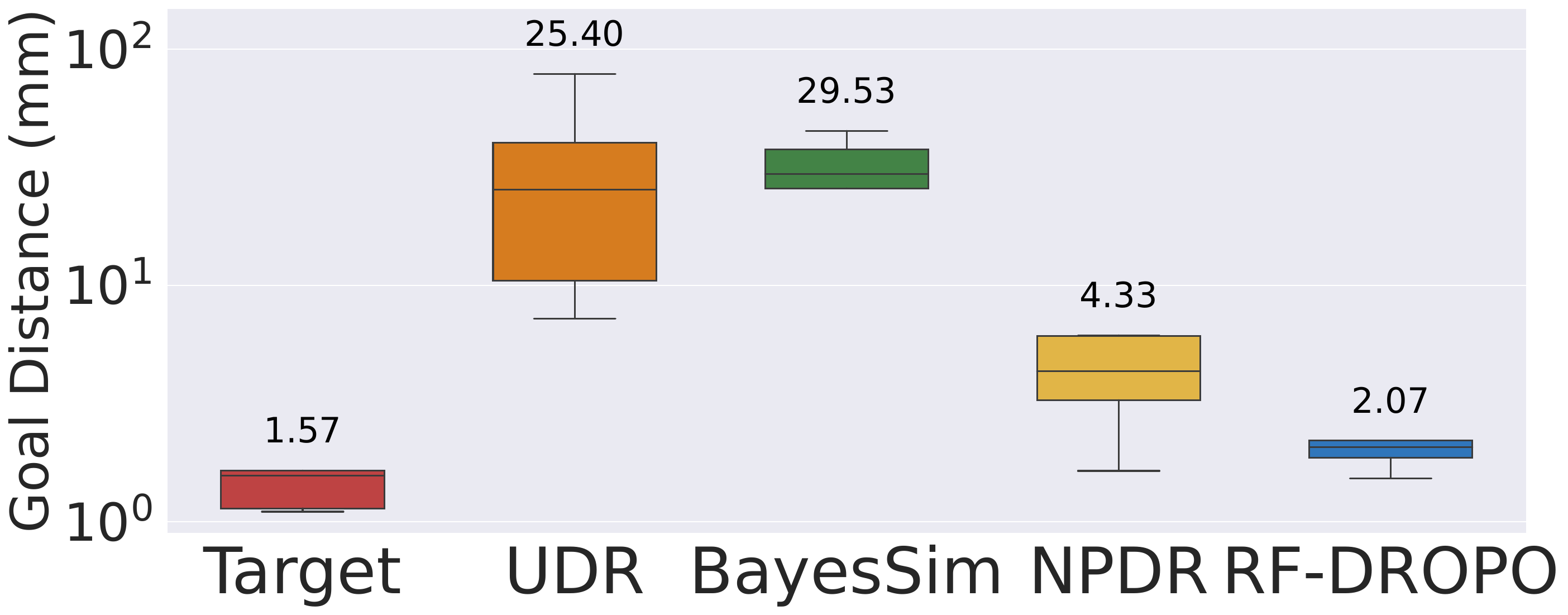}
    \vspace{-2pt}
    \caption{\textit{TrunkPush} task. Evaluation on the nominal target domain in terms of distance from the goal position (lower is better). Distribution of results aggregated from runs with 5 different seeds. Numerical annotations report the median policy-level distance. Y-axis in log-scale for better readability.}
    \label{fig:trunkpush_policy}
    \vspace{-10pt}
\end{figure}

We first compare RF-DROPO with the ADR baselines, BayesSim and NPDR, on the nominal \textit{TrunkReach} and \textit{TrunkPush} target domains, evaluating both the quality of the inferred parameter distributions and the performance of the resulting policies after training with Domain Randomization. Table~\ref{tab:mse_inference} reports the inference results, while Figures~\ref{fig:trunkreach_policy} and~\ref{fig:trunkpush_policy} show the downstream policy performance in the corresponding target environments.

After the nominal evaluation, we consider \textit{TrunkPushObstacle} as an
additional transfer test. In this condition, the distributions inferred from
the original \textit{TrunkPush} trajectories are reused for policy training in
a modified environment containing an obstacle that was absent during
inference.

We quantitatively evaluate the inference quality of each method using the mean squared error (MSE) between the ground-truth parameters \(\xi^{GT}\) and samples \(\hat{\xi}\) drawn from the inferred parameter distribution \(p_{\phi^*}(\xi)\). The metric is defined as:
\begin{equation}
\text{MSE} = \mathbb{E}_{\hat{\xi} \sim p_{\phi^*}(\xi)}\left[ ||\hat{\xi} - \xi^{GT}||^2_2\right], \quad \hat{\xi}, \xi^{GT} \in \mathbb{R}^d .
\end{equation}
This quantity measures how well the inferred distribution fits around the true dynamics parameters.
Specifically, since RF-DROPO and BayesSim assume that samples \(\hat{\xi}\) are drawn from Gaussian-like distributions, we can compute the MSE through the bias-variance decomposition~\endnote{Given the parametrization $\phi^* = (\hat{\mu}, \hat{\Sigma})$, the closed-form solution can be expressed as $\text{MSE} = Tr(\hat{\Sigma}) + ||\hat{\mu} - \xi^{GT}||^2_2$}. 
Conversely, NPDR estimates a non-parametric posterior using neural density estimation.
Therefore, in this case we compute the MSE by applying a Monte Carlo sampling from the estimated distribution with 10,000 samples $\hat{\xi} \sim p_{\phi^*}(\xi)$.
We perform the inference phase for each algorithm using 5 different seeds, and report the aggregate results in Table \ref{tab:mse_inference} in terms of mean and standard deviation of the MSE for the different runs.

\paragraph{\textbf{TrunkReach}}
In the \textit{TrunkReach} task, RF-DROPO consistently achieves the most accurate parameter estimates among the compared ADR methods (see Table~\ref{tab:mse_inference}).

For the policy evaluation in Figure~\ref{fig:trunkreach_policy}, each
independently trained policy is tested on the same 27 fixed target positions and is represented by its average final goal distance across those targets. The figure therefore summarizes variability across independent inference and policy-training runs.

All evaluated methods produce policies with relatively low final errors in this comparatively simple, low-contact task. However, RF-DROPO yields the lowest median distance among the transfer methods and a compact interquartile range, with a distribution closely aligned with the oracle \textit{Target} policy.
UDR and NPDR exhibit higher median errors, while BayesSim shows the largest variability across independent runs.

Although the inferred-parameter MSE remains non-negligible, the resulting RF-DROPO policies approach the performance of the oracle policy trained directly with the ground-truth dynamics. This indicates that the residual parameter estimation error does not prevent effective transfer in the \textit{TrunkReach} setting.
A statistical analysis of the policy-level results in
Figure~\ref{fig:trunkreach_policy} is reported in
Appendix~\ref{appendix:trunkreach_statistics}.

\begin{table}[t]
\centering
\caption{Posterior parameter estimation performance for the \textit{TrunkReach} and \textit{TrunkPush} tasks. The metric quantifies how well the inferred distributions fit the target values for each method. Results are reported as mean and standard deviation $(\mu \pm \sigma)$ over 5 different seeds.}
\label{tab:mse_inference}
\resizebox{0.8\columnwidth}{!}{%
\begin{tabular}{lcc}
\hline
\multicolumn{1}{c}{\textbf{Task}} & \textbf{Method} & \textbf{$MSE_{\text{tot}}$} \\ \hline
              & BayesSim       & 1.66E+01 $\pm$ 2.96E-01  \\
\textit{TrunkReach}                                   & NPDR           & 8.38E+00 $\pm$ 3.22E+00  \\
                                  & RF-DROPO       & \textbf{1.70E+00 $\pm$ 1.93E+00 } \\ \hline
                & BayesSim       & 2.55E+01 $\pm$ 5.14E+00   \\
\textit{TrunkPush}                                  & NPDR           & 1.71E+00 $\pm$ 1.72E-01   \\
                                  & RF-DROPO       & \textbf{ 6.22E-01 $\pm$ 3.37E-01 }  \\ \hline
\end{tabular}%
}
\end{table}

\paragraph{\textbf{TrunkPush}}
In the more challenging \textit{TrunkPush} task, characterized by highly non-linear dynamics and frequent contact interactions, the differences between inference methods become more evident. For this task, we extend the DR parameter set by including two additional properties, i.e., the cube mass and the friction coefficient.
As reported in Table~\ref{tab:mse_inference}, RF-DROPO achieves the lowest inference error across all parameters, consistently outperforming the considered baselines.

\begin{figure*}[t]
\centering
    \includegraphics[width=0.95\linewidth]{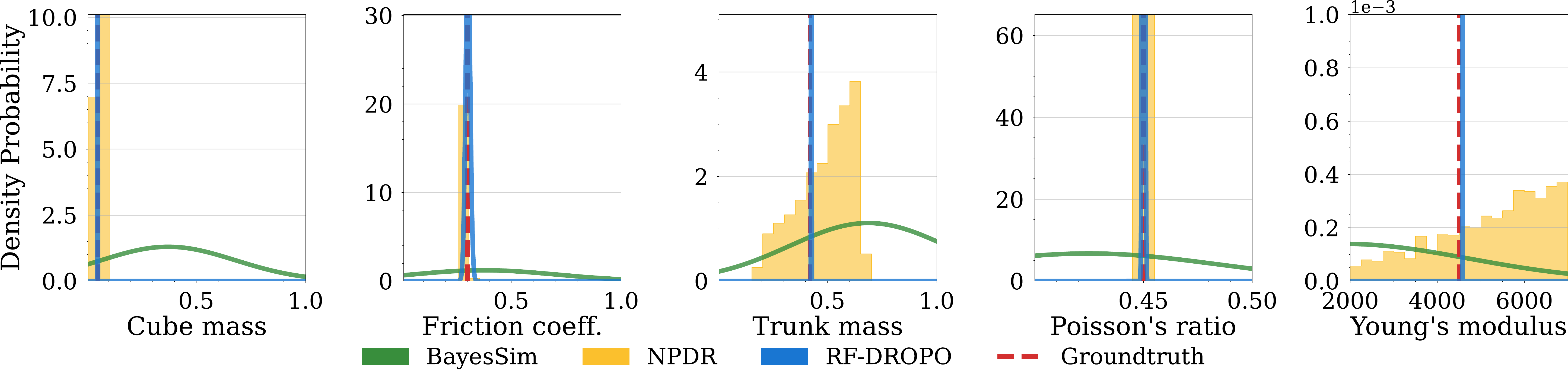}
    \vspace{-2pt}
\caption{Inference comparison between methods for the \textit{TrunkPush} task. RF-DROPO is the only method capable of accurately estimating all the dynamics parameters. BayesSim typically infers significantly wide distributions, often far from the ground-truth values. NPDR performs well on some parameters but infers large and shifted distributions for others (especially Trunk mass and Young's modulus), failing to correctly infer all the nominal dynamics parameters.}
\label{fig:inference_comparison}
\end{figure*}

To further illustrate these differences, Figure~\ref{fig:inference_comparison} shows the inferred distributions over dynamics parameters. RF-DROPO produces well-concentrated distributions centered around the ground-truth values, indicating both confidence and high estimation accuracy. In contrast, BayesSim converges to broader distributions that are often biased away from the true values. NPDR performs well on some parameters (e.g., friction coefficient and Poisson's ratio), but fails on others such as Trunk mass and Young's modulus.
This variability can be attributed to differences in parameter identifiability and the methods’ inference mechanisms: parameters with more direct and immediate effects on the observed states are inherently easier to infer. NPDR relies on a learned inference network, which can be sensitive to how clearly each parameter influences observable outcomes under a specific policy. RF-DROPO, by directly maximizing trajectory likelihood, adaptively focuses on transitions that are informative for each parameter.
Moreover, while RF-DROPO produces narrow distributions, this is not in contradiction with the Domain Randomization principle. The goal is not to randomize broadly, but to reflect the uncertainty conditioned on available data. In scenarios where the offline trajectory is highly informative, the resulting posterior may validly concentrate near the ground-truth, supporting both efficient training and robust policy transfer.
Additional visualizations showing the evolution of RF-DROPO’s inferred distributions across optimization iterations are included in Appendix~\ref{appendix:inferences_visualization}.

Finally, in Figure~\ref{fig:trunkpush_policy}, we report the performance of the learned policies in the target domain for the \textit{TrunkPush} task. 
In this harder contact-rich setting, the quality of parameter inference has a much stronger impact on transfer performance.
On average, UDR fails to generalize in this contact-rich scenario, highlighting its limitations in capturing complex dynamics through static parameter randomization. BayesSim also performs poorly, which can be attributed to its lower-quality parameter inference, particularly in estimating contact-sensitive properties such as friction. NPDR achieves moderately better results due to more accurate inference of a subset of the domain parameters — specifically, friction and Poisson's ratio — which are critical in shaping the physical interaction between the manipulator and the object.
Overall, RF-DROPO consistently outperforms all baselines, leading to robust policies that transfer effectively to the target domain and achieving a performance level comparable to that of the oracle policy trained directly in the target environment.
\paragraph{\textbf{Transfer to TrunkPushObstacle}}
We additionally evaluate whether the parameter distributions inferred in
the nominal TrunkPush setting remain useful in a related downstream task with additional contact interactions. In TrunkPushObstacle, an obstacle is inserted into the original scene, as shown in
Figure~\ref{fig:tasks_overview}-c. The obstacle is absent from the trajectories used for parameter inference. For each method, we therefore reuse the distribution inferred from the original \textit{TrunkPush} data and train a new policy in the modified \textit{TrunkPushObstacle} environment. The obstacle is not represented during parameter inference and is therefore treated as an unmodeled interaction at that stage. This experiment should not be interpreted as
direct transfer of a policy trained in TrunkPush. Rather, it evaluates whether the inferred dynamics distribution remains informative for policy learning in a related, more contact-rich setting involving additional interactions not represented during inference.

\begin{figure}[t]
    \centering
    \includegraphics[width=0.9\linewidth]{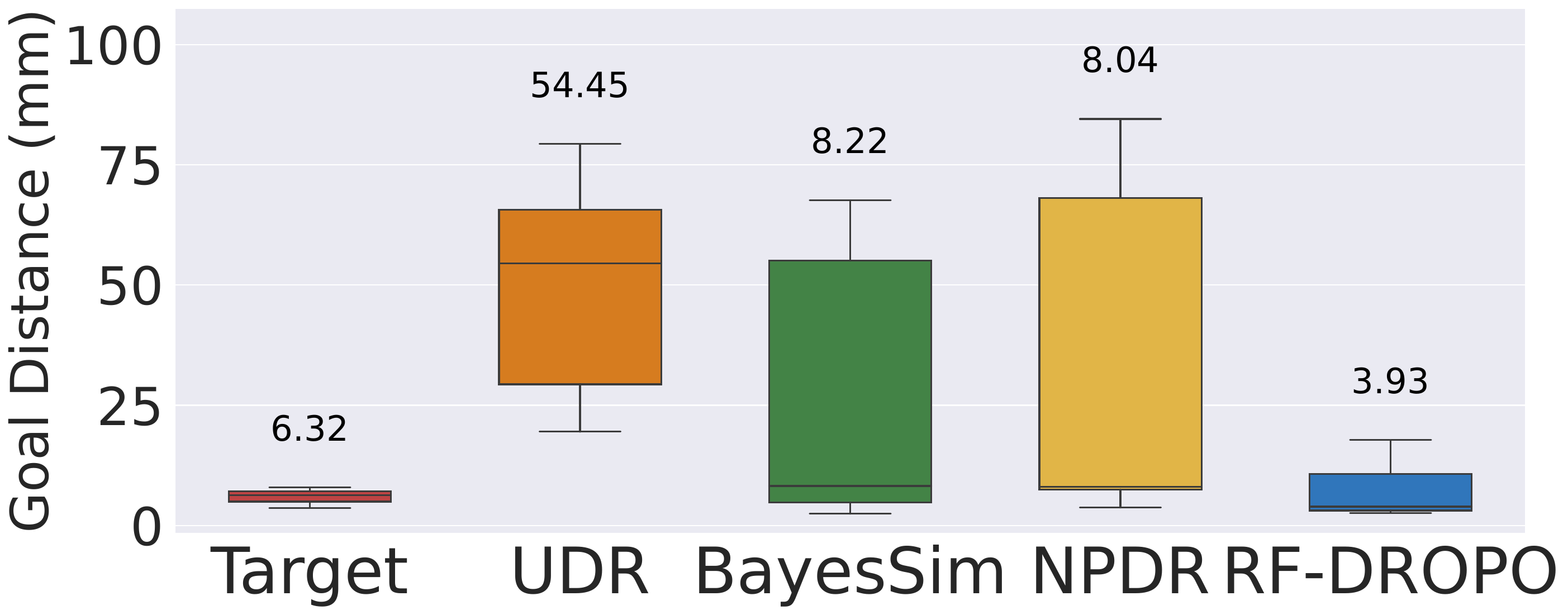}
    \vspace{-2pt}
    \caption{\textit{TrunkPushObstacle} task. Evaluation on the nominal target domain in terms of distance from the goal position (lower is better). Distribution of results aggregated from runs with 5 different seeds. Numerical annotations report the median policy-level distance.}
    \label{fig:trunkpush_obstacle_policy}
    \vspace{-10pt}
\end{figure}

Figure~\ref{fig:trunkpush_obstacle_policy} reports the downstream policy performance in terms of final cube-to-goal distance. When the inferred
distributions are reused for policy training in \textit{TrunkPushObstacle}, RF-DROPO yields the lowest final distance among the compared inference-based methods and remains closest to the oracle Target policy. It also exhibits lower variability than UDR, BayesSim and NPDR in this more challenging contact-rich setting. Overall, these results provide evidence that RF-DROPO infers parameter distributions that remain useful beyond the environment in which inference data
were collected, supporting effective policy learning even in downstream settings with additional contact interactions that were not modeled during parameter inference.

Visual results of the simulated \textit{TrunkReach}, \textit{TrunkPush}, and
\textit{TrunkPushObstacle} tasks across methods are provided in Extension~1.

\subsubsection{\textbf{
Robustness under Structural Mismatch.
}}

\label{sec:unmodeled}
We introduce a more challenging setting for the \textit{TrunkPush} task, designed to assess the robustness of ADR methods under \emph{structural mismatch} between the target domain and the simulator used for inference. In many practical scenarios, the simulation model is necessarily an approximation of the real system, and not all physical properties of the robot or the environment can be measured, modeled, or randomized.
This issue is particularly relevant in soft robotics, where elastic properties are difficult to identify precisely~\citep{johnston2014mechanical, boonvisut2012estimation}.

To emulate this realistic limitation, we deliberately exclude one key elasticity parameter from the Domain Randomization process and fix it to an incorrect value during inference. Specifically, we consider two settings in which either Young's modulus or Poisson's ratio is fixed to an incorrect value, while the other parameters are inferred by the ADR methods. 
In this setting, since the simulator is then structurally unable to represent the true target dynamics exactly, the inferred distributions cannot be interpreted as accurate posteriors over the ground-truth parameters. Instead, the remaining parameters must adapt to compensate for the modeling error, in order to produce simulated trajectories that resemble those from the target domain. Therefore, in this section the goal is to investigate how sensitive policy transfer is to the misspecification of these elasticity parameters and to evaluate the robustness of different ADR methods in coping with such modeling limitations, rather than through parameter-estimation accuracy.

\begin{figure}[tb]
    \centering
    \includegraphics[width=1\linewidth]{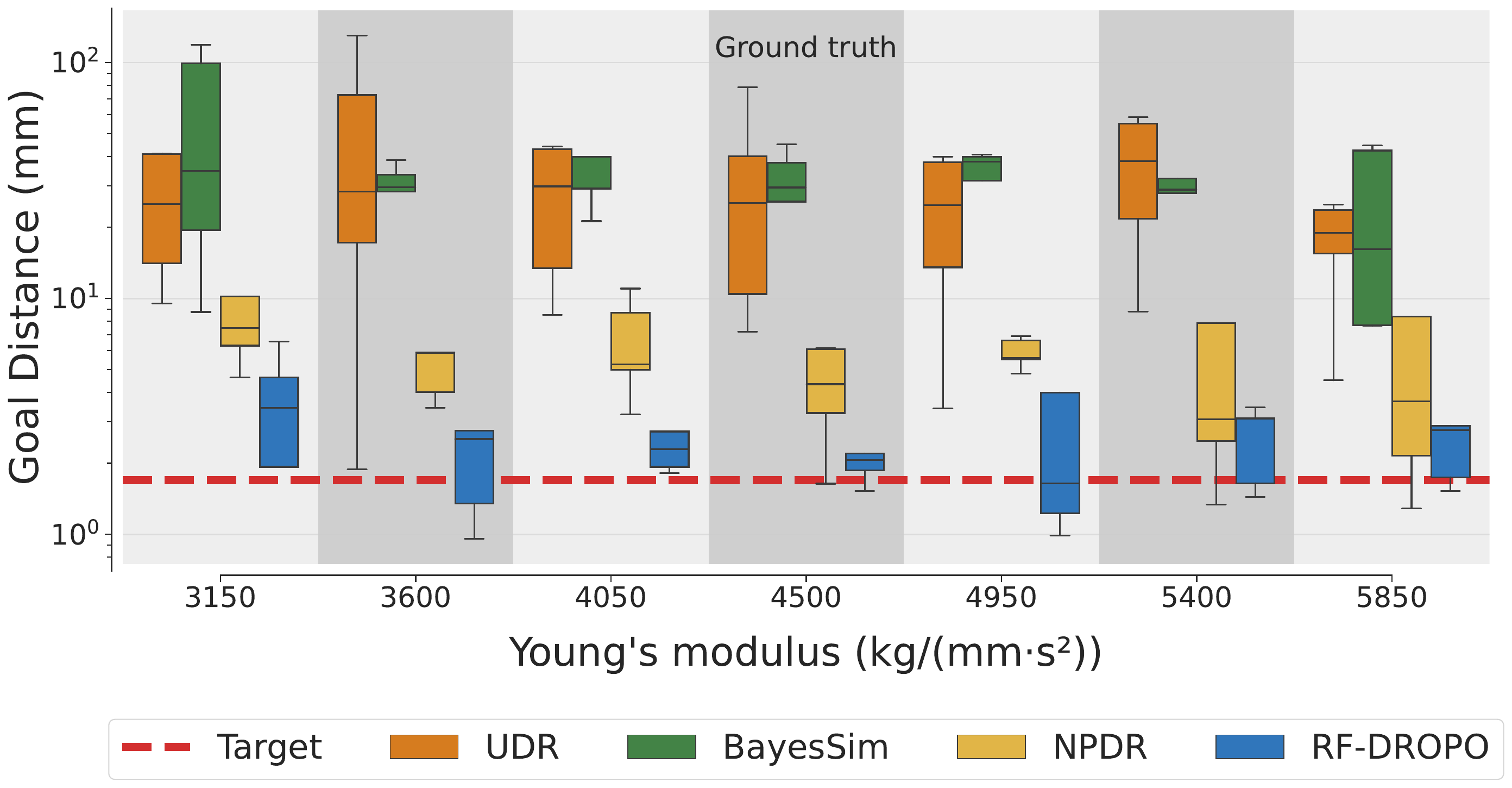}
    \vspace{-2pt}
    \caption{Unmodeled effect of the Young's modulus for the \textit{TrunkPush} task. The results have been studied on a range of different fixed misspecified values  during the inference phase. Evaluation on the nominal target domain in terms of distance from the goal position (lower is better). Target performances are represented as average of 5 different runs. Y-axis in log-scale for better readability.}
    \label{fig:unmodeled_trunkcube_ym}
    \vspace{-10pt}
\end{figure}

\begin{figure}[t]
    \centering
    \includegraphics[width=1\linewidth]{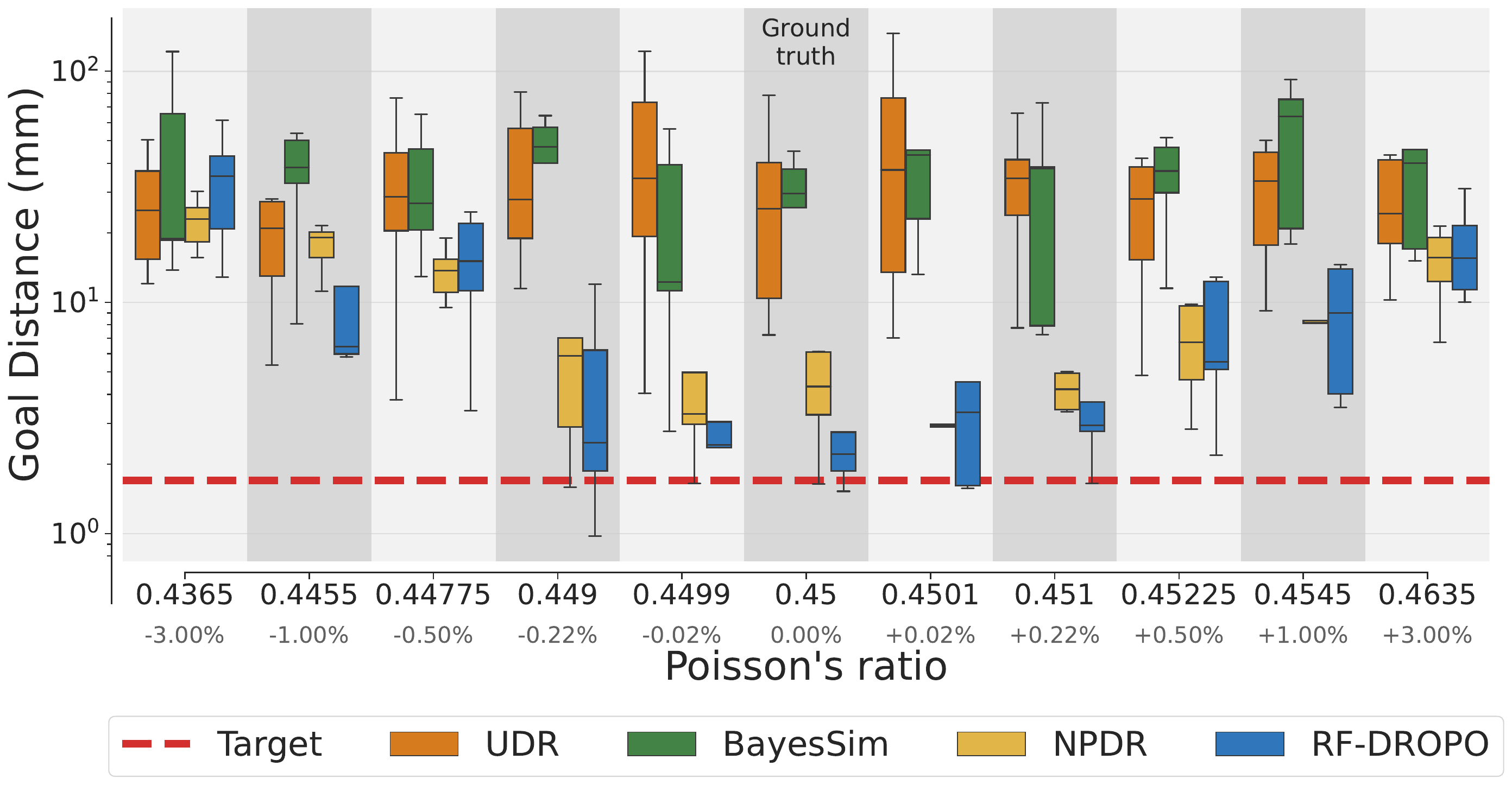}
    \vspace{-2pt}
    \caption{Unmodeled effect of the Poisson's ratio for the \textit{TrunkPush} task. The results have been studied on a range of different fixed misspecified values  during the inference phase. Evaluation on the nominal target domain in terms of distance from the goal position (lower is better). Target performances are represented as average of 5 different runs. Y-axis in log-scale for better readability.}
    \label{fig:unmodeled_trunkcube_pr}
    \vspace{-12pt}
\end{figure}

We start by fixing the value of the Young's modulus to a set of incorrect values, uniformly sampled within a range of $\pm$ 30\% of the target ground-truth. 
The results of this analysis, presented in Figure~\ref{fig:unmodeled_trunkcube_ym}, show that the policies trained using RF-DROPO outperform all other baselines across the tested misspecification range, nearly matching the performance of the oracle policy trained directly in the target domain without randomization.
NPDR also delivers competitive results in several conditions, though with slightly greater variability and a noticeable drop in performance for larger misspecifications. BayesSim, on the other hand, fails to infer a parameter distribution that can effectively compensate for the misspecified dynamics, resulting in substantially lower policy transfer performance. Also UDR exhibits high variance and generally lower performance, without the reliability or consistency shown by RF-DROPO.
These results indicate that RF-DROPO is better able to exploit the remaining adaptable parameters to compensate for the imposed structural mismatch.

We then analyze the effect of misspecifying Poisson's ratio, applying a smaller variation of $\pm$3\% from the ground-truth, due to the higher sensitivity of the system to this parameter. Indeed, as shown in Figure~\ref{fig:unmodeled_trunkcube_pr}, even small inaccuracies in this elasticity parameter can significantly degrade the performance of the transferred policy. This highlights Poisson's ratio as a critical parameter for accurate policy learning and Sim-to-Real transfer in soft robot control. Notably, Poisson's ratio values close to material incompressibility are particularly challenging to simulate because of numerical instabilities, making robustness to misspecification of this parameter particularly relevant.
RF-DROPO and NPDR both maintain comparatively strong transfer performance under small Poisson-ratio misspecifications. Their performance is broadly similar across several tested values, while RF-DROPO exhibits a favorable trend in some of the larger-deviation conditions.
Conversely, BayesSim and UDR consistently underperform across the entire range, further confirming their limited robustness in settings with unmodeled dynamics.
Overall, these results suggest that RF-DROPO does not eliminate structural mismatch, but mitigates its impact more effectively than the compared baselines when the inference model is partially misspecified. This is consistent with the intended role of the method: not to recover a perfect real-world model, but to infer a useful parameter distribution that supports more robust policy learning when the simulator remains only an approximation of the target dynamics.

\subsubsection{\textbf{
Horizon-Schedule Sensitivity.
}}
\label{sec:horizon_sched_ablation}

As discussed in Section~\ref{sec:method},
RF-DROPO employs horizon scheduling
to mitigate the effect of accumulated simulation errors when likelihood estimation is performed over long open-loop rollouts.

The rollout horizon is controlled by the parameter $\tau$, which determines how many transitions from the trajectory are included in the objective at a given optimization stage.
In this Section, we analyze the sensitivity of RF-DROPO to the horizon-growth schedule.

\begin{figure}[t]
\centering
    \includegraphics[width=1.0\linewidth]{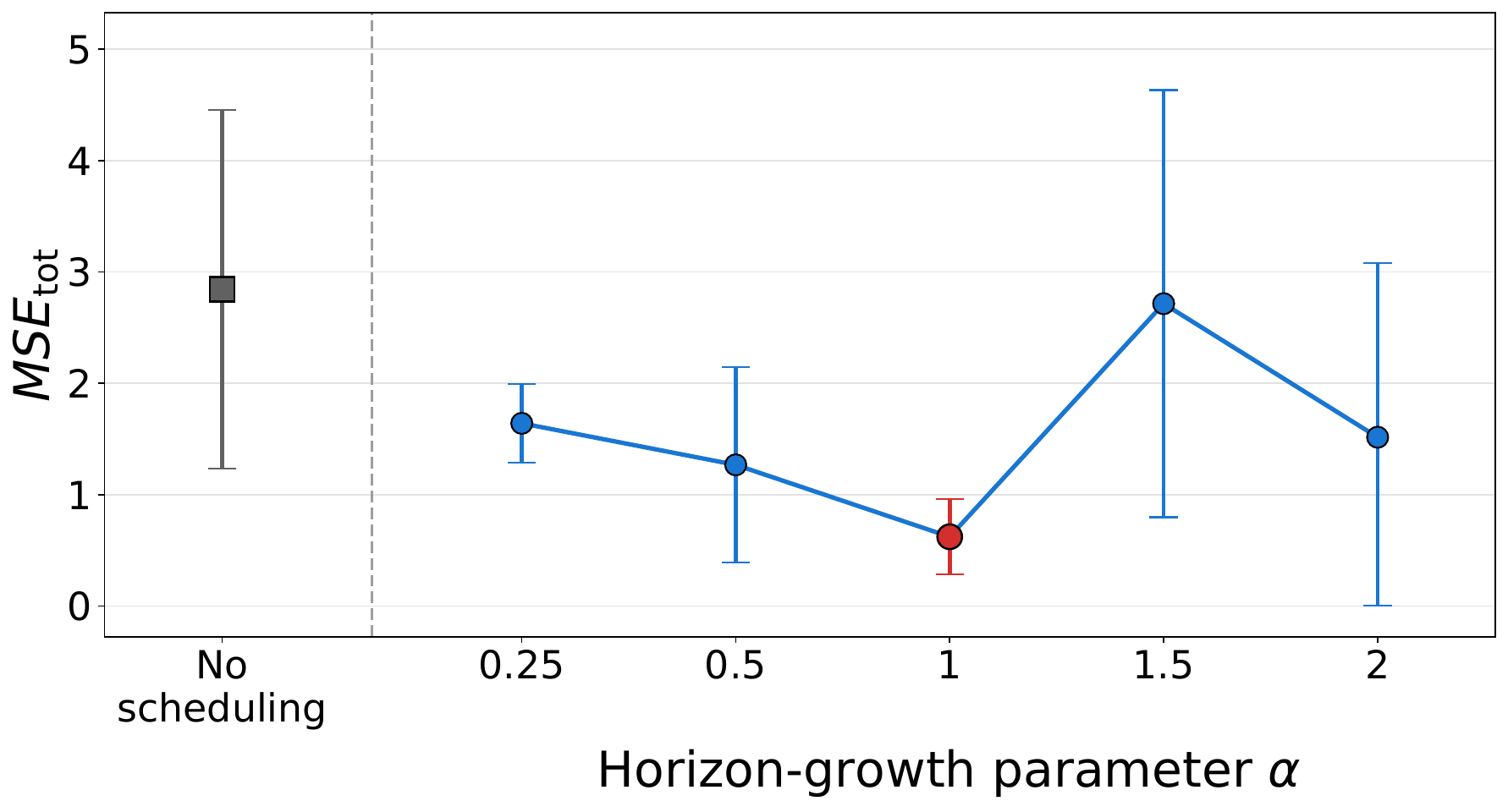}
    \vspace{-10pt}
\caption{Sensitivity of RF-DROPO to the horizon-growth parameter
\(\alpha\) on the \textit{TrunkPush} task. Results report
\(MSE_{\mathrm{tot}}\) as mean and standard deviation over 5 seeds. The
default setting, \(\alpha=1\), highlighted in red, achieves the lowest estimation error.}
\label{fig:horizon_schedule_sensitivity}
\vspace{-10pt}
\end{figure}

\begin{figure}[t]
\centering
    \includegraphics[width=1.0\linewidth]{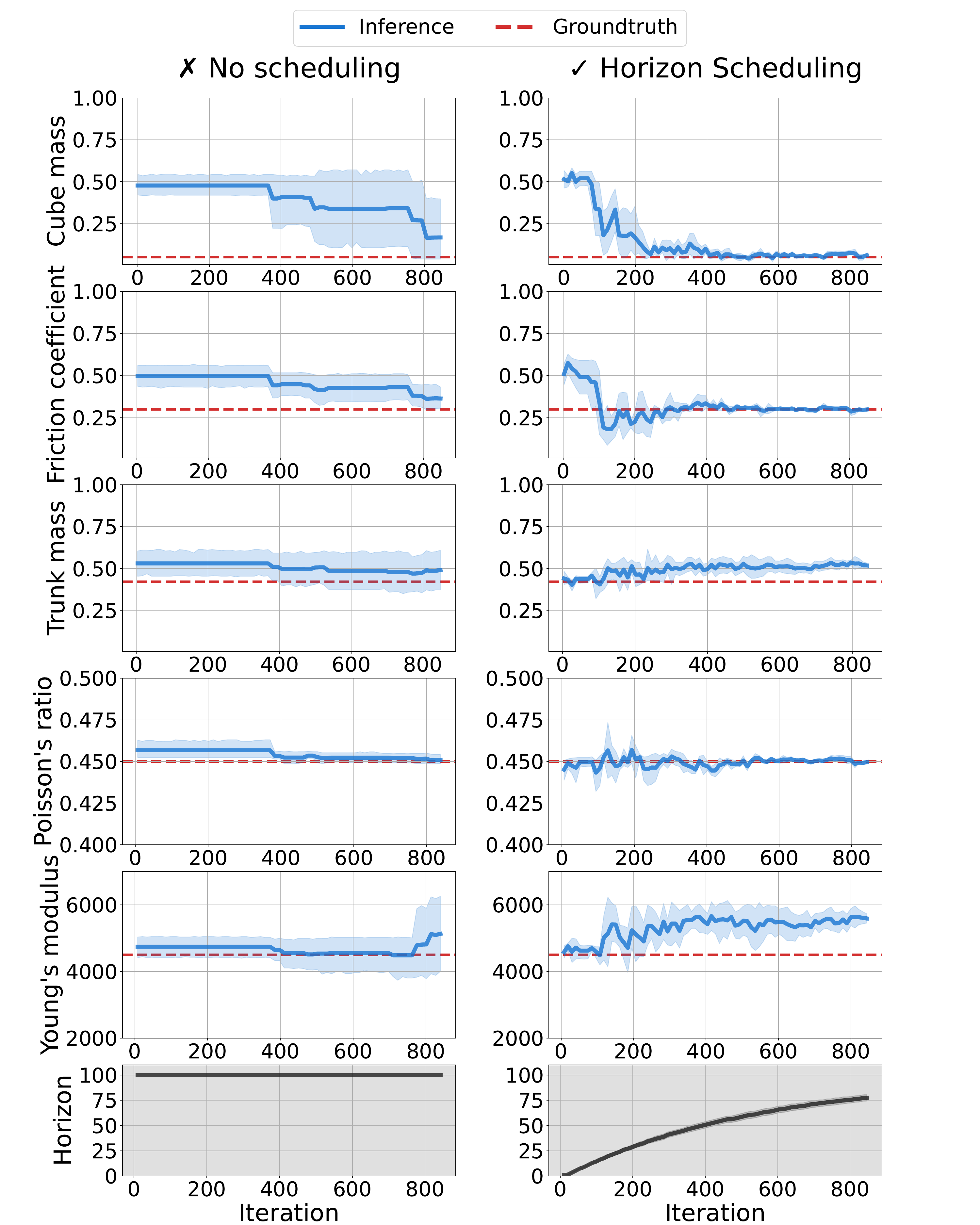}
    \vspace{-2pt}
\caption{Effect of horizon scheduling on RF-DROPO inference for the \textit{TrunkPush} task. The plots compare the evolution of the inferred parameter means without scheduling (left, \textit{No scheduling}) and with scheduling (right, $\alpha=1$), while the bottom row shows the evolution of the horizon length $\tau$ during optimization.
Results are averaged over 5 seeds.}

\label{fig:temperature_ablation}
\vspace{-10pt}
\end{figure}

\begin{figure*}[t]
    \centering
    \includegraphics[width=0.9\textwidth]{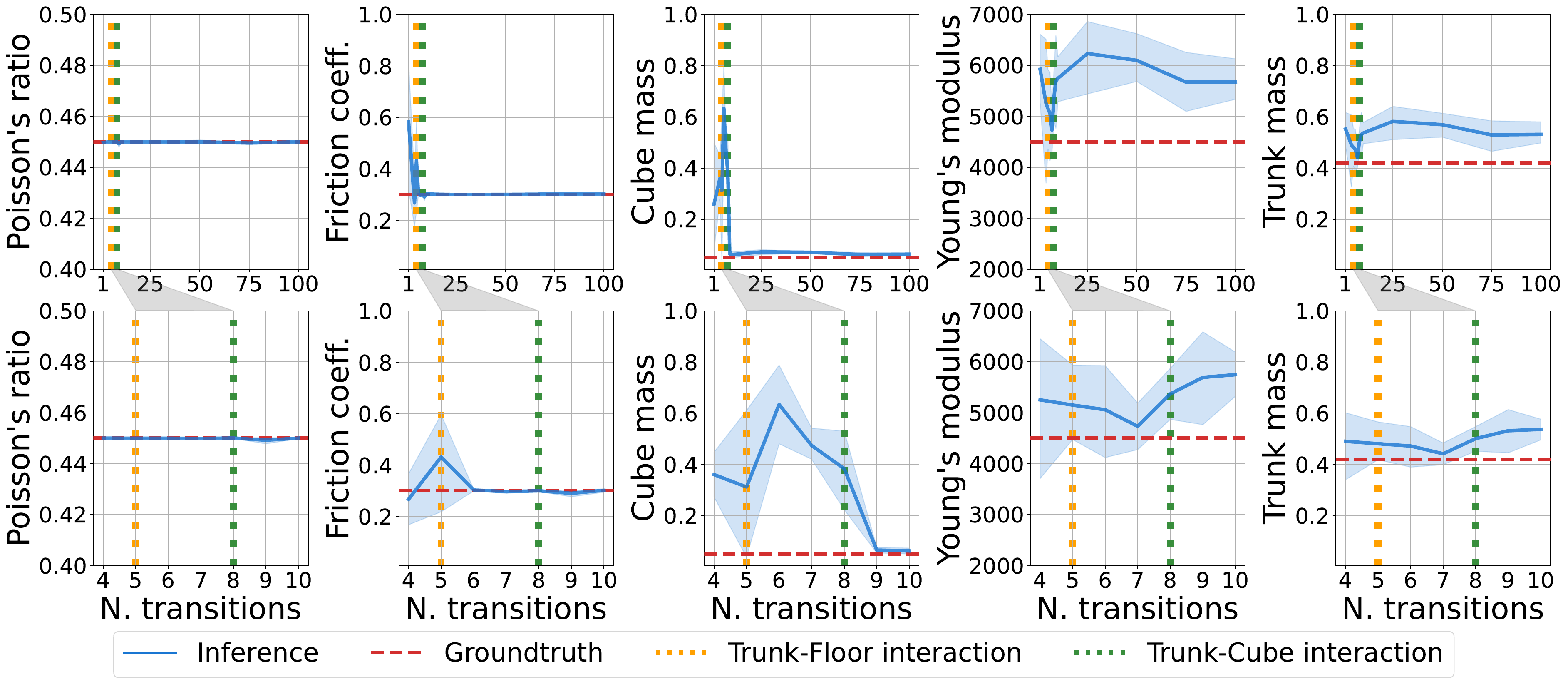}
    \vspace{-2pt}
    \caption{Trajectory Data Analysis for the \textit{TrunkPush} task. The x-axis represents the amount of data used for each inference, i.e. the truncated length of the offline trajectory, in timesteps.
    The y-axis describes the final estimated mean of each dynamic parameter, bounded within its search space (see Table~\ref{tab:dr_parameters}).
    The horizontal dashed red line represents the ground-truth value.
    The vertical dotted yellow line is placed at the first interaction between the Trunk and the floor ($t_{inter}=4$). The vertical dotted green line indicates the first interaction between the Trunk and the cube at (timestep $t_{inter}=7$). Notably, the inference of parameters such as the floor's friction coefficient or the cube mass gets accurate as soon as enough information is contained in the collected data, i.e. after 5 and 8 timesteps respectively. Results are reported as average of 5 different seeds.}
    \label{fig:data_analysis}
\vspace{-10pt}
\end{figure*}

The horizon $\tau$ follows the schedule introduced in Equation~\ref{eq:schedule}. At the beginning of optimization, inference is performed using only a short trajectory prefix, and the number of transitions is then increased progressively until the full trajectory is considered. Intuitively, this strategy allows the optimization to focus first on short-term dynamics, where trajectory matching is less affected by accumulated simulation errors, and to incorporate longer-horizon information only after the parameter estimates have become more reasonable.
A further benefit of this approach is the reduction in computational load, which accelerates the optimization process during the initial iterations. When this strategy is not employed, the inference process uses the complete dataset from the beginning.

To evaluate the effect of the schedule, we vary the growth-rate parameter
\(\alpha\) in Equation~\ref{eq:schedule}, considering
\(\alpha \in \{0.25, 0.5, 1, 1.5, 2\}\).
We additionally evaluate a full-horizon baseline, denoted
\textit{No scheduling}, in which \(\tau^{(i)}=T\) at every optimization
iteration. This condition is defined separately from
Equation~\ref{eq:schedule} and can be interpreted as the limit case
\(\alpha\to\infty\), for which the complete trajectory is used from the
beginning of the  optimization process.

Figure~\ref{fig:horizon_schedule_sensitivity} reports the corresponding total parameter-estimation error across the tested schedule settings, while Figure~\ref{fig:temperature_ablation} illustrates the effect of scheduling on the evolution of the inferred parameters.

Overall, the results show that horizon scheduling is important for stable and effective inference.
The \textit{No scheduling} baseline exhibits one of the largest estimation errors and a high variability across seeds. This result indicates that matching the complete open-loop trajectory from the beginning can make optimization substantially more difficult.
Introducing a progressive schedule generally reduces the aggregate estimation error, although performance and variability remain sensitive to the selected growth rate.
Among the tested values, \(\alpha=1\), which is used as the default throughout
our experiments, provides the lowest estimation error and comparatively limited
variability. Both slower and more aggressive horizon-growth settings lead to
less accurate or less stable estimates. This supports the interpretation of horizon scheduling as a practical curriculum over trajectory length:
short horizons provide more local and less error-accumulating signals early in optimization, whereas longer horizons are incorporated only after the search has progressed toward parameter regions that better explain the observed trajectory.

Figure~\ref{fig:temperature_ablation} also shows that the estimated means do not
necessarily approach the ground-truth values monotonically. This behavior is
particularly visible for Young's modulus, whose estimate exhibits
late-stage drift as the rollout horizon increases. RF-DROPO optimizes the
likelihood of the observed trajectory rather than the parameter-wise distance
from the ground-truth vector. Consequently, when multiple parameter
combinations produce similar observable trajectories, the optimizer may adjust
correlated or compensating parameters to improve the overall trajectory
likelihood even if one estimated mean moves farther from its ground-truth
value.
Young's modulus appears to be comparatively less identifiable from the
specific \textit{TrunkPush} trajectory considered here. This observation is
consistent with the structural-mismatch analysis in
Figure~\ref{fig:unmodeled_trunkcube_ym}, where moderate changes in Young's modulus lead to
comparatively limited variation in downstream policy performance after the
remaining parameters are inferred. This suggests that inaccuracies in Young's
modulus can be partially compensated by the other inferred parameters and by
randomized policy training. We do not, however, interpret this result as
implying that Young's modulus is generally irrelevant or that exact
parameter recovery is guaranteed.

Overall, all the results are consistent with the role of horizon scheduling described in Section~\ref{sec:method}, namely it does not change the objective itself, but makes the reset-free optimization problem substantially more tractable in practice.

\subsubsection{\textbf{Data Efficiency.}}
\label{sec:data_efficiency}
In all the previous experiments, the distributions over dynamics parameters are inferred using a dataset $\mathcal{D}$ consisting of a single offline trajectory of 100 state-action transitions, collected offline in the target environment. 
While already limited, collecting even a single informative trajectory can be challenging in soft robotics due to sensor noise, calibration issues, and partial observability. These constraints highlight the need for data-efficient approaches that can perform robust inference with minimal data.

In this experiment, we analyze the sensitivity of our method to the dataset size. Specifically, we study inference performance for different dataset sizes by clipping the offline trajectory to shorter sequences of size $0<T\leq 100$.
In Figure~\ref{fig:data_analysis}, we report the estimated means of the dynamics parameters distributions computed over 5 independent runs. 
Dashed lines identify the specific time steps in which the robot physically interacts with the environment.

As expected, parameter estimation is poor before interaction with the environment, since the corresponding clipped trajectories do not carry sufficient information on the dynamics parameters of interest. 
For example, the friction coefficient is well-estimated only after the Trunk interacts with the floor, and the cube mass is correctly identified only after contact between the Trunk and the cube. 

This shows that, in our setting, inference quality depends more strongly on the presence of informative transitions than on raw trajectory length alone.

Overall, we observe that accurate and stable inference of the dynamics parameters can be achieved by RF-DROPO even with a small portion of the original dataset, down to only 10 state-action transitions in this experiment.
This highlights the data efficiency of our method  in low-data settings, provided that the collected trajectory contains sufficiently informative interactions. 
Using shorter but informative trajectories also reduces the total inference time substantially (about 21 hours on 20 CPU cores in this setting, compared to about 60 hours when using the full trajectory), although, as discussed in Appendix~\ref{appendix:comp_time}, the overall wall-clock cost remains dominated by the underlying simulator.

\subsubsection{\textbf{Sensitivity to Initial-State Mismatch.}}
\label{sec:init_state_sensitivity}
RF-DROPO assumes that the target trajectory and the simulator used during
inference begin from sufficiently aligned initial states. Unlike reset-based
methods, RF-DROPO does not require reconstruction of the complete soft-body
state at every intermediate transition. Nevertheless, because the recorded
action sequence is replayed in open loop from the initial state, an
initialization mismatch may propagate through the entire simulated trajectory.

To evaluate sensitivity to initial-state mismatch, we keep the target trajectory unchanged and perturb the simulator initialization by applying fixed offsets to
the initial lengths of the eight cables before replaying the recorded
actions. The perturbation is fixed within each inference run and varies across seeds.

We consider mismatch magnitudes
\[
\sigma_c\in\{0,b/16,b/8,b/4,b\},
\]
where \(b=0.243~\mathrm{mm}\) is a calibrated cable-offset scale that produces an average marker displacement of approximately \(0.9\)~mm, consistent with the initial-state variability measured on the physical platform.

We additionally vary the covariance-regularization parameter
\[
\epsilon\in\{10^{-4},10^{-3},10^{-2}\},
\]
because it controls how much discrepancy not explained by the sampled dynamics
parameters is absorbed by the covariance used in the likelihood.

\begin{figure}[t]
    \centering
    \includegraphics[width=0.98\linewidth]
    {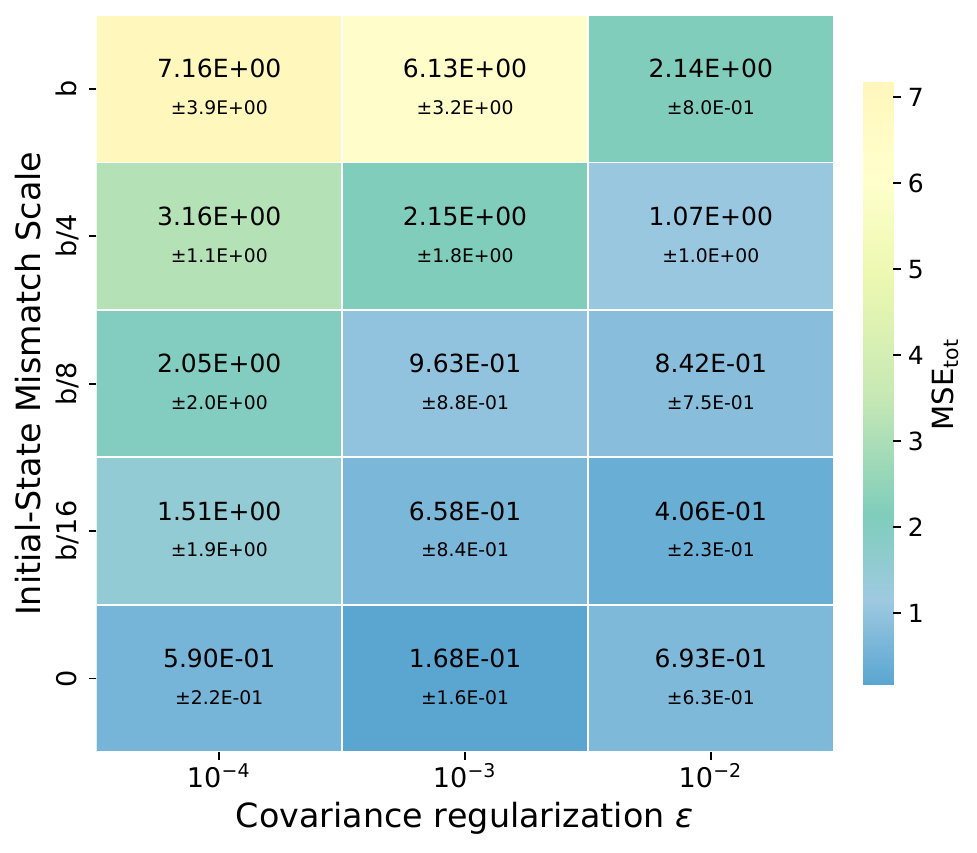}
    \vspace{-2pt}
    \caption{Sensitivity of RF-DROPO parameter inference to the initial cable-state mismatch and covariance regularization \(\epsilon\) on the \textit{TrunkPush} task. Rows indicate the cable-offset scale, where \(b=0.243~\mathrm{mm}\), and columns indicate \(\epsilon\). Cells report
\(MSE_{\mathrm{tot}}\) as mean \(\pm\) standard deviation over five independent inference seeds (lower is better).}
    \label{fig:initial_state_mismatch_epsilon}
    \vspace{-10pt}
\end{figure}

Figure~\ref{fig:initial_state_mismatch_epsilon} shows that RF-DROPO maintains
comparatively low parameter-estimation errors under small and moderate
initial-state mismatches. Robustness improves when \(\epsilon\) is increased,
since stronger covariance regularization makes the likelihood less sensitive
to trajectory discrepancies that cannot be explained by the randomized
dynamics parameters.
The largest perturbation remains the most challenging setting, while the
smaller mismatches are handled effectively across several regularization
values. At the same time, the nominal condition does not always benefit from
the strongest regularization, highlighting a trade-off between accurate
parameter identification and tolerance to initialization mismatch.

Overall, the analysis indicates that RF-DROPO can accommodate moderate
initialization errors, although sufficiently repeatable initialization remains an assumption of the method.

\subsubsection{\textbf{Cross-Morphology Validation in Genesis.}}
\label{sec:worm}

To assess whether RF-DROPO extends beyond the SOFA-FEM Trunk benchmarks, we introduce an additional Sim2Sim experiment on a substantially different soft-robot morphology and simulation framework. Specifically, we consider a deformable soft-worm locomotion environment implemented in the Genesis-MPM simulator\textsuperscript{\ref{note:genesis}}, depicted in Figure~\ref{fig:tasks_overview}-d. Unlike the cable-driven Trunk tasks, this environment involves a continuum body with muscle-based actuation and a different control setting, thus providing a complementary test of the method on a different morphology, actuation mechanism, and simulator.

In this experiment, we infer two material parameters, namely Poisson's ratio and Young's modulus. Their target values and search ranges are reported in Table~\ref{tab:dr_parameters}. As in the Trunk experiments, we compare RF-DROPO against BayesSim and NPDR over 5 random seeds.

\begin{table}[t]
    \centering
    \caption{Posterior parameter estimation performance for the \textit{Worm} task. Results are reported as total parameter-estimation error \(MSE_{\text{tot}}\) (mean \(\pm\) standard deviation over 5 seeds).}
    \label{tab:worm_posterior}
    \begin{tabular}{lc}
        \toprule
        Method & \(MSE_{\text{tot}}\) \\
        \midrule
        BayesSim & 2.79E+02 \(\pm\) 1.60E+01 \\
        NPDR & 3.67E+04 \(\pm\) 2.38E+04 \\
        RF-DROPO & \textbf{3.74E-01 \(\pm\) 2.96E-01} \\
        \bottomrule
    \end{tabular}
\end{table}

\begin{figure}[t]
    \centering
    \includegraphics[width=0.9\linewidth]{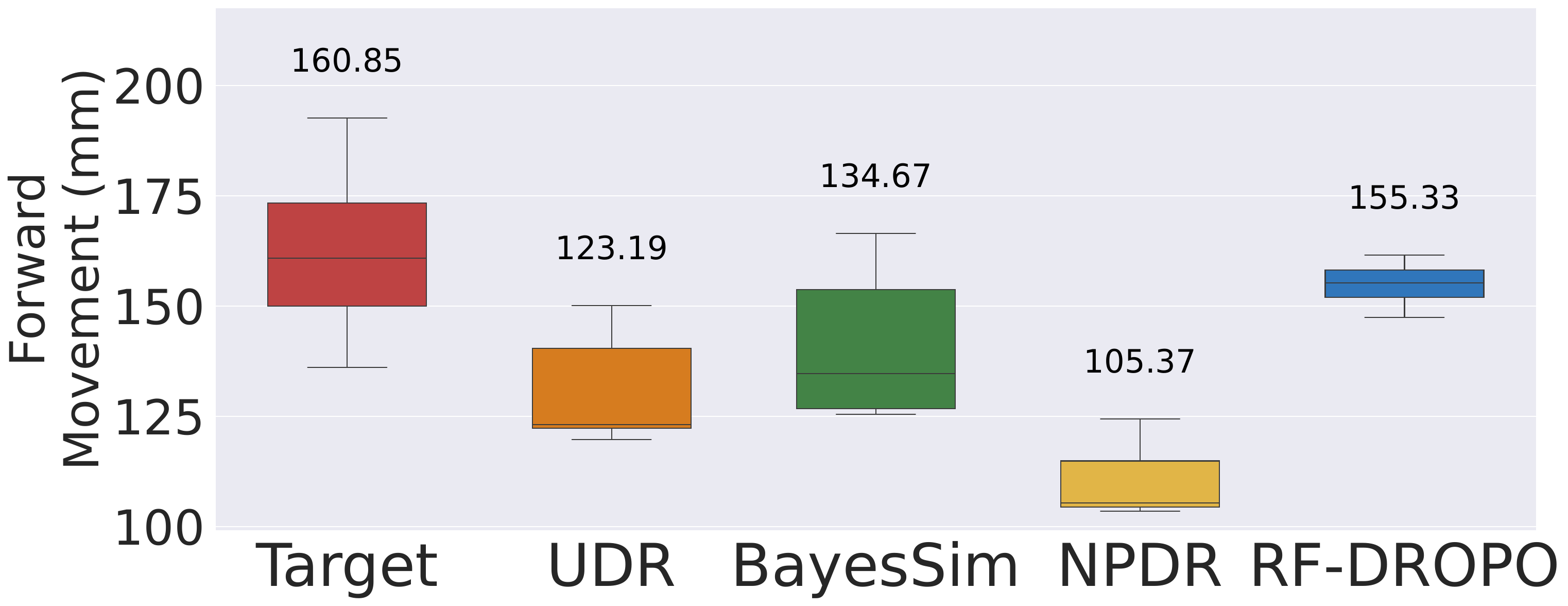}
    \vspace{-2pt}
    \caption{\textit{Worm} task. Evaluation on the nominal target domain in terms
    of forward movement of the worm tip (mm, higher is better). Distribution of
    results aggregated from runs with 5 different seeds. Numerical annotations
    report the median policy-level forward movement.}
    \label{fig:worm_forward_movement}
    \vspace{-10pt}
\end{figure}

Table~\ref{tab:worm_posterior} shows that RF-DROPO achieves the lowest parameter-estimation error by a large margin. When the inferred distributions are then used for policy training, RF-DROPO again yields the best transfer performance among the inference-based baselines and remains close to the oracle \textit{Target} policy trained directly in the nominal target domain (Figure~\ref{fig:worm_forward_movement}).

Overall, this experiment shows that RF-DROPO can transfer beyond the SOFA Trunk benchmarks to a different soft-robot morphology and simulation framework. Although the \textit{Worm} task is simpler than \textit{TrunkPush} and involves only two material parameters, it still represents a meaningful shift in morphology, actuation mechanism, and simulator, supporting the broader applicability of the approach across diverse soft-robot settings.

Visual results of the simulated \textit{Worm}  task across methods are provided in Extension~1.

\subsection{\textbf{Sim2Real Experiments}}
\label{sec:sim2real}
We evaluate RF-DROPO and baseline methods in a Sim2Real setting on the \textit{TrunkPush} task, deploying the learned policies on a physical robot with a real-time closed-loop control system.

\subsubsection{\textbf{Experimental Setup.}}
\label{subsec:exp_setup_real}
\hfill\\
\textbf{\textit{Robot and Environment Setup.}} The physical prototype of the Trunk robot is a conical, silicone-based, cable-driven continuum manipulator manufactured using the SmoothOn Ecoflex 00-30 material~\endnote{\url{https://www.smooth-on.com/tb/files/ECOFLEX_SERIES_TB.pdf}}. 
The robot measures 200~mm in length and is composed of 10 progressively smaller sections, with a diameter of 26~mm for the base section and 10~mm for the tip.
An additional section is used to connect the Trunk to the rest of the structure. The deformable silicone Trunk has a mass of  0.425~kg, excluding the supporting base, motors, and external actuation structure, and is actuated by 8 cables routed through its body.
4 proximal cables control the base to the middle section, while the remaining 4 distal cables extend along the Trunk's full length.
Each cable is actuated by a HerkuleX DRS-0201 motor, allowing displacements of \textpm 5 mm for each actuation step.
Several modifications have been introduced compared to the original design described in~\citet{agabiti2023whole}.
The shape of the robot is designed to be more regular for better reproducibility and movement capabilities.
Larger tubing and cables, placed within the Trunk during molding, are employed to improve routing and force transmission.
The robot legs are refined for better support and height alignment, and flat plates are added in the upper and middle sections of the Trunk to securely anchor the cables, preventing them from sliding through the tubing during operation. 
The robot manipulates a rigid polylactide (PLA) cube whose side measures 30.5~mm and with a mass of 15.4~g.

\begin{figure*}[t]
    \centering
    \includegraphics[width=\linewidth]{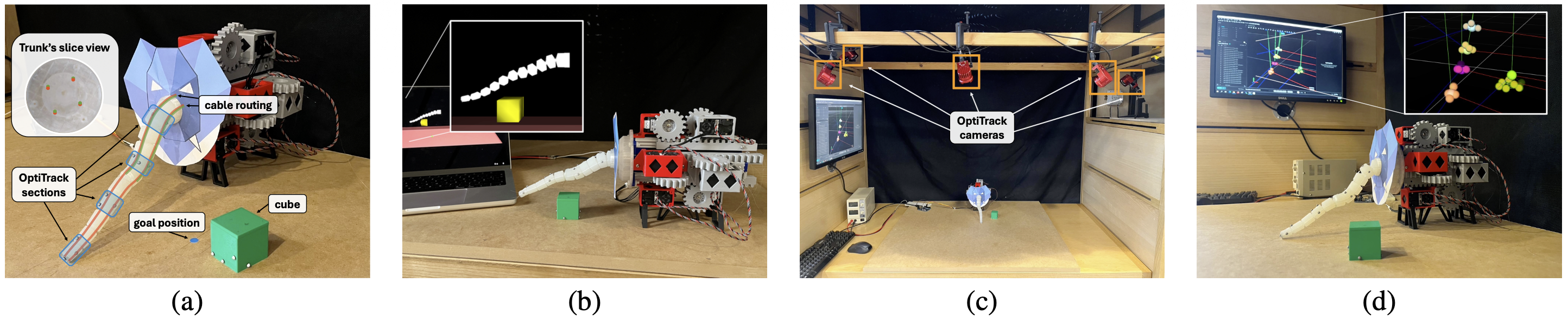}
    \vspace{-5pt}
    \caption{Real-world experimental setup for the soft robotic Trunk. 
    (a) Annotated view of the Trunk: actuated by four cables along the body (red) and four in the first half (green). Slice view in top-left corner. Each cable is controlled by a HerkuleX DRS-0201 motor. The Trunk’s deformation is tracked at four sections (blue). 
    (b) Initial Trunk position in real prototype and SOFA simulation. 
    (c) OptiTrack environment: Trunk under five cameras (orange) for real-time 3D tracking. 
    (d) OptiTrack Motive software interface for tracking the Trunk and cube.}
    \label{fig:real_trunk_setup}
    \vspace{-10pt}
\end{figure*}

\textbf{\textit{Tracking System Overview.}} 
For robot and object tracking, we use an OptiTrack motion capture system with five Flex13 cameras working at 120~Hz. 
While for the Sim2Sim experiments in Section~\ref{sec:sim2sim} we assume the availability of position measurements from 21 points along the Trunk, the Sim2Real experiments use a smaller number of trackable locations because of physical constraints on the real prototype, including the limited surface available for placing distinguishable markers.
Directly using the coordinates of all individual markers as policy inputs was found to be insufficiently reliable for real-time deployment. During large Trunk deformations and contact interactions, individual markers can become temporarily occluded, and the subset of visible markers can vary over time. This would result in intermittent missing observations or require an additional marker-reconstruction procedure. To obtain a fixed-size and more robust observation representation, we define four tracking sections along the Trunk: one at the base, two along the middle portion, and one at the tip.
Passive markers with a diameter of 3~mm are used to track each section, placing three markers on each of the first 3 sections and 4 on the tip. 
The additional marker on the tip improves visibility in presence of large deformations. Each section is treated as a rigid body in the OptiTrack Motive software, which estimates the section pose from the currently visible markers.

For each section, we retain only the Cartesian position of the tracked rigid body, resulting in the observation vector
\[
o_t =
\left[
c_{1,t}^{\top},
c_{2,t}^{\top},
c_{3,t}^{\top},
c_{4,t}^{\top}
\right]^{\top}
\in \mathbb{R}^{12},
\]
where \(c_{j,t}\in\mathbb{R}^{3}\) denotes the Cartesian centroid of section \(j\). This representation reduces the observation dimensionality from 63 in the Sim2Sim experiments to 12 in the Sim2Real experiments. It trades some local deformation and section-orientation information for improved robustness to marker occlusion and more consistent real-time tracking.

Importantly, the Sim2Real policies are trained in simulation using the same 12-dimensional observation representation used on the physical robot. The SOFA environment is configured to expose the Cartesian positions of the same four corresponding Trunk sections. During deployment, the OptiTrack section positions are transformed into the simulation coordinate frame and provided to the policy using the same ordering, units, preprocessing, and control frequency adopted during simulation training.

The Trunk is manufactured with designated holes to securely position the markers, which are glued in place to minimize movement during operation.
The cube position and orientation are tracked using an asymmetrical arrangement of markers on its upper and side faces, to facilitate accurate tracking also during contact with the robot.
To minimize interference from natural light, the motion capture setup is covered with black cloth and environmental lighting is controlled.
Data are streamed in real time over a LAN connection using NatNet~\endnote{\url{https://optitrack.com/software/natnet-sdk/}}, automatically discovered by the server, and subsequently relayed to the Arduino controller responsible for motor actuation.
To ensure data reliability, post-processing steps include synchronization with the control loop, resampling to match the simulated timesteps, and filtering to reduce noise. 
The real setup and prototype are depicted in Figure~\ref{fig:real_trunk_setup} (see also Extension~1).

\textbf{\textit{Calibration Details.}} To achieve consistent performance between the simulated and physical environments, extensive calibration steps are performed. 
Before each rollout, the motors are returned to the same reference positions, establishing a repeatable initial tension in the effectively inextensible actuation cables. This procedure brings the Trunk to a consistent equilibrium configuration and reduces variations in the initial shape across experiments, facilitating alignment with the simulated starting pose.
The control system operates at two distinct frequencies: 20~Hz for the policy and 100~Hz for the low-level control.
Reliable motor actuation is ensured by implementing an array-based feedback system that monitors and updates motor positions in real time.
Further checks are performed to validate the consistency between the simulation and the real system, including verifying action consistency, cable displacement accuracy, and frequency synchronization between motion capture data and the policy control loop.

\textbf{\textit{Training Details.}} During the inference phase, demonstrations are collected by rolling out 5 distinct trajectories $\mathcal{D}_i$, each generated using a different suboptimal hand-crafted policy. 
Each trajectory consists of 100 transitions over a 5-second duration. 
For each trajectory $\mathcal{D}_i$, a separate dynamics inference phase is performed followed by policy training, resulting in 5 distinct policies for each considered method.
Furthermore, we train 5 policies also for the UDR baseline, using the same ranges adopted in the Sim2Sim experiments (see Table~\ref{tab:dr_parameters}).
To further assess the importance of DR, we also train 5 policies in simulation without applying any randomization, referred to as the \textit{No-DR} baseline.
For \textit{No-DR}, we configure the simulator using the \textit{Target values} specified in Table~\ref{tab:dr_parameters}, which differ from the real-world scenario (reality gap).
For the parameters that can be measured directly, the nominal No-DR configuration differs from the physical setup as follows. The simulator uses a Trunk mass of 0.420~kg, compared with 0.425~kg for the physical prototype, corresponding to a difference of approximately 1.2\%. The simulated cube mass is 0.050~kg, while the physical cube mass is 0.0154~kg, so the nominal simulated cube is approximately 3.25 times heavier. Reliable ground-truth values are not available for the effective friction coefficient, Young’s modulus, and Poisson’s ratio of the assembled system. Consequently, the discrepancy for these parameters cannot be quantified independently. The values inferred by the ADR methods are interpreted as effective simulator parameters rather than direct physical measurements.

Each trained policy is evaluated on the real prototype using 5 rollouts, leading to a total of 25 rollouts per inference method.
Similarly to Section~\ref{sec:sim2sim}, the objective of the Trunk robot is to push a box to a fixed target position.
At inference time, we estimate the distribution over the Young's modulus, Poisson's ratio, friction coefficient, Trunk mass, and box mass.
To improve policy robustness during real-world deployment, we incorporate standard Domain Randomization strategies during training in simulation, including variations in the initial configurations, observation noise, and action perturbations. 
These techniques are commonly used in the literature~\citep{muratore2022robot} to bridge the residual gaps between simulation and hardware, especially when targeting physical deployment. 
In our setting, they are applied exclusively to Sim2Real experiments, where sensor noise and actuation inconsistencies are present. 
In contrast, Sim2Sim experiments are performed in a fully controlled and noise-free simulated environment, where the reality gap is addressed directly through dynamics parameters inference.

\subsubsection{\textbf{Dynamics Parameters Inference and Policy Transfer.}}
After inferring the dynamics parameters distributions using each ADR method and training policies in simulation for each baseline, we transfer the learned policies to the real prototype for evaluation. 
Policy performance is assessed using two metrics: i) the final distance between the cube and the target goal position at the end of each rollout, and ii) the success rate, defined as the percentage of rollouts in which the cube is shifted within a fixed threshold distance from the goal. 

\begin{figure}[t]
    \centering
    \includegraphics[width=0.9\linewidth]{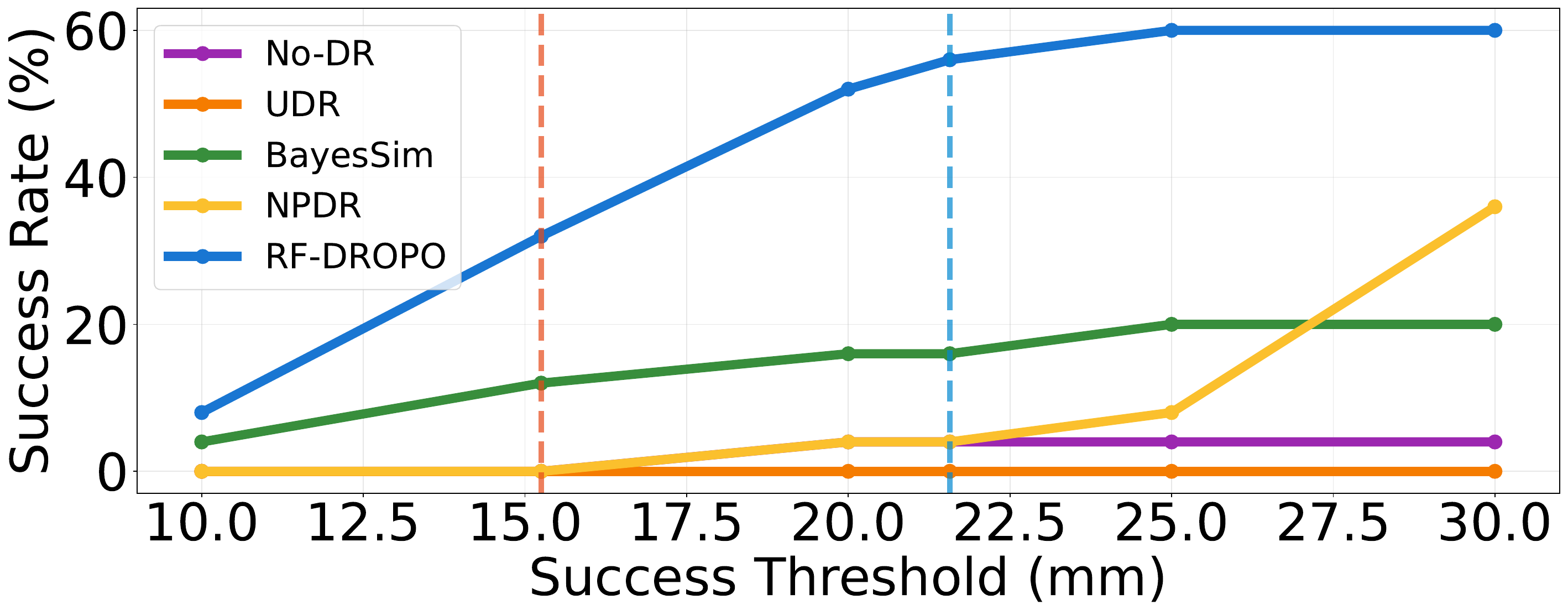}
    \caption{
        Success rate (\%) on the Sim2Real \textit{TrunkPush} task over various distance thresholds. A rollout is considered successful if the final cube position (i.e. center of the bottom face) lies within the specified radius from the goal. RF-DROPO consistently achieves higher success rates across all thresholds, particularly under stricter criteria such as 15.25 mm (half the cube side -- dashed red) and 21.57 mm (half the diagonal -- dashed blue).
    }
    \label{fig:success_rate_vs_threshold_plot}
\vspace{-10pt}
\end{figure}

Figure~\ref{fig:success_rate_vs_threshold_plot} shows the success rate for all methods with respect to a wide range of threshold values, providing a comprehensive evaluation of policy robustness across different success criteria.
We also include full numerical results in Appendix~\ref{appendix:additional_sim2real_results} comparing performance across thresholds.
In this analysis, a rollout is considered successful if the final position of the cube (i.e., the center of the bottom face) lies within a specified distance from the goal, with thresholds ranging from 10~mm to 30~mm. Particular attention is given to two meaningful thresholds: 15.25~mm (half the cube's side), which ensures that the cube overlaps with the target goal point, and 21.57~mm (half the diagonal), which allows for possible overlap depending
on the cube's orientation.
The results show that RF-DROPO achieves the highest success rate among the evaluated methods across all tested thresholds.
Notably, it achieves a 32\% success rate under the strict 15.25~mm criterion and 56\% under the 21.57~mm threshold. 
In contrast, the baseline methods fail to perform reliably under stricter thresholds, with a near-zero success rate up to 20~mm. 
Even under the most mild condition (30~mm), RF-DROPO is the only method to achieve 60\% success rate, while other approaches remain significantly less effective.

\begin{figure}[t]
    \centering
    \includegraphics[width=0.8\linewidth]{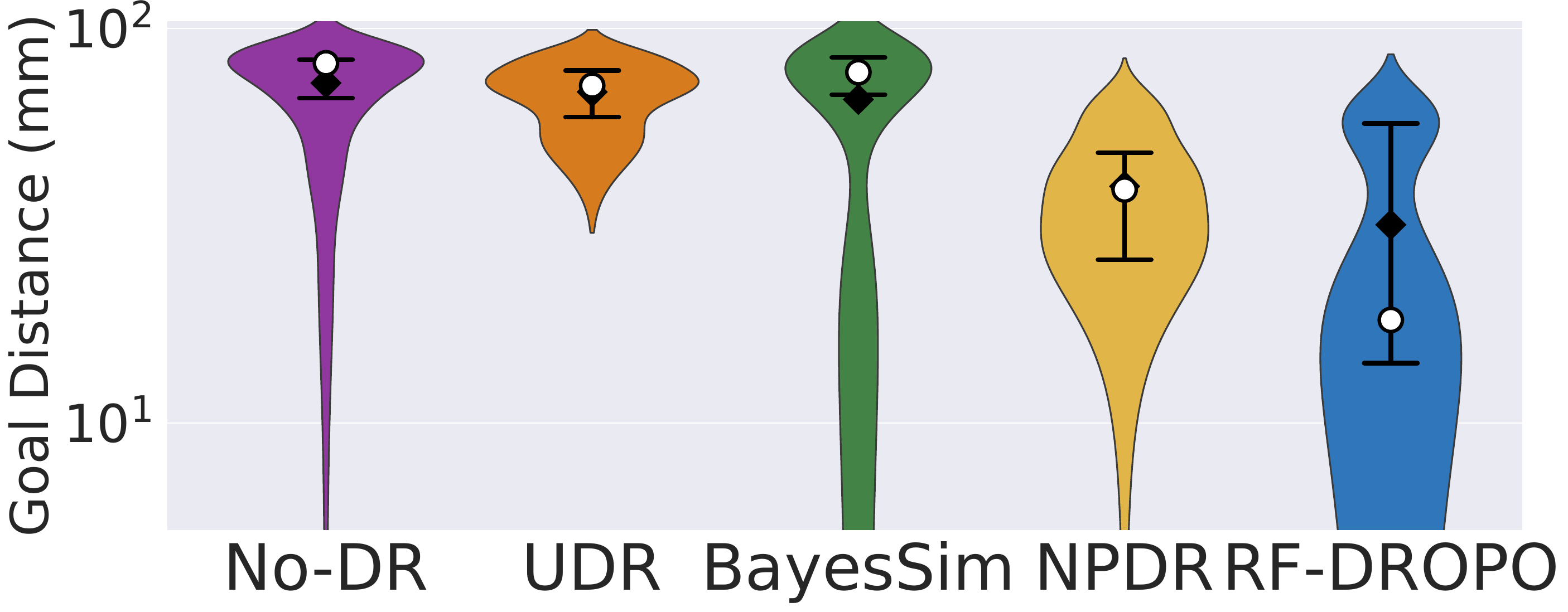}
    \caption{Violin plot of final distances from the goal for the \textit{TrunkPush} task in the Sim2Real setting.
Each method is evaluated on the real Trunk robot with 25 rollouts. White circle represents the median. Black diamond represents the mean.
Lower values indicate better performance. Y-axis in log-scale for better readability.}
    \label{fig:trunkpushreal_policy_violin}
\end{figure}

Furthermore, we report in Figure~\ref{fig:trunkpushreal_policy_violin} the distribution of the final distances from the goal over 25 rollouts for each method. 
As expected, the \textit{No-DR} baseline delivers the worst performance in both mean and median distance, highlighting the significant Sim-to-Real gap when no adaptation is performed.
Similarly UDR, despite sampling across a range of randomized parameters, fails to compensate for the complexity of the real-world dynamics and does not achieve reliable policy transfer.
BayesSim performs comparably to its results in the Sim2Sim setting (see Section~\ref{sec:point_estimate_sim}), confirming its limited effectiveness in real-world transfer.
NPDR exhibits improved performance, likely due to its more expressive modeling of distributions over dynamics parameters, with a median goal distance of 39.04~mm, outperforming all prior baselines. However, its performance remains inconsistent across trials, with several rollouts resulting in poor outcomes, indicating limited robustness.

RF-DROPO achieves the best aggregate results, with a median final distance of 18.25~mm. The distribution nevertheless exhibits a secondary high-error mode. 
A seed-wise inspection shows that this bimodality reflects variability across independent executions of the complete parameter-inference and policy-training pipeline: three of the five RF-DROPO policies produce final distances concentrated close to the target, whereas two policies consistently produce larger errors. Thus, the bimodality does not represent two recurrent behaviors of each individual policy, but rather two groups of policy-level transfer outcomes. 
Despite this seed-level variability, RF-DROPO achieves both the lowest mean and the lowest median final distance among all evaluated methods. Even the two
higher-error policy instances remain competitive with the non-NPDR baselines.
RF-DROPO also achieves the highest success rate across the tested thresholds, as shown in Figure~\ref{fig:success_rate_vs_threshold_plot}.

\begin{figure}[t]
\centering
\includegraphics[width=0.9\linewidth]{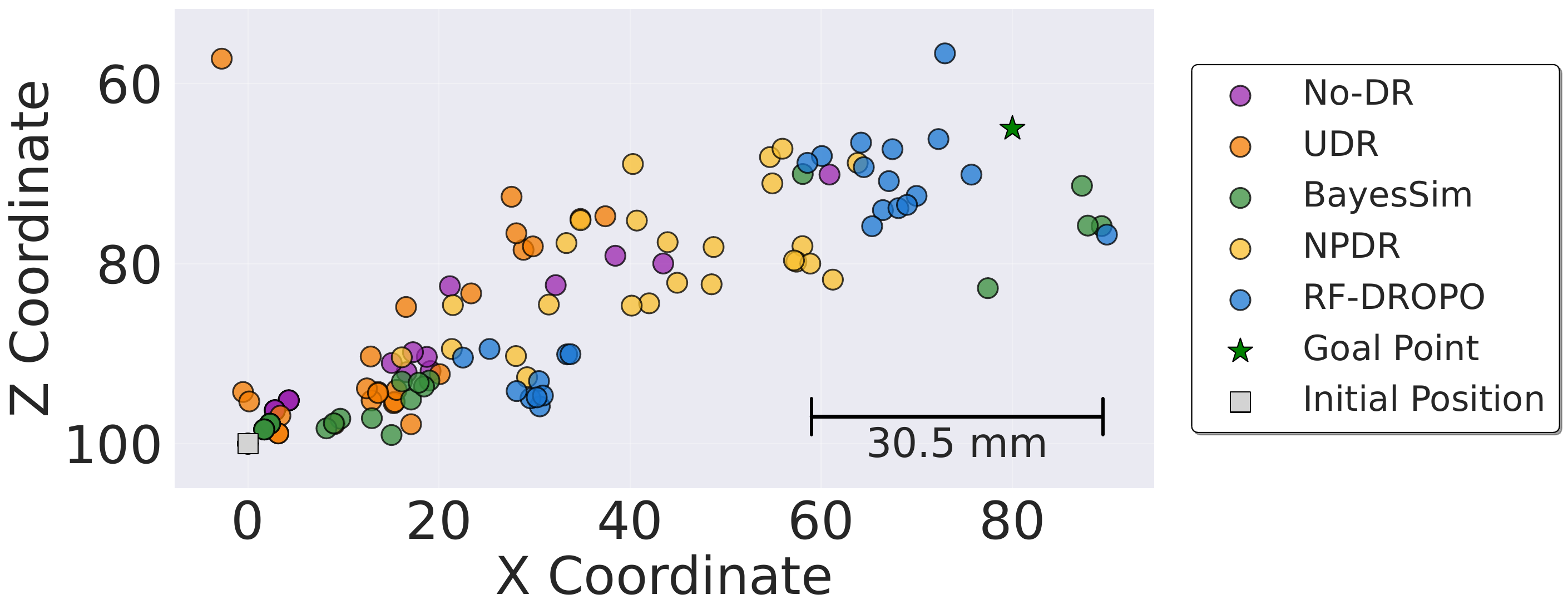}
\vspace{-2pt}
\caption{
Scatter plot of final box positions for each of the 25
rollouts in the \textit{TrunkPush} Sim2Real experiment. Each dot
represents a single rollout. The goal position is marked with a
star, with the scale bar indicating side of the cube.
}
\label{fig:trunkpushreal_policy_scatter}
\vspace{-12pt}
\end{figure}

Finally, Figure~\ref{fig:trunkpushreal_policy_scatter} complements the analysis by showing a 2D scatter plot of the final cube positions for all rollouts, providing a direct spatial comparison with the target goal. 
From the scatter plot, RF-DROPO shows the strongest overall concentration of final cube positions around the target among the evaluated methods. The secondary high-error cluster is consistent with the two unsuccessful policy instances discussed above, whereas the remaining three policies produce positions concentrated substantially closer to the goal. In contrast, the baseline methods exhibit wider or systematically displaced distributions and fewer successful rollouts.

\begin{figure*}[th]
    \centering
    \includegraphics[width=0.99\linewidth]{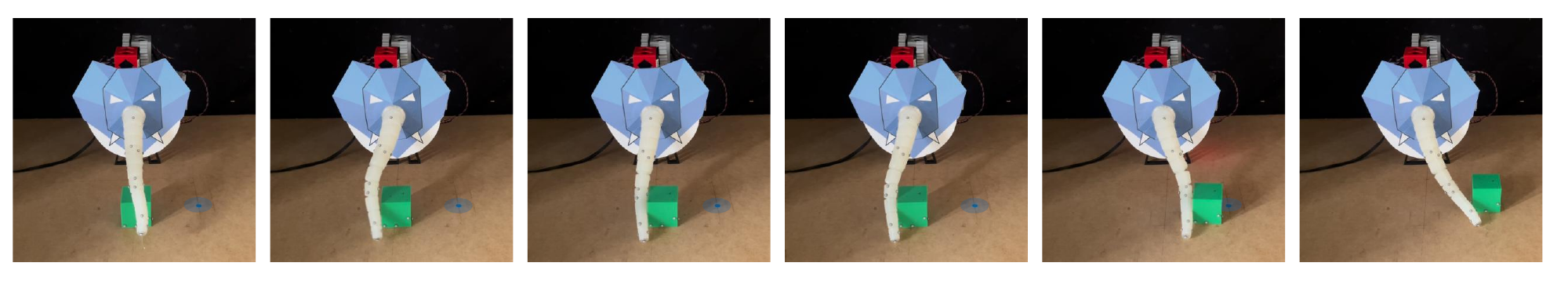}
    \caption{
        Snapshots of a real-world rollout performed by a policy trained in simulation with RF-DROPO on the soft Trunk robot.
        The snapshots illustrate the 5-second interaction during the \textit{TrunkPush} task. 
        As the rollout progresses, the Trunk makes contact with the box and successfully pushes it toward the goal, marked by the blue area.
    }
    \label{fig:trunkpush_real_snapshots}
\vspace{-10pt}
\end{figure*}

An example snapshot of a RF-DROPO run on the real platform is provided in Figure~\ref{fig:trunkpush_real_snapshots}, while complete videos of all rollouts across methods are included in Extension~1.

\section{Discussion}
\label{sec:discussion}
\subsection{Discussion on Sim2Sim Results}

The Sim2Sim experiments presented in Section~\ref{sec:sim2sim} provide a comprehensive evaluation of our method in controlled simulated settings, covering nominal transfer, structural mismatch, method sensitivity, low-data regimes, and additional robustness tests across tasks and simulators.
Their primary objective is to verify whether policies trained using inferred dynamics parameters can indeed successfully transfer to a target simulator, mimicking a real-world scenario.

In the nominal \textit{TrunkReach} task, all methods result in policies that mostly transfer to the target environment. However, RF-DROPO achieves more accurate dynamics parameters inference (Table~\ref{tab:mse_inference}) and notably more stable transfer performance across runs (Figure~\ref{fig:trunkreach_policy} and also Extension~1), outperforming BayesSim and NPDR in particular.
The results on the more challenging \textit{TrunkPush} task further highlight our method's potential, showing its state-of-the-art performance in precisely estimating  all the parameters, while existing methods often struggle or converge to overly wide distributions (Figure~\ref{fig:inference_comparison}).
In addition, RF-DROPO policies are the only ones comparable to the oracle trained directly in the target domain (Figure~\ref{fig:trunkpush_policy} and also Extension~1). These results indicate that more accurate posterior inference becomes especially important in contact-rich soft-robot manipulation, where static or less precise adaptive randomization strategies are less effective.
At the same time, the \textit{TrunkPushObstacle} experiment shows that 
the inferred distributions remain useful in a more challenging contact-rich downstream environment with an additional obstacle that is absent during parameter inference (Figure~\ref{fig:trunkpush_obstacle_policy} and also Extension~1).

The structural-mismatch study of Section~\ref{sec:unmodeled} further shows that RF-DROPO remains robust even when the inference model is deliberately misspecified. When either Young's modulus or Poisson's ratio is fixed to an incorrect value and excluded from inference, RF-DROPO consistently produces stronger transferred policies than the other baselines. In particular, it better compensates for misspecified Young's modulus (Figure~\ref{fig:unmodeled_trunkcube_ym}) and remains competitive or more robust than the alternatives even when
Poisson's ratio is perturbed farther from its nominal value (Figure~\ref{fig:unmodeled_trunkcube_pr}). These results support the view that RF-DROPO can mitigate moderate structural mismatch, although it does not eliminate it.

The additional sensitivity analyses provide further insight into the practical behavior of the method. The horizon-schedule study in Section~\ref{sec:horizon_sched_ablation} shows that progressively increasing the rollout horizon improves the stability and accuracy of reset-free inference, with intermediate growth rates performing best.
Additionally, in Section~\ref{sec:data_efficiency} we demonstrate RF-DROPO's data efficiency, as it is able to correctly infer distributions over dynamics parameters using only a small portion of the original dataset.
In fact, as few as 10 state-action transitions out of 100 are sufficient
to provide good parameter estimates while reducing the inference time
by nearly two-thirds.
This property is particularly valuable in soft robotics, where collecting large amounts of real-world data is often impractical due to sensor noise, instability, and limited observability (Figure~\ref{fig:data_analysis}).

Moreover, the initial-state sensitivity analysis in Section~\ref{sec:init_state_sensitivity} shows that RF-DROPO can
accommodate small and moderate mismatches in the simulator initialization,
particularly when the likelihood covariance is appropriately regularized.
Larger mismatches remain more challenging, confirming that sufficiently
repeatable initialization is an important requirement of our reset-free formulation.

The Genesis worm experiment of Section~\ref{sec:worm} shows that RF-DROPO can also be applied to a different soft-robot morphology, actuation mechanism, and simulation framework, achieving the best inference and transfer performance among the compared baselines in that setting.

Taken together, these results strengthen the claim that RF-DROPO is not only
effective in the nominal benchmark setting, but can also support downstream
policy learning under moderate structural and initialization mismatch, limited
data, different soft-robot morphologies, and additional contact interactions
not represented during inference.

\subsection{Discussion on Sim2Real Results}

To evaluate the effectiveness of RF-DROPO in real-world settings, we conduct Sim2Real experiments as detailed in Section~\ref{sec:sim2real}. 
Our goal is to assess whether policies trained entirely in simulation can be successfully transferred to a real-world soft robot. 

The experimental results show that RF-DROPO achieves the strongest aggregate
zero-shot transfer performance among the evaluated methods.

In contrast, policies trained using UDR, BayesSim, and NPDR fail to consistently solve the task, exhibiting poor success rates and a higher average distance from the goal (see Figure~\ref{fig:success_rate_vs_threshold_plot}, Figure~\ref{fig:trunkpushreal_policy_violin}, Table~\ref{tab:success_vs_threshold} and also Extension~1).

RF-DROPO is the only method that produces a substantial cluster of final cube
positions close to the target (Figure~\ref{fig:trunkpushreal_policy_scatter}).

Moreover, the shared-initial-state requirement identified in the Sim2Sim sensitivity analysis of Section~\ref{sec:init_state_sensitivity} is addressed in the physical setup through a repeatable initialization procedure based on fixed motor reference positions and consistent initial cable tension. The successful real-world transfers indicate that this procedure provides a sufficient degree of initialization repeatability for the considered platform.

Our findings highlight the importance of accurate dynamics inference for soft robot control, especially for contact-rich tasks. 
Although UDR is commonly used in Sim-to-Real pipelines, it fails to produce robust behavior in challenging robotic tasks involving deformable bodies.
Current methods such as BayesSim and NPDR provide partial improvements by narrowing the simulation-to-reality gap, but still fall short of reliably enabling task completion. 
In contrast, RF-DROPO infers distributions over dynamics parameters that better capture the characteristics of the target real-world environment, allowing for the learning of policies that transfer more effectively from simulation to reality.

\section{Conclusion}
\label{sec:conclusion}
This paper presents RF-DROPO, the first Adaptive Domain Randomization method designed to address key challenges of Sim-to-Real transfer for soft robot control under partial observability. 
Unlike static DR approaches that heavily depend on manually predefined parameter ranges, RF-DROPO infers a distribution over dynamics parameters directly from limited offline data, enabling more accurate and simulator adaptation to the robotic system for zero-shot policy transfer.
Its reset-free formulation removes the need for accurate simulator resets to intermediate states, while the proposed horizon-scheduling strategy makes trajectory-based inference practical over long open-loop rollouts.

We validate RF-DROPO through an extensive set of Sim2Sim and Sim2Real experiments. On the nominal TrunkReach and TrunkPush benchmarks, RF-DROPO consistently achieves the best trade-off between parameter inference and downstream policy transfer among the compared baselines, with particularly clear advantages in the contact-rich TrunkPush task. We further show robustness under moderate structural mismatch, limited-data regimes, and initial-state mismatch in simulator initialization. Beyond the SOFA Trunk setup, RF-DROPO also performs best among the compared baselines on a Genesis soft-worm locomotion task, supporting broader applicability across morphologies and simulators. 
In addition, in the \textit{TrunkPushObstacle} setting, RF-DROPO yields the most effective transfer of inferred parameter distributions to a downstream task with an additional contact interaction that is absent during parameter inference.

Finally, on a custom-built silicone Trunk robot, policies trained entirely in simulation achieve successful zero-shot transfer, while the considered baseline DR approaches fail under the same conditions.

At the same time, it is worth mentioning that in soft robotics structural mismatch is often unavoidable, because of effects such as hysteresis or viscoelasticity that are not captured by the simulators. Even if RF-DROPO does not fully address this issue in general, our experiments show that it consistently proves more robust than the compared baselines under such imperfect modeling conditions. This suggests that inferring a distribution over parameters, rather than a single target nominal model, is a practical and effective way to improve policy transfer even when the simulator remains only an approximation of the target system.

Our proposed approach opens multiple directions for future work. 
Firstly, the method can be extended to broader classes of soft robots and more complex tasks, including systems with richer actuation and contact dynamics.
Its reset-free formulation is particularly advantageous in partially observable or uncontrolled environments, for example in underwater soft robotic settings, where full state observation is difficult. 
An interesting direction for future work is also  the investigation of alternative curricula and weighting
strategies for reset-free likelihood estimation, with the aim of improving robustness to long-horizon simulation mismatch.
Another open challenge is the selection of randomized parameters. Traditional DR methods require users to manually choose not only the range of variation for physical parameters, but also which parameters to randomize, which often requires significant domain expertise. 
In our study, this selection is informed by soft robotics knowledge, but such insight may not always be available. 
Future research could investigate automated discovery of the most influential parameters to randomize, conditioned on the robot and task.

To support further developments, we publicly release all code and benchmark tasks through an open-source, modular Domain Randomization framework, enabling easy integration of RF-DROPO with physics-based simulators and reinforcement learning pipelines across diverse robotic platforms.

%%%%%%%%%%%%%%%%%%%%%%%%%%%%%%%%%%%%%%%%%%%%%%%%%%%%%%%%%%%%%%%%%%%%%%%%%%%%%%%%

\section*{Acknowledgements}
The authors acknowledge the support of CINECA under the ISCRA initiative and HPC@POLITO for computational resources.

\section*{Statements and Declarations}
\textbf{Ethical considerations} \\
Not applicable. \\
\\
\textbf{Consent to participate} \\
Not applicable. \\
\\
\textbf{Consent for publication} \\
Not applicable. \\
\\
\textbf{Declaration of Conflicting Interests} \\
The author(s) declared no potential conflicts of interest with respect to the research, authorship, and/or publication of this article. \\
\\
\textbf{Funding} \\
This study was carried out within the project FAIR - Future Artificial Intelligence Research - and received funding from the European Union Next-GenerationEU (PIANO NAZIONALE DI RIPRESA E RESILIENZA (PNRR) – MISSIONE 4 COMPONENTE 2,
INVESTIMENTO 1.3 – D.D. 1555 11/10/2022, PE00000013). This
manuscript reflects only the authors’ views and opinions, neither the European Union nor the European Commission can be considered responsible for them.\\
\\
\textbf{Data Availability} \\
The code and data used in this study are publicly available on the \href{https://andreaprotopapa.github.io/rfdropo}{project page}. The complete RF-DROPO implementation, along with experimental and visualization scripts, is also included as Extension~2.

\section*{Supplemental Material}
Supplemental material for this article is available online.

\theendnotes

%%%%%%%%%%%%%%%%%%%%%%%%%%%%%%%%%%%%%%%%%%%%%%%%%%%%%%%%%%%%%%%%%%%%%%%%%%%%%%%%

% Bibliography
\bibliographystyle{SageH}
\bibliography{root}

%%%%%%%%%%%%%%%%%%%%%%%%%%%%%%%%%%%%%%%%%%%%%%%%%%%%%%%%%%%%%%%%%%%%%%%%%%%%%%%%

\appendix

\appendix
\section{Index to Multimedia Extensions}
\label{appendix:multimedia}
The multimedia material accompanying this article is summarized in Table~\ref{tab:multimedia}.

\begin{table*}[t]
\centering
\caption{Index to multimedia extensions.}
\label{tab:multimedia}
\begin{tabular}{clp{10cm}}
\toprule
\textbf{Extension} & \textbf{Media Type} & \textbf{Description} \\
\midrule
1 & Video & Summary video showing: (i) Sim2Sim tasks (TrunkReach, TrunkPush, TrunkPushObstacle, Worm),
(ii) Sim2Real TrunkPush setup, and (iii) rollout comparisons between RF-DROPO and baselines. \\
2 & Code & Repository containing RF-DROPO implementation, real robot deployment scripts, and visualization tools. \\
\bottomrule
\end{tabular}
\end{table*}

\section{Reinforcement Learning Formalism}
\label{appendix:rl}
A discrete-time dynamic system can be modeled as a Markov Decision Process (MDP) 
defined by the tuple $(\mathcal{S}, \mathcal{A}, \mu, \mathcal{P}, r)$. Here, $\mathcal{S}$ represents the \textbf{state space}, $\mathcal{A}$ is the \textbf{action space}, and $\mu$ is the initial state distribution from which the initial state $s_0$ is sampled ($s_0 \sim \mu$). The system's \textbf{transition dynamics} are governed by a conditional probability distribution $\mathcal{P} (s_{t+1}|s_t, a_t)$, which defines the probability of transitioning to state $s_{t+1}$ given the current state $s_t$ and an action $a_t$. The \textbf{reward function} $r(s_t, a_t)$ provides feedback to the agent for taking action $a_t$ in state $s_t$, assigning a scalar value that encodes the desirability of that action in that state.

At each timestep $t$, a decision-making entity called the \textbf{agent} interacts with the environment $\mathcal{M}$. The agent's behavior is guided by a \textbf{stochastic policy}, $\pi_\theta(a_t|s_t)$, which is a probability distribution over actions given a state and is parameterized by $\theta$.
The policy determines the probability that the agent will select action $a_t$ when in state $s_t$.

Using this formalism, RL algorithms seek the optimal policy $\pi_\theta^*(a|s)$ that maximizes the expected (discounted) cumulative reward:

\begin{equation}
\label{eq:rl_goal}
\pi_{\theta}^{*} = \underset{\pi_\theta}{\arg\max} \ \mathbb{E}_{\pi_{\theta}, \mathcal{P}, \mu} \left[ \sum_{t=0}^{T} \gamma^{t} r(s_t, a_t) \right],
\end{equation}
where $\gamma \in (0, 1]$ is the discount factor, which controls the importance of future rewards by exponentially reducing their contribution to the total return.
For problems with continuous state spaces $\mathcal{S}$, the policy $\pi_\theta$ is often represented by a neural network with parameters $\theta$. One common approach for training such policies is through policy gradient methods, which directly optimize the expected return by estimating gradients with respect to the policy parameters.

\section{Additional Tasks Visualizations}
\label{appendix:tasks_visualizations}
\begin{figure}[t]
    \centering

    \includegraphics[width=\linewidth]{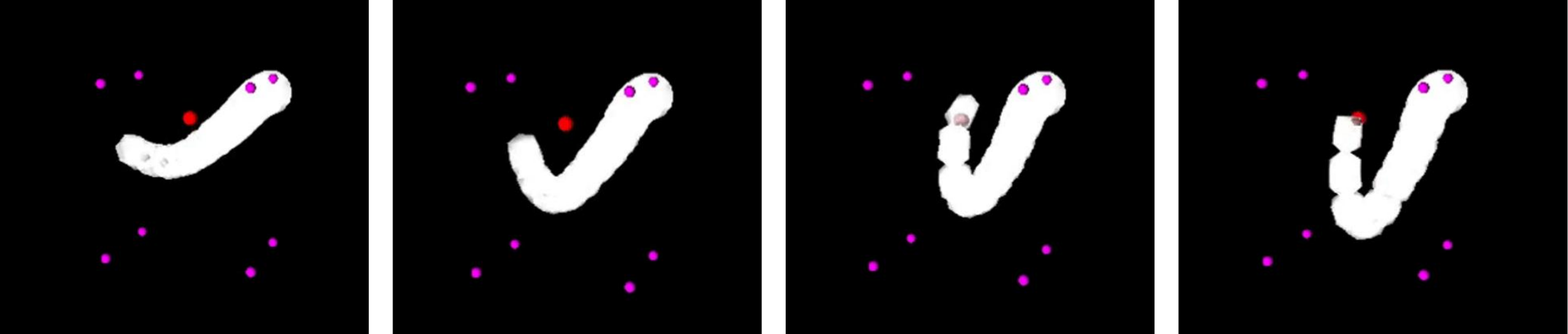}\\[-1mm]
    {\small (a)}\\[3mm]

    \includegraphics[width=\linewidth]{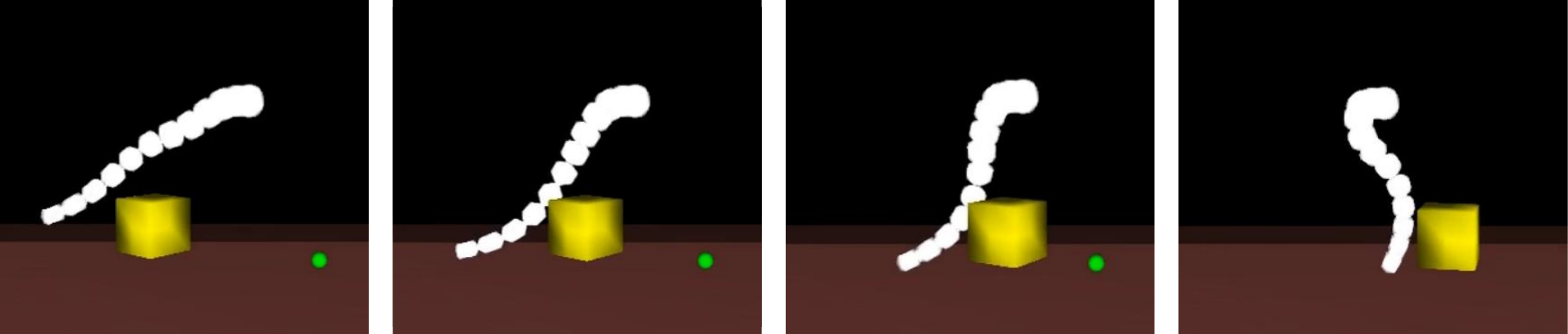}\\[-1mm]
    {\small (b)}\\[3mm]

    \includegraphics[width=\linewidth]{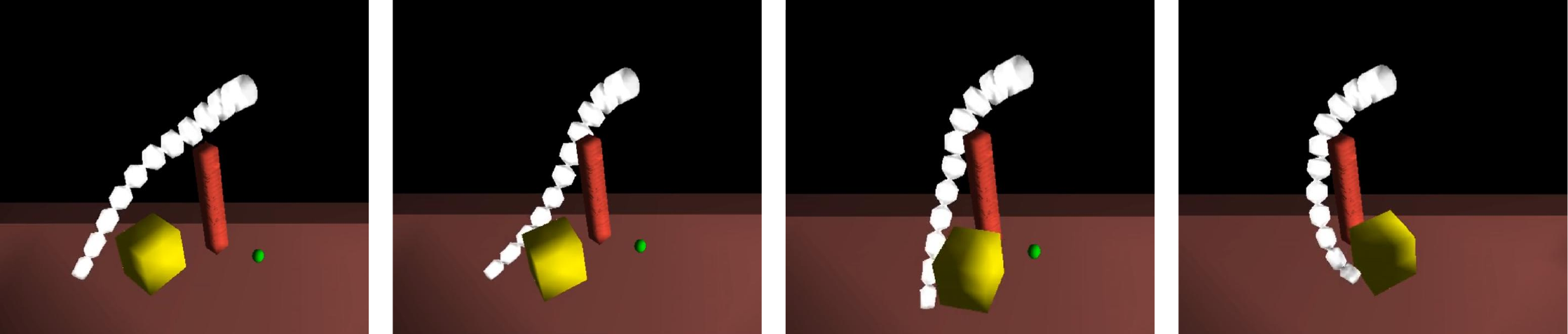}\\[-1mm]
    {\small (c)}\\[3mm]

    \includegraphics[width=\linewidth]{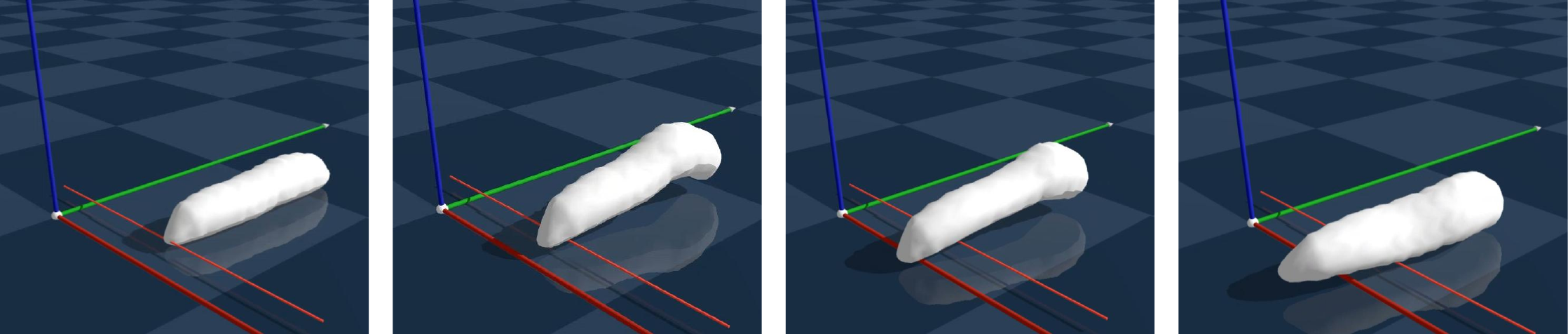}\\[-1mm]
    {\small (d)}

    \caption{Representative execution snapshots for the different tasks considered in the paper. Each row reports four frames sampled along the corresponding trajectory: (a) \textit{TrunkReach}, (b) \textit{TrunkPush}, (c) \textit{TrunkPushObstacle}, and (d) \textit{Worm}.}
    \label{fig:task_execution_snapshots}
\end{figure}

To provide a qualitative overview of the considered tasks, Fig.~\ref{fig:task_execution_snapshots} reports representative snapshots of task execution in simulation for \textit{TrunkReach}, \textit{TrunkPush}, \textit{TrunkPushObstacle}, and \textit{Worm}. Each row corresponds to one task and shows 4 frames sampled along the trajectory, illustrating the main motion and interaction pattern required by the task.

\section{Comparison with Reset-Based DROPO on Rigid Robots}
\label{appendix:rigids}
We compare RF-DROPO with DROPO~\citep{tiboni2023dropo}, the reset-based ADR method from which our approach departs. The key distinction is that DROPO assumes the simulator can be reset to every observed state along a trajectory used for inference, whereas RF-DROPO removes this assumption. Indeed, in our method the optimization always starts from the initial state configuration $s_0$ and proceeds in open-loop.
This appendix reports a comparison between the two methods in rigid-robot environments, i.e., in a limited fully observable setting where DROPO's reset assumption is meaningful because the system state is directly observable or can be reconstructed accurately. The purpose of this analysis is not to provide additional evidence for soft-robot Sim-to-Real transfer, which is the focus of the main paper, but rather to compare the two inference formulations in the only setting where a direct comparison with DROPO is appropriate. Additionally, we use this setup to study longer dataset trajectories to better understand the strengths and limitations of our method when large amounts of data are available.

\begin{figure}[t]
    \centering
    \includegraphics[width=\linewidth]{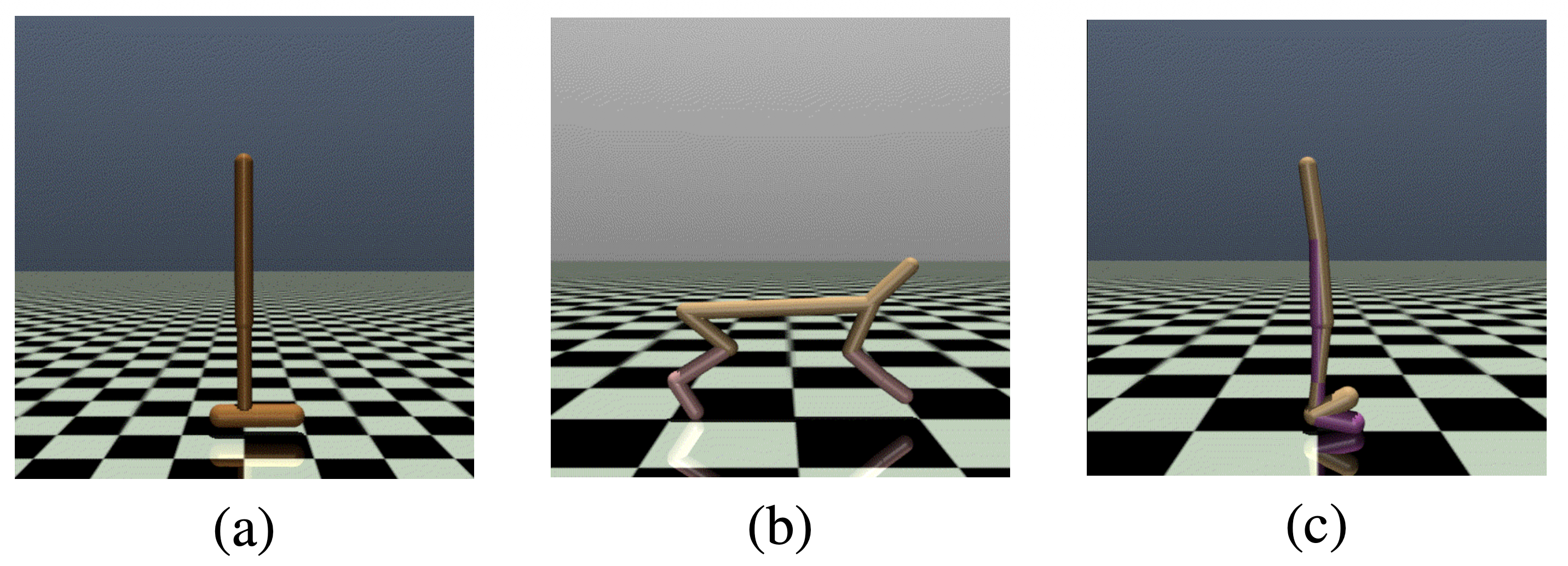}
    \caption{OpenAI Gym benchmark tasks: \textit{Hopper} (a), \textit{HalfCheetah} (b), and \textit{Walker2D} (c).}
    \label{fig:rigid_envs}
    \vspace{-10pt}
\end{figure}

We test both algorithms in three standard OpenAI Gym~\citep{brockman2016openai} environments commonly used to benchmark Sim-to-Real transfer methods when real hardware is unavailable~\citep{mehta2021user}: \textit{Hopper}, \textit{HalfCheetah}, and \textit{Walker2D} (Figure~\ref{fig:rigid_envs}). These tasks vary in difficulty, requiring the inference of 4, 8, and 13 dynamics parameters, respectively.

Our primary objective here is not to achieve the best performance but to directly compare the two algorithms. Since DROPO assumes full observability, we treat it as an upper bound. The question is whether RF-DROPO can achieve comparable results despite the potential long-horizon issues of its open-loop formulation.
To ensure a fair comparison, we configure DROPO with the $\lambda$ hyperparameter set to 1, meaning that it evaluates the log-likelihood after a single environment step from each observed state $s_t$. While RF-DROPO instead generates rollouts starting from $s_0$, both algorithms ultimately evaluate the likelihood of reaching each observed $s_{t+1}$, allowing a consistent comparison of inference performance.
We also run ablations where RF-DROPO uses the entire trajectory at once (i.e., without incremental horizon scheduling). This allows us to evaluate the role of the $\tau$ mechanism in mitigating error accumulation in this setting as well.

\begin{figure}[t]
    \centering
    \includegraphics[width=1\linewidth]{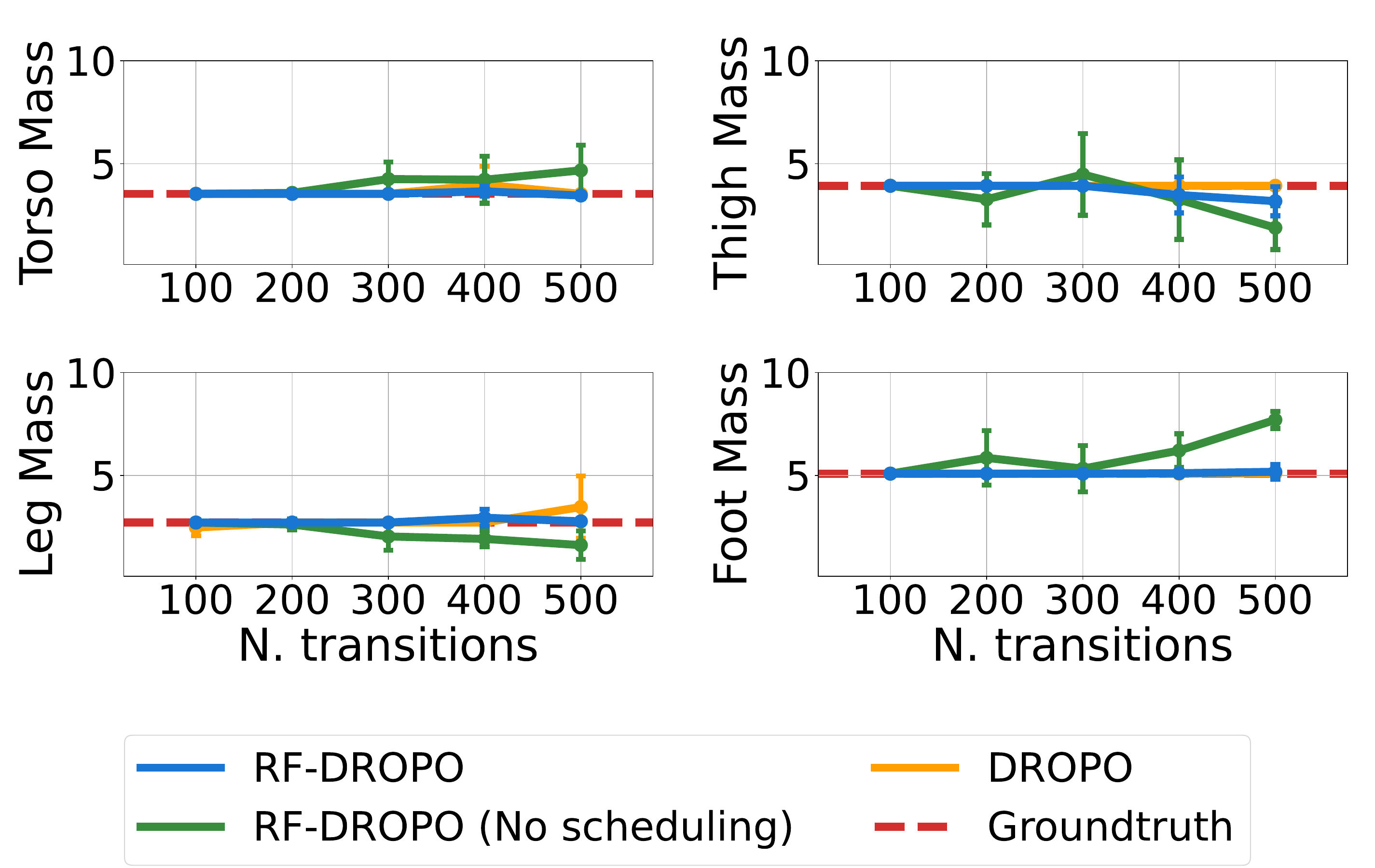}
    \vspace{-10pt}
    \caption{Inference comparison of the dynamics parameters' means with different data collection quantities for the \textit{Hopper} environment. Results are reported as average of 5 different seeds.}
    \label{fig:inference_comparison_hopper}
    \vspace{-12pt}
\end{figure}

\begin{figure}[t]
    \centering
    \includegraphics[width=1.0\linewidth]{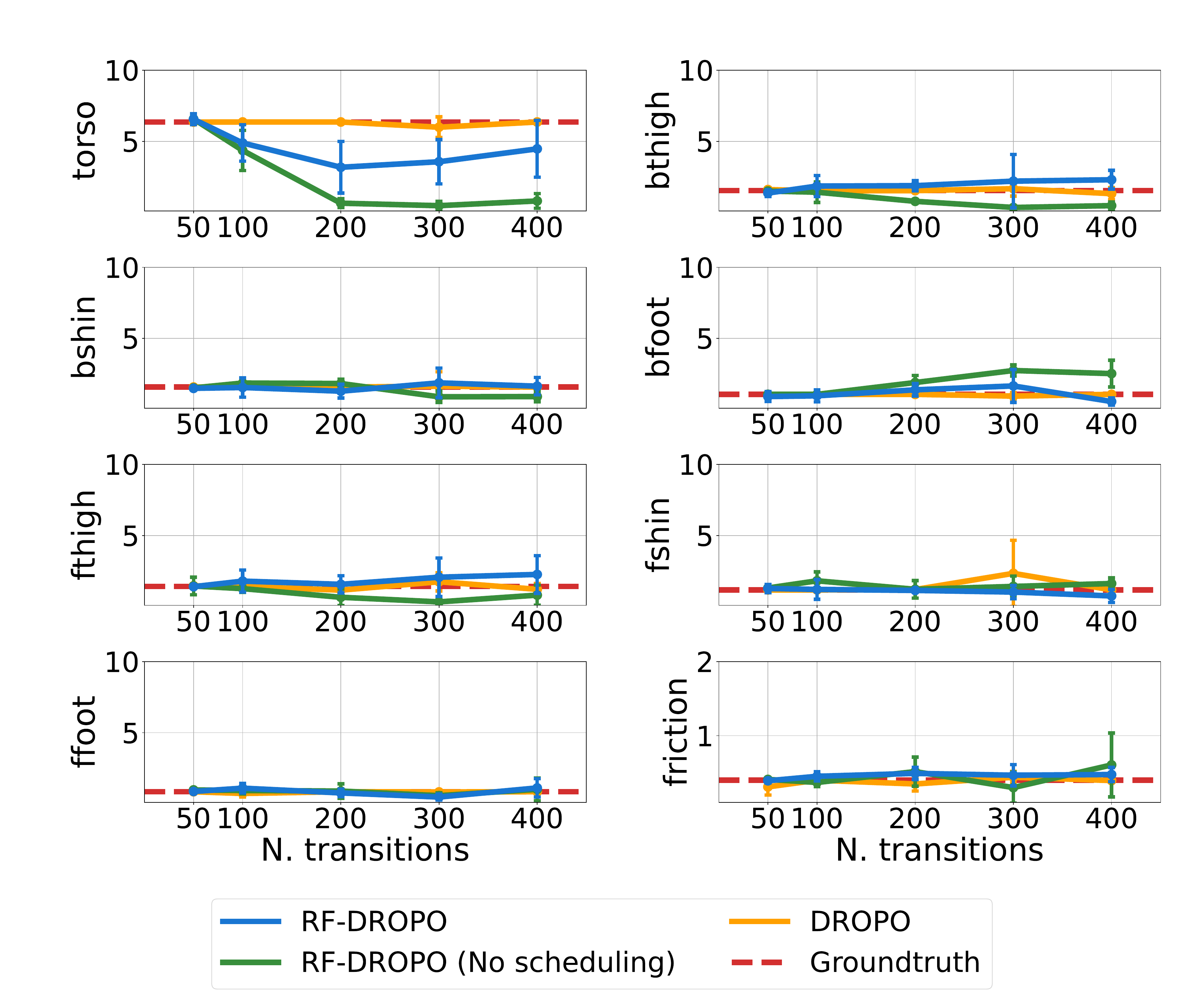}
    \vspace{-10pt}
    \caption{Inference comparison of the dynamics parameters' means with different data collection quantities for the \textit{HalfCheetah} environment. Results are reported as average of 5 different seeds.}
    \label{fig:inference_comparison_halfcheetah}
    \vspace{-12pt}
\end{figure}

\begin{figure*}[t]
    \centering
    \includegraphics[width=0.9\linewidth]{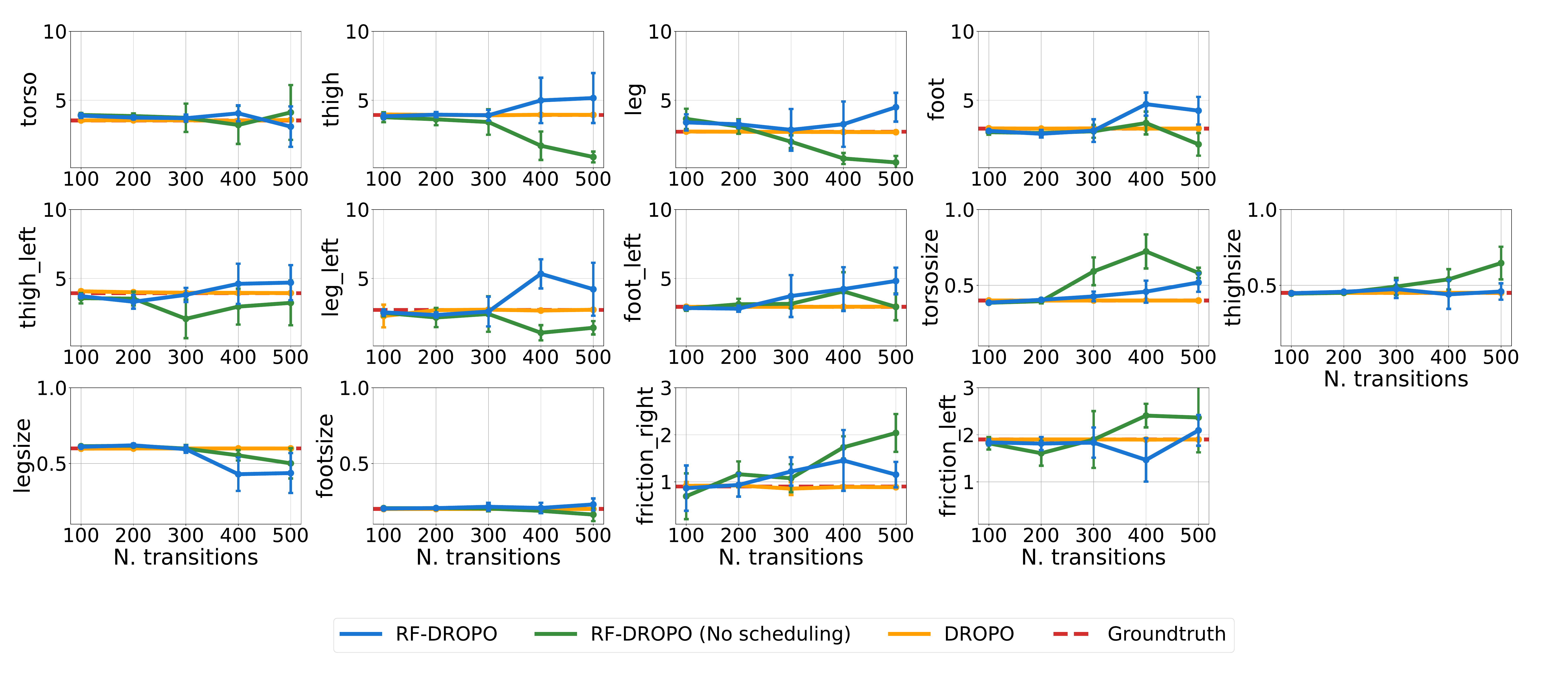}
    \vspace{-10pt}
    \caption{Inference comparison of the dynamics parameters' means with different data collection quantities for the \textit{Walker2D} environment. Results are reported as average of 5 different seeds.}
    \label{fig:inference_comparison_walker2d}
    \vspace{-12pt}
\end{figure*}

Results are shown in Figs.~\ref{fig:inference_comparison_hopper}–\ref{fig:inference_comparison_walker2d}. With short trajectories, the two algorithms perform similarly, which is expected since they are mathematically equivalent in the single-transition case, as shown in Section~\ref{sec:method}. For longer trajectories, DROPO maintains accurate inference, while RF-DROPO can face some difficulties in more complex settings (notably \textit{Walker2D}), where optimization over long open-loop rollouts becomes challenging. 
However, the ablations confirm that horizon scheduling remains beneficial in this setting. Using the full trajectory without horizon scheduling from the beginning of the optimization, RF-DROPO rapidly diverges from the ground truth, while the use of $\tau$ provides a good balance between inference accuracy and relaxed assumptions on the state's observability, resulting in good estimates for most dynamics parameters, even on larger datasets.

Overall, these results show that RF-DROPO can achieve inference performance comparable to DROPO in many rigid-robot settings while operating under weaker assumptions. They should therefore be interpreted only as a methodological comparison with reset-based DROPO under full-observability conditions, and not as a primary validation of RF-DROPO for soft-robot Sim-to-Real transfer.

\section{RF-DROPO's Inferences Visualizations}
\label{appendix:inferences_visualization}
\begin{figure}[t]
\centering
\includegraphics[width=0.95\linewidth, ]{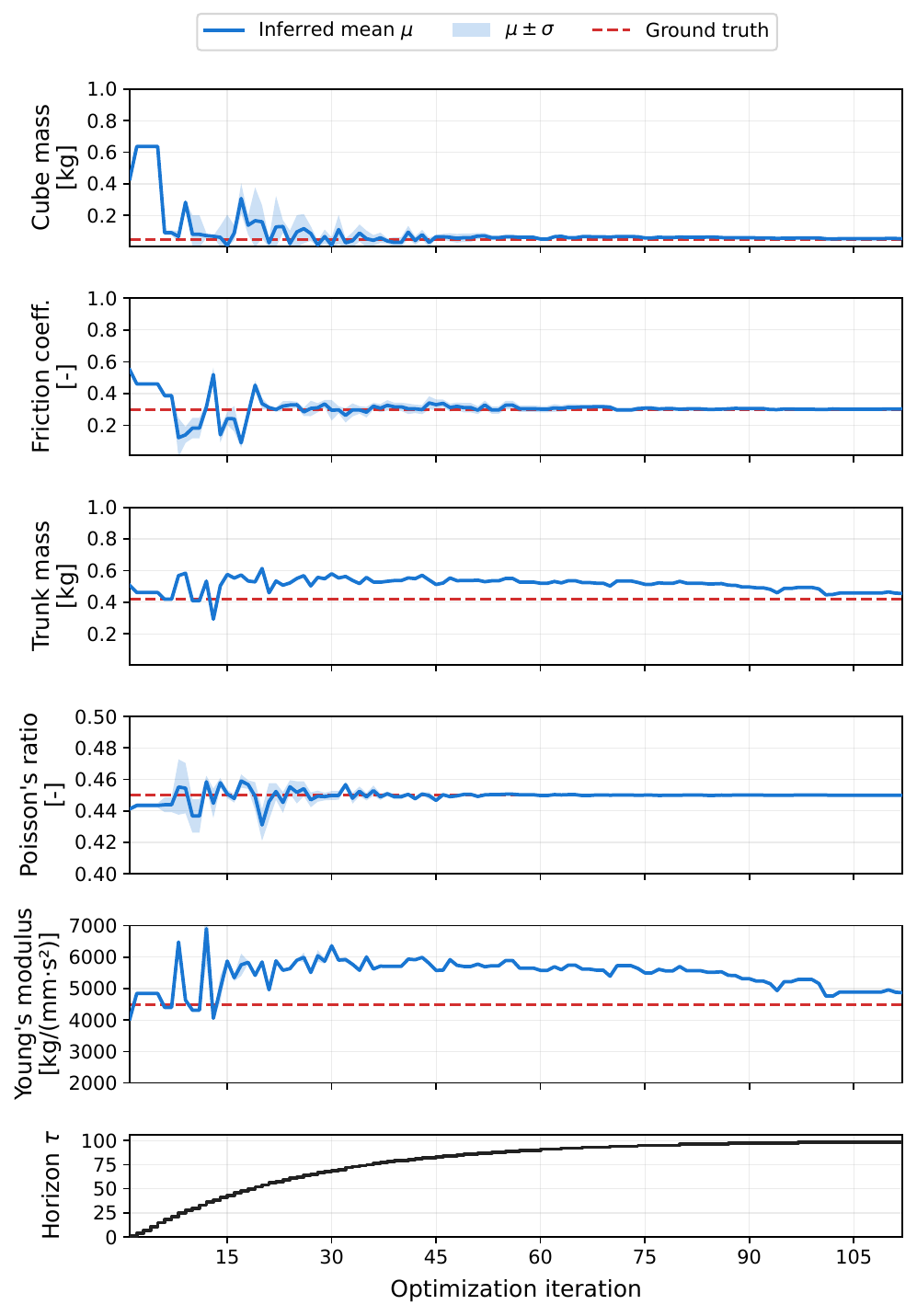}
\caption{Evolution of the RF-DROPO parameter distributions during one representative inference run on the \textit{TrunkPush} task. For each dynamics parameter, the solid curve reports the inferred Gaussian mean $\mu_j^{(i)}$ at optimization iteration $i$, while the shaded interval represents one inferred standard deviation, $\mu_j^{(i)}\pm\sigma_j^{(i)}$. The horizontal red dashed line indicates the corresponding ground-truth value.}
\label{fig:rfdropo_convergence}
\end{figure}

We further analyze the inference behavior of RF-DROPO by visualizing the evolution of the estimated dynamics parameters distributions throughout optimization. Figure~\ref{fig:rfdropo_convergence} reports, for one representative \textit{TrunkPush} inference run, the Gaussian mean and standard deviation of each inferred dynamics parameter at every optimization iteration.

The considered parameters are cube mass, friction coefficient, Trunk mass, Poisson's ratio, and Young's modulus. For each parameter, the solid curve shows
the inferred mean \(\mu_j^{(i)}\), while the shaded region represents one standard deviation, \(\mu_j^{(i)} \pm \sigma_j^{(i)}\). The horizontal red dashed line indicates the corresponding ground-truth value.

The visualization shows that the inferred distributions evolve at different rates across dynamics parameters. The cube mass and friction coefficient undergo relatively rapid adjustments during the early optimization iterations and subsequently stabilize close to their ground-truth values. Poisson's ratio also converges to a narrow distribution centered near the target value after an initial transient phase.

The Trunk mass estimate remains consistently above the ground truth for most of the optimization, decreasing the discrepancy during the final iterations. Young's modulus exhibits the most pronounced non-monotonic behavior: its inferred mean initially moves away from the ground truth, reaches values substantially above it, and only partially returns toward the target during the later stages of optimization.

At the same time, the inferred standard deviations generally decrease as the optimization proceeds, indicating that the estimated distributions become more concentrated. However, increased concentration does not necessarily imply exact parameter recovery, as particularly illustrated for example by Young's modulus. Overall, the figure shows that RF-DROPO progressively adapts both the centers and widths of the inferred distributions, while also highlighting the different identifiability properties of the considered parameters.

\section{CMA-ES Visualizations}
\label{appendix:cmaes}
In this appendix, we provide a deeper analysis of the optimization process behind RF-DROPO by visualizing the behavior of the CMA-ES algorithm, which is used to infer the dynamics parameters distributions. Specifically, we examine how the population of candidate solutions evolves over the course of the optimization, progressively converging toward the ground-truth parameter values.

\begin{figure}[t]
\centering
\includegraphics[width=0.95\linewidth]{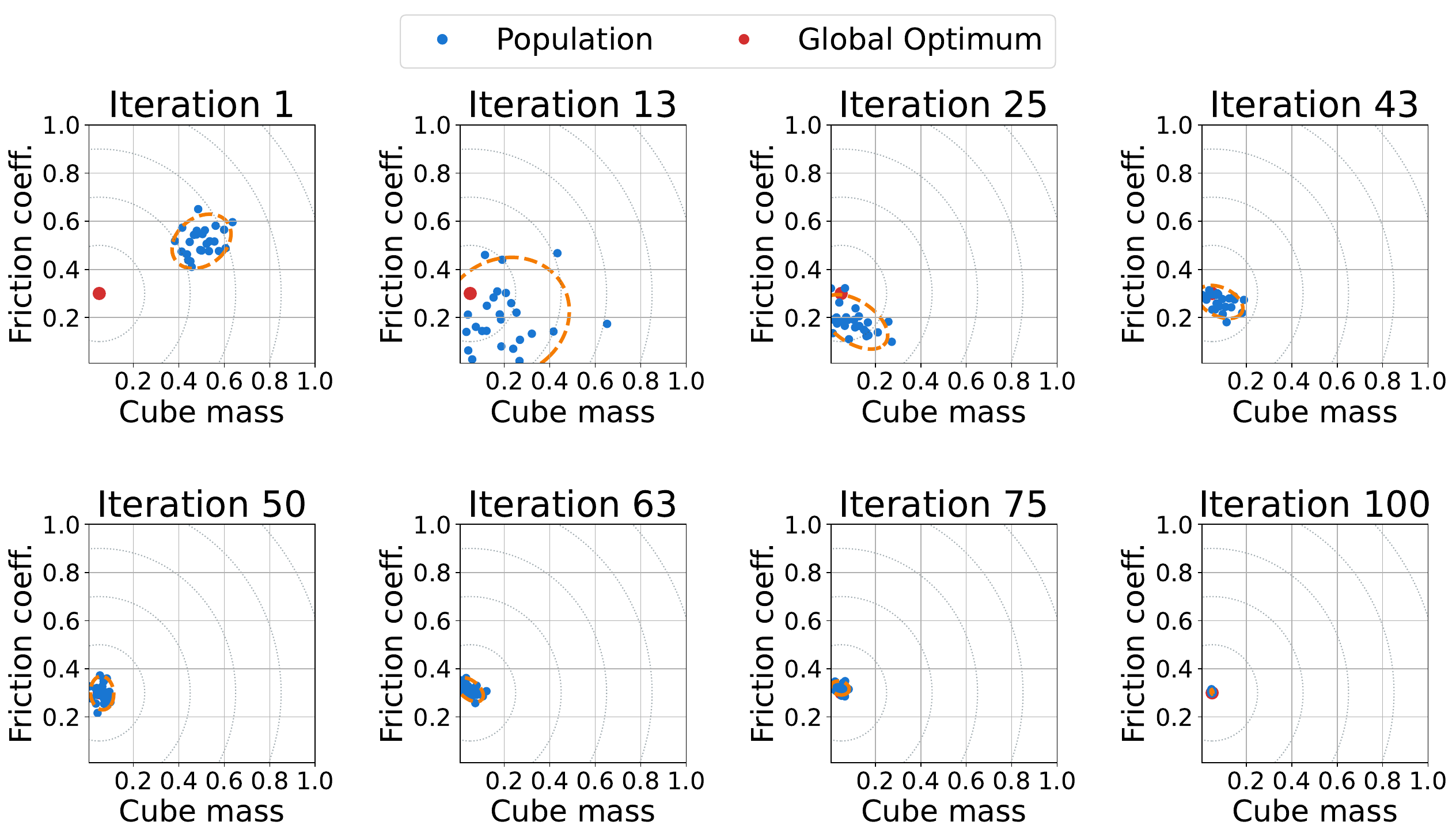}
\caption{Convergence of the cube mass and the friction coefficient's means, sampled from CMA-ES's population during RF-DROPO iterations on the \textit{TrunkPush} task.
}
\label{fig:trunk_push_inf_plot_cube_frict}
\end{figure}

\begin{figure}[t]
\centering
\includegraphics[width=0.95\linewidth]{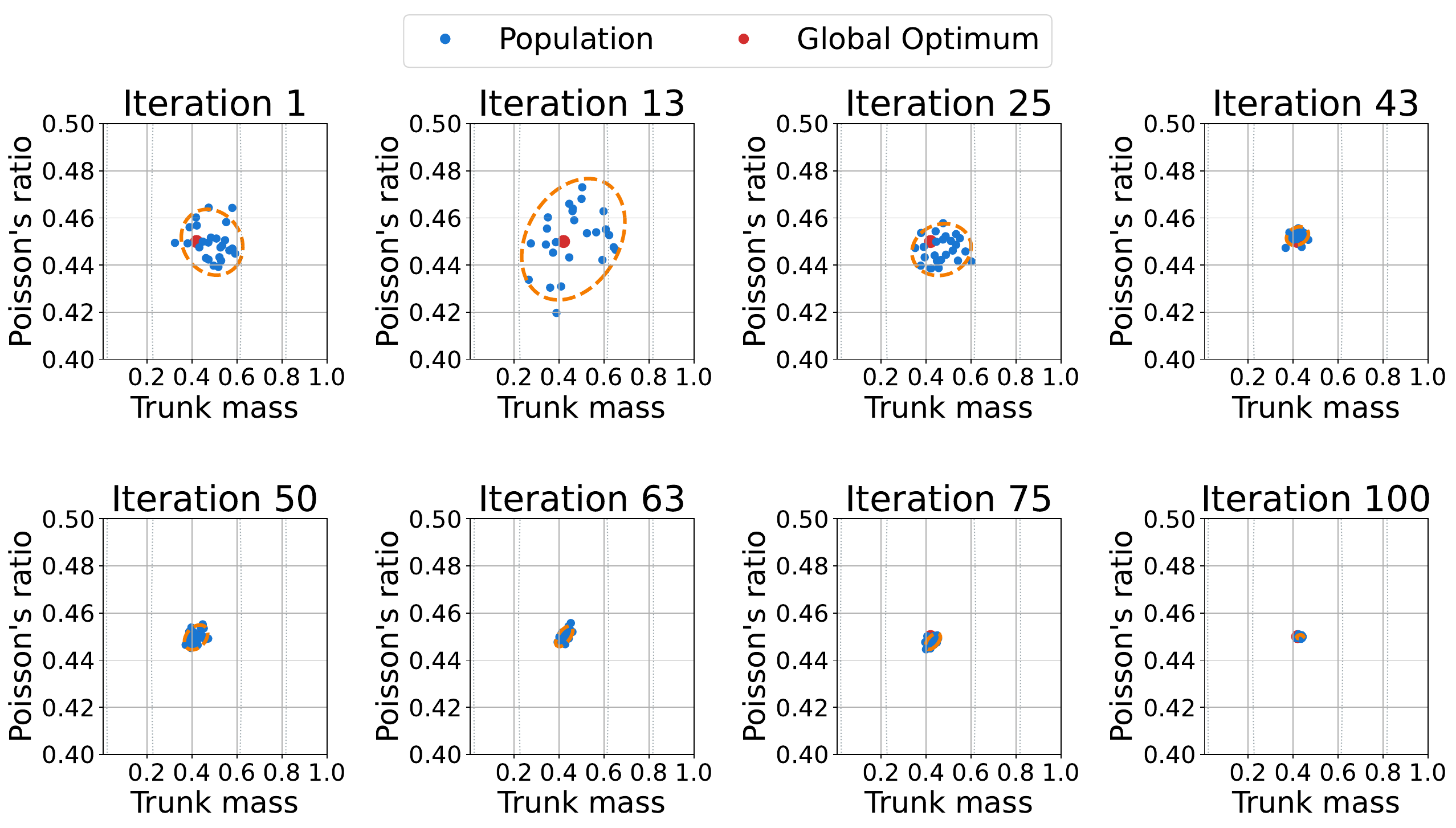}
\caption{Convergence of the Trunk mass and the Poisson's ratio's means, sampled from CMA-ES's population during RF-DROPO iterations on the \textit{TrunkPush} task.}
\label{fig:trunk_push_inf_plot_trunkMass_trunkPoissonRatio}
\end{figure}

Figures~\ref{fig:trunk_push_inf_plot_cube_frict} and~\ref{fig:trunk_push_inf_plot_trunkMass_trunkPoissonRatio} show the evolution of the sampled population for different pairs of parameters' means in the \textit{TrunkPush} task. Blue dots represent samples drawn from the current CMA-ES distribution, the orange dashed line indicates the distribution, and the red dot marks the ground-truth parameter value.

Figure~\ref{fig:trunk_push_inf_plot_cube_frict} illustrates the joint evolution of the cube mass and the friction coefficient, while Figure~\ref{fig:trunk_push_inf_plot_trunkMass_trunkPoissonRatio} reports the convergence of the Trunk mass and the Poisson's ratio.  Across iterations, the sampled populations shift and progressively concentrate around the true values, showing how CMA-ES adapts its search distribution in response to the likelihood objective, leading to accurate dynamics parameters inferences.

These visualizations confirm that RF-DROPO, through CMA-ES, is able to efficiently guide the parameter search and achieve convergence toward accurate estimates, even in the presence of complex dynamics and high-dimensional parameter spaces.

\section{Statistical Analysis of the \textit{TrunkReach} Policy Results}
\label{appendix:trunkreach_statistics}
The \textit{TrunkReach} evaluation uses 27 fixed target positions. Since all target evaluations generated by a given policy share the same inferred
parameter distribution, training run, and policy parameters, they are repeated measurements rather than independent replications of the complete method. We therefore summarize each independently trained policy by its mean final goal distance across the 27 targets. This yields 5 independent observations for Target, BayesSim, NPDR, and RF-DROPO, and 10 observations for UDR.
This aggregation aligns the statistical unit with the scientific question whether independently repeating the inference-and-training pipeline produces policies with different average performance. It also separates across-policy variability from target-specific spatial variability.

RF-DROPO is compared in Table~\ref{tab:trunkreach_statistics} with UDR, BayesSim, and NPDR using two-sided Welch
\(t\)-tests. Here, $\Delta$ denotes the difference in mean
policy-level distance between RF-DROPO and the
corresponding baseline, while \(^{*}\), \(^{**}\), and \(^{***}\)
denote Holm-adjusted \(p<0.05\), \(p<0.01\), and \(p<0.001\), respectively. Welch's test is selected because it does not assume equal
variances across methods. The three pairwise \(p\)-values are corrected using Holm's procedure to control the family-wise error rate. The oracle
\textit{Target} comparison is reported separately because it is not a transfer baseline.
\begin{table}[t]
\centering
\caption{Pairwise Welch comparisons between RF-DROPO and the transfer baselines on the \textit{TrunkReach} task, using policy-level mean distances across the 27 targets. Reported \(p\)-values are Holm-corrected over the three comparisons; negative \(\Delta\) favors RF-DROPO.}
\label{tab:trunkreach_statistics}
\begin{tabular}{lrrrr}
\hline
\textbf{Baseline}
&
\(\boldsymbol{\Delta}\) \textbf{[mm]}
&
\textbf{Welch \(t\)}
&
\(\boldsymbol{p_{\mathrm{Holm}}}\)
&
\textbf{Sig.}
\\
\hline
UDR      & \(-2.43\) & \(-2.75\) & \(0.0341\) & \(^{*}\) \\
BayesSim & \(-5.18\) & \(-2.57\) & \(0.0535\) & -- \\
NPDR     & \(-3.95\) & \(-5.92\) & \(0.0019\) & \(^{**}\) \\
\hline
\end{tabular}
\end{table}
The analysis shows statistically significant differences relative to UDR and NPDR. The BayesSim comparison remains slightly above the \(0.05\) threshold, despite its larger observed mean difference, because of the substantial across-seed variability of BayesSim. The oracle comparison yields \(\Delta=0.13\)~mm, \(t=0.17\), and \(p=0.872\), indicating no detectable difference between RF-DROPO and \textit{Target} under the available sample size.

\section{Additional Sim2Real Results}
\label{appendix:additional_sim2real_results}
\begin{table}[t]
\caption{Success rate (\%) on the \textit{TrunkPush} task in the Sim2Real setting for increasing success thresholds (in mm). A rollout is considered successful if the final cube position lies within the given distance from the goal.}
\label{tab:success_vs_threshold}
\centering
\resizebox{\columnwidth}{!}{%
\begin{tabular}{
l 
c 
>{\columncolor{gray!15}}c 
c 
>{\columncolor{gray!15}}c 
c 
c}
\hline
\textbf{Threshold [mm]} 
& \textbf{10.0} 
& \textbf{15.25$^{\dagger}$} 
& \textbf{20.0} 
& \textbf{21.57$^{\ddagger}$} 
& \textbf{25.0} 
& \textbf{30.0} \\
\hline
\textbf{No-DR}     &  0.0 &  0.0 &  4.0 &  4.0 &  4.0 &  4.0 \\
\textbf{UDR}       &  0.0 &  0.0 &  0.0 &  0.0 &  0.0 &  0.0 \\
\textbf{BayesSim}  &  4.0 & 12.0 & 16.0 & 16.0 & 20.0 & 20.0 \\
\textbf{NPDR}      &  0.0 &  0.0 &  4.0 &  4.0 &  8.0 & 36.0 \\
\textbf{RF-DROPO}  &  \textbf{8.0} & \textbf{32.0} & \textbf{52.0} & \textbf{56.0} & \textbf{60.0} & \textbf{60.0} \\
\hline
\end{tabular}
}
\begin{flushleft}
\footnotesize
$^{\dagger}$ Half the cube side. \quad
$^{\ddagger}$ Half the cube diagonal.
\end{flushleft}
\end{table}

We provide additional quantitative results on the Sim2Real performance of all evaluated policies for the \textit{TrunkPush} task (see Section~\ref{sec:sim2real}). Specifically, Table~\ref{tab:success_vs_threshold} reports the success rate (\%) for each method across a range of increasingly relaxed distance thresholds (in mm), which define the permitted margin of error between the final cube position and the goal. A rollout is considered successful if the cube ends within the specified margin from the goal.

This analysis offers a deeper view of each method’s ability to reach the goal with precision, highlighting the limitations of naive or poorly inferred Domain Randomization strategies (e.g., No-DR and UDR), while showing the robustness of RF-DROPO even under tighter constraints (e.g., 52\% success at 20mm). Notably, the 21.57mm and 15.25mm thresholds correspond to half the cube diagonal and side, respectively, representing meaningful physical references for practical success.

\section{Computation Time Analysis}
\label{appendix:comp_time}
It is important to note that the computational demands observed in our experiments are primarily due to the underlying soft-body simulator, not the RF-DROPO algorithm logic itself. 
In particular, the dominant cost during inference comes from repeated simulator rollouts required to evaluate the Monte Carlo objective. This is especially relevant for soft robots, where accurate simulation relies on high-fidelity deformable-body solvers.

To better characterize this cost within the scope of the present work,
we report a fine-grained timing analysis on the two soft-robot simulation
stacks used in this paper, namely SOFA~\citep{coevoet2017software} for the
Trunk environments and Genesis~\textsuperscript{\ref{note:genesis}} for
the Worm environment.
Tables~\ref{tab:timing_modules_sofa} and
\ref{tab:timing_modules_genesis} decompose one RF-DROPO objective
evaluation into Monte Carlo rollouts, likelihood evaluation, and other
overhead. The latter is computed as the difference between the total
evaluation time and the two individually timed components, and includes
operations such as parameter sampling, simulator reset and
re-parameterization, and data handling.
Although the exact values differ across simulators and tasks, more than
95\% of the objective-evaluation time is spent in repeated simulator
rollouts, while the likelihood computation accounts for less than
0.02\% of the total time in both environments.

\begin{table}[t]
\centering
\small
\setlength{\tabcolsep}{3.5pt}
\caption{Fine-grained timing analysis of one RF-DROPO objective evaluation
in the SOFA \textit{TrunkPush} environment. Results are reported as mean
and standard deviation over 5 repeated measurements.}
\label{tab:timing_modules_sofa}
\begin{tabular}{lcc}
\toprule
\textbf{Component} & \textbf{Time [s]} & \textbf{Frac. [\%]} \\
\midrule
MC Rollouts      & $624.49 \pm 5.58$ & 95.676 \\
Likelihood Eval. & $0.10 \pm 0.00$   & 0.015 \\
Other Overhead   & $28.12 \pm 0.18$  & 4.308 \\
\midrule
Total Obj. Eval. & $652.71 \pm 5.55$ & 100 \\
\bottomrule
\end{tabular}
\end{table}

\begin{table}[t]
\centering
\small
\setlength{\tabcolsep}{3.5pt}
\caption{Fine-grained timing analysis of one RF-DROPO objective evaluation
in the Genesis \textit{Worm} environment. Results are reported as mean
and standard deviation over 5 repeated measurements.}
\label{tab:timing_modules_genesis}
\begin{tabular}{lcc}
\toprule
\textbf{Component} & \textbf{Time [s]} & \textbf{Frac. [\%]} \\
\midrule
MC Rollouts      & $943.24 \pm 7.10$ & 99.977 \\
Likelihood Eval. & $0.07 \pm 0.00$   & 0.008 \\
Other Overhead   & $0.14 \pm 0.00$   & 0.015 \\
\midrule
Total Obj. Eval. & $943.45 \pm 7.10$ & 100 \\
\bottomrule
\end{tabular}
\end{table}

\begin{table}[t]
\centering
\caption{Inference wall-clock time for RF-DROPO in the \textit{TrunkPush} environment using the SOFA simulator. Results are reported as mean and standard deviation over 5 runs.}
\label{tab:timing_traj_length}
\begin{tabular}{lc}
\toprule
\textbf{Trajectory Length} & \textbf{Inference Time [h]} \\
\midrule
100 transitions & 59.38 \(\pm\) 4.72 \\
10 transitions  & 20.56 \(\pm\) 4.74 \\
\bottomrule
\end{tabular}
\end{table}

For completeness, Table~\ref{tab:timing_traj_length} reports the wall-clock time required by RF-DROPO inference in the \textit{TrunkPush} environment for two trajectory lengths, namely 100 and 10 transitions.

These results highlight two practical points. First, the dominant computational cost comes from the soft-body simulator, so the overall computational overhead should not be interpreted as specific to RF-DROPO alone. Second, shorter but informative trajectories can reduce inference time substantially while still supporting accurate parameter estimation, as also discussed in Section~\ref{sec:data_efficiency}.

\section{Table of Symbols}
\label{appendix:table_symbols}
Table~\ref{tab:symbols} lists the symbols used throughout this paper.

\begin{table}[h]
\centering
\caption{Summary of symbols used in this paper.}
\label{tab:symbols}
\resizebox{\columnwidth}{!}{%
\begin{tabular}{ll}
\toprule
\textbf{Symbol} & \textbf{Description} \\
\midrule
$\mathcal{S}$, $\mathcal{A}$ & State and action spaces \\
$s_t \in \mathcal{S}$, $a_t \in \mathcal{A}$ & State and action at time step $t$ \\
$\mu$ & Initial state distribution \\
$\pi_\theta(a_t \mid s_t)$ & Stochastic policy parameterized by $\theta$ \\
$r(s_t, a_t)$ & Reward function \\
$\gamma \in (0, 1]$ & Discount factor \\
$\mathcal{M}_s$, $\mathcal{M}_r$ & Source (simulated) and target (real) MDPs \\
$\xi \in \mathbb{R}^d$ & Dynamics parameters (e.g., mass, friction, elasticity) \\
$p_\phi(\xi)$ & Distribution over dynamics parameters, param. by $\phi$ \\
$\phi \in \mathbb{R}^{2d}$ & Parameters of $p_\phi(\xi)$: means and std deviations \\
$\mathcal{P}_\xi(s_{t+1} \mid s_t, a_t)$ & Transition dynamics for fixed parameters $\xi$ \\
$\mathcal{P}_\phi(s_{t+1} \mid s_t, a_t)$ & Marginal transition dynamics w.r.t. $p_\phi(\xi)$ \\
$S_{t+1}^{\phi}$ & Random variable for next state, $S_{t+1}^{\phi} \sim \mathcal{P}_\phi$ \\
$\mathcal{L}_t$ & Likelihood of observing $s_{t+1}$ under $S_{t+1}^{\phi}$ \\
$\mathcal{L}$ & Total log-likelihood: $\sum_t \log \mathcal{L}_t$ \\
$\mathcal{D}$ & Dataset of transitions: $\{(s_t, a_t, s_{t+1})\}_{t=0}^T$ \\
$\Lambda_i \subseteq \mathcal{D}$ & Subset of the dataset used for optimization iteration $i$\\
$K$ & Number of Monte Carlo samples per timestep \\
$\tau \in [0, T]$ & Horizon scheduling\\
$T$ & Number of transitions in the trajectory \\
$\epsilon$ & Additive homoscedastic variance \\
$\mu_t, \Sigma_t$ & Empirical mean and covariance for predicted $s_{t+1}$ \\
\bottomrule
\end{tabular}
}
\end{table}

%%%%%%%%%%%%%%%%%%%%%%%%%%%%%%%%%%%%%%%%%%%%%%%%%%%%%%%%%%%%%%%%%%%%%%%%%%%%%%%%

\end{document}